\pdfoutput=1
\documentclass[letterpaper]{article}
\usepackage[preprint]{aaai2027}
\usepackage[hyphens]{url}
\usepackage{graphicx}
\usepackage{natbib}
\usepackage{caption}
\usepackage{algorithm}
\usepackage{algorithmic}
\makeatletter\newcommand{\alglabel}[1]{\protected@edef\@currentlabel{\arabic{ALC@line}}\label{#1}}\makeatother
\usepackage{booktabs}
\usepackage{amsmath}
\usepackage{amssymb}
\usepackage{xcolor}
\usepackage{amsthm}
\usepackage{tabularx}
\allowdisplaybreaks

\theoremstyle{plain}
\newtheorem{theorem}{Theorem}
\newtheorem{lemma}[theorem]{Lemma}
\newtheorem{proposition}[theorem]{Proposition}
\theoremstyle{definition}

\theoremstyle{remark}
\newtheorem*{remark}{Remark}

\theoremstyle{plain}
\newtheorem*{propactivetree}{Proposition~\ref{prop:activetree} (Active-Tree Reformulation)}
\newtheorem*{lemgrid}{Lemma~\ref{lem:grid} (Lossless Discretization)}
\newtheorem*{lemmono}{Lemma (Subtree-Cost Monotonicity)}
\newtheorem*{lemcontig}{Lemma (Contiguity of Optimal Groupings)}
\newtheorem*{propgapconv}{Proposition~\ref{prop:gapconv} (Convergence of the Composite Bound)}

\title{CEDAR: CUDA-Enabled Decision-Tree Algorithm for Regression}

\author{
    Cristobal Heredia Galleguillos\textsuperscript{\rm 1},
    Yifan Li\textsuperscript{\rm 2},
    Pedro Chumpitaz-Flores\textsuperscript{\rm 1},
    Kaixun Hua\textsuperscript{\rm 1}\corresponding
}
\affiliations{
    \textsuperscript{\rm 1}Department of Industrial and Management Systems Engineering,
    University of South Florida, Tampa, FL, USA\\
    \textsuperscript{\rm 2}Department of Computer Science,
    University of Illinois Urbana-Champaign, Urbana, IL, USA\\
    \{cristobalheredia, pedrochumpitazflores, khua\}@usf.edu,
    yifanl23@illinois.edu
}

\begin{document}

\maketitle

\begin{abstract}
Mixed-integer programming (MIP) has become a powerful framework for learning optimal decision trees, yet existing MIP and branch-and-bound (B\&B) formulations for regression either restrict features to binary encodings or scale poorly once continuous, large-scale data are introduced. Binarizing the features can sacrifice global optimality, whereas the one-hot encoding, which preserves it, inflates the problem size. Moreover, recent continuous-feature B\&B methods remain CPU-bound and underutilize the parallel structure of subtree evaluation. We recast optimal regression-tree training as a branch-and-bound search over continuous features and propose CEDAR (CUDA-Enabled Decision-tree Algorithm for Regression), a GPU-native regression tree solver that evaluates thousands of candidate subtrees in parallel within each branch-and-bound iteration. We extend an interval bound to penalized regression and derive a relaxed MIQP lower bound for further tightening. Combined with massive parallelization across thousands of concurrent CUDA threads, these bounds prune most of the search space before any subtree is enumerated, and the GPU evaluates the survivors at a throughput unattainable by CPU-based MIP or B\&B solvers. On continuous-feature benchmarks with up to 7.1 million samples, CEDAR delivers provably optimal depth-2, depth-3, and depth-4 regression trees with order-of-magnitude speedups over state-of-the-art CPU B\&B baselines.
\end{abstract}

\begin{links}
  \link{Code}{https://github.com/datalab-hua/CEDAR}
\end{links}

\section{Introduction}

Decision trees remain among the most widely deployed supervised learning
models, prized above all for the interpretability of their axis-aligned
decision rules \cite{mienye_survey_2024}. Classical induction algorithms,
epitomized by CART \cite{breiman_classification_1984}, grow a tree through
greedy, locally optimal splits; the construction is fast and scalable but
offers no guarantee on the quality of the resulting tree. In high-stakes
domains, where accuracy and interpretability must coexist, this shortcoming
motivates the pursuit of \emph{certifiably optimal} trees
\cite{rudin_stop_2019}, which have been shown to deliver measurable accuracy
gains over greedy baselines \cite{Bertsimas2017}.

Learning a globally optimal tree is computationally hard: the problem is
NP-complete even for binary classification \cite{hyafil_constructing_1976}.
The term ``optimal'' itself carries several meanings in the literature; throughout
this work it denotes the global minimum of a regularized empirical-risk
objective, squared error plus a penalty on the number of active splits, over
all axis-aligned trees of a given maximum depth. Research on optimal trees,
concentrated largely on classification, has followed two main paradigms. The
first encodes the whole tree as a mixed-integer program (MIP): its solvers
certify optimality and accommodate rich side constraints
\cite{Bertsimas2017, verwer_learning_2019, aghaei_strong_2025}, but the
formulations grow with the number of training samples, which caps their
scalability. The second decomposes the problem along the recursive structure
of the tree, solving subtrees as independent sub-problems via dynamic
programming (DP) with branch-and-bound pruning
\cite{aglin_learning_2020, Lin2020, demirovic_murtree_2022}, a line that
culminates in the STreeD framework and its generalization of the DP to
arbitrary separable objectives \cite{vanderlinden_necessary_2023}. These
methods scale to far larger instances, yet almost all of them require
continuous features to be binarized in advance, and only the one-hot (all-thresholds) binarization preserves the global optimum of the original continuous data. The known exceptions branch directly on continuous
thresholds, address classification, and remain bound to CPU
hardware. ConTree \cite{brita_optimal_2025} reaches depth four on a
single core, and the reduced-space branch-and-bound of
\citet{hua_scalable_2022} distributes the search over as many as a
thousand cores up to depth three.

Exact \emph{regression} trees have received considerably less attention:
their continuous-valued leaves enlarge the search space and hinder the direct
transfer of classification techniques
\cite{ordyniak_parameterized_2021, komusiewicz_computing_2023}. The first MIP formulation was
introduced by \citet{bertsimas2019ml}, followed by a gradient-based variant
that trades the optimality certificate for scalability
\cite{bertsimas_near-optimal_2021}. On the DP side, OSRT computes provably
optimal sparse regression trees \cite{Zhang2023}, and \citet{van_den_bos_2024}
generalize the approach to piecewise-constant and piecewise-linear leaf
models; both, again, optimize over binarized thresholds. Quant-BnB
\cite{mazumder_quant_2022} is, to our knowledge, the only regression solver
that branches on continuous values and certifies global optimality, but it is
CPU-bound and practical only for shallow trees on moderate sample sizes. The
state of the art thus leaves exact regression trees caught between two
compromises. Binarized methods either forfeit the continuous optimum by discarding thresholds or inflate the problem by encoding all of them, while the methods that branch on continuous values do not scale to deeper trees. Both limitations sharpen as
datasets grow.

GPUs are the natural lever for that scale, but in tree learning they have so
far served only methods without optimality guarantees: CUDA implementations
of greedy induction \cite{lo_cudt_2014, strnad_parallel_2016}, forest and
gradient-boosting ensembles
\cite{mitchell_accelerating_2017, wen_exploiting_2019}, and population-based
metaheuristics that evaluate many candidate trees in parallel yet, being
stochastic, return only near-optimal solutions
\cite{jurczuk_gpuaccelerated_2017, ren_gpu_2023}. In classical combinatorial
optimization, by contrast, GPU-accelerated branch-and-bound is well
established, with solvers for the knapsack, flow-shop scheduling, and
quadratic assignment problems, among others
\cite{lalami_gpu_2012, gmys_exactly_2022, date_level_2019}. To the best of
our knowledge these two threads have never been brought together: no prior
work applies GPU-native parallelism to certifiably optimal decision trees,
let alone to regression on large-scale continuous data.

In this paper we propose \textbf{CEDAR} (CUDA-Enabled Decision-tree
Algorithm for Regression), the first GPU-native branch-and-bound solver to
certify globally optimal regression trees on continuous features, and the
first regression method that branches directly on continuous thresholds to reach depth four. CEDAR couples a best-first branch and bound over the root
thresholds on the host with batched waves that solve thousands of
subtree sub-problems exactly on the GPU, and prunes both levels of the
search with two lower bounds derived for the penalized regression
objective. In contrast to Quant-BnB~\cite{mazumder_quant_2022}, ConTree~\cite{brita_optimal_2025} and RS-OCT~\cite{hua_scalable_2022}, CEDAR optimizes a penalized regression
objective, searches best-first over gaps of root thresholds, and
evaluates its subtrees in batched GPU waves. The search is anytime: interrupted at any
point, it returns the best tree found so far (the incumbent) together with a certified optimality
gap. Evaluated on 43 public regression datasets with up to 7.1 million samples, CEDAR matches the best off-the-shelf exact method at depth 2 on all datasets and certifies 11 and 27 more at depths 3 and 4, respectively. On the datasets that both certify, CEDAR is 3.8 and 80 times faster than Quant-BnB at depths 2 and 3, and 18 times faster than STreeD at depth 4 (geometric means).

\section{Preliminaries} \label{sec:preliminaries}

This section sets notation and casts the depth-constrained optimal
regression-tree problem as a mixed-integer quadratic program (MIQP),
following the formulation of \citet{bertsimas2019ml}.

Let $\mathcal{N} = \{1, \dots, n\}$ and
$\mathcal{P} = \{1, \dots, p\}$ denote the index sets of the $n$
observations and $p$ input features, respectively. Given a dataset
$X = \{x_i \mid x_i \in \mathbb{R}^{p}, \, i \in \mathcal{N}\}$
and its corresponding response set
$Y = \{y_i \mid y_i \in \mathbb{R}, \, i \in \mathcal{N}\}$, we aim to learn
a regression-tree model $F : \mathbb{R}^{p} \rightarrow \mathbb{R}$
that has maximum depth $D$, places at least $n_{\min} \ge 1$
training samples in every leaf, and minimizes
\begin{equation}
\mathcal{L}(F)
= \frac{1}{\hat{L}} \sum_{i \in \mathcal{N}} \ell(F(x_i), y_i) + \lambda \, R(F),
\label{eq:loss}
\end{equation}
where $\ell(\cdot, \cdot)$ is the squared-error loss, $R(\cdot)$ counts the
active internal splits of $F$, $\hat{L} = \sum_{i \in
\mathcal{N}}(y_i - \bar{y})^2$ is the sum of squared errors (SSE) of the
trivial no-split tree, in which the root predicts the global mean $\bar{y}$.
Dividing by $\hat{L}$ makes the objective scale-free, and
$\lambda \ge 0$ controls the trade-off between fit and
complexity. Larger $\lambda$ restricts tree growth by requiring a greater
reduction in loss to justify a new branch. Throughout, we assume
that the responses are not all identical, so $\hat{L} > 0$, that every
feature takes at least two distinct values, and that $n \ge n_{\min}$.

To formulate Problem~\eqref{eq:loss} as a tractable MIQP, we index the nodes of the
complete binary tree of depth $D$ by $t \in \{1, \dots, T\}$, where
$T = 2^{D+1} - 1$. Following \citet{Bertsimas2017},
$\mathrm{pa}(t) = \lfloor t / 2 \rfloor$ is the parent of node
$t$, $A_L(t)$ is the set of ancestors whose \emph{left} branch is followed
on the path from the root to $t$, and $A_R(t)$ the corresponding
right-ancestor set. The node set partitions into \emph{decision nodes}
$\mathcal{T}_D = \{1, \dots, \lfloor T/2 \rfloor\}$ and \emph{leaf nodes}
$\mathcal{T}_L = \{\lfloor T/2 \rfloor + 1, \dots, T\}$.

We assume without loss of generality that every
feature is scaled to the unit interval, $x_i \in [0,1]^{p}$.
With this indexing and scaling in place, training
the optimal regression tree can be cast as the following mixed-integer
quadratic program:
\begin{subequations}\label{prob:main_reg}
\begin{align}
\min_{\substack{a,b,c,d,\\ l,z,f,L}}\quad &
\sum_{i \in \mathcal{N}}
\left(
\frac{L_{i*}}{\hat{L}}
+
\frac{\lambda}{n} \sum_{t \in \mathcal{T}_D} d_t
\right) \label{con:reg_a} \\
\text{s.t.}\quad &
L_{i*} \ge (f_i - y_i)^2,
\quad \forall i \in \mathcal{N} \label{con:reg_b} \\
&
\begin{aligned}
-M_f (1 - z_{it}) \le {} & f_i - c_t \le M_f (1 - z_{it}), \\
& \forall t \in \mathcal{T}_L, \, \forall i \in \mathcal{N}
\end{aligned}
\label{con:reg_c} \\
&
\sum_{t \in \mathcal{T}_L} z_{it} = 1,
\quad \forall i \in \mathcal{N}
\label{con:reg_d} \\
&
z_{it} \le l_t,
\quad \forall t \in \mathcal{T}_L, \, \forall i \in \mathcal{N}
\label{con:reg_leafuse} \\
&
\sum_{i \in \mathcal{N}} z_{it} \ge n_{\min} \, l_t,
\quad \forall t \in \mathcal{T}_L
\label{con:reg_minleaf} \\
&
\begin{aligned}
\mathbf{a}_m^\top (x_i + {} & \boldsymbol{\epsilon} - \epsilon_{\min}\mathbf{1})
+ \epsilon_{\min}
\le b_m \\
& + (1 + \epsilon_{\max})(1 - z_{it}), \\
& \forall m \in A_L(t), \, \forall t \in \mathcal{T}_L, \, \forall i \in \mathcal{N}
\end{aligned}
\label{con:reg_e} \\
&
\begin{aligned}
\mathbf{a}_m^\top x_i \ge {} & b_m - (1 - z_{it}), \\
& \forall m \in A_R(t), \, \forall t \in \mathcal{T}_L, \, \forall i \in \mathcal{N}
\end{aligned}
\label{con:reg_f} \\
&
\sum_{j=1}^{p} a_{jt} = d_t,
\quad \forall t \in \mathcal{T}_D
\label{con:reg_g} \\
&
0 \le b_t \le d_t,
\quad \forall t \in \mathcal{T}_D
\label{con:reg_h} \\
&
d_t \le d_{\mathrm{pa}(t)},
\quad \forall t \in \mathcal{T}_D \setminus \{1\}
\label{con:reg_i} \\
&
a_{jt}, d_t \in \{0, 1\},
\quad \forall j \in \mathcal{P}, \, \forall t \in \mathcal{T}_D
\label{con:reg_j} \\
&
c_t \in \mathbb{R},
\quad \forall t \in \mathcal{T}_L
\label{con:reg_k} \\
&
z_{it}, \, l_t \in \{0, 1\},
\quad \forall t \in \mathcal{T}_L, \, \forall i \in \mathcal{N}
\label{con:reg_l} \\
&
L_{i*}, f_i \in \mathbb{R},
\quad \forall i \in \mathcal{N}.
\label{con:reg_m}
\end{align}
\end{subequations}

At each decision node $t$, the one-hot selector $\mathbf{a}_t$
selects the split feature,
$b_t$ places the threshold, and $d_t$ indicates
whether the node applies an active split. At the leaves, $z_{it}$ assigns
sample $i$ to leaf $t$, $l_t$ marks whether leaf $t$ is used, and
constraints~\eqref{con:reg_leafuse} and \eqref{con:reg_minleaf} together
force every used leaf to contain at least $n_{\min}$ samples. Finally,
$c_t$ is the constant prediction of leaf $t$, $f_i$ is the model's
prediction for sample $i$, and $L_{i*}$ upper-bounds its squared error.

The big-$M$ constant $M_f$ and the perturbations
$\boldsymbol{\epsilon}, \epsilon_{\min}, \epsilon_{\max}$ encode the
axis-aligned routing logic, following the $[0,1]$-scaled formulation of
\citet{bertsimas2019ml}. Here $\epsilon_j$ is the
smallest positive gap between consecutive sorted values of feature $j$,
$\epsilon_{\min}$ and $\epsilon_{\max}$ are the extremes of these gaps,
and $M_f$ is any value at least the response range
$\max_{i} y_i - \min_{i} y_i$.

Solving Problem~\eqref{prob:main_reg} directly with CPLEX becomes computationally intractable as the dataset size and tree depth grow (see the Optimal Regression Trees (ORT) baseline of Section~\ref{sec:experiments}). Through Proposition~\ref{prop:activetree} and Lemma~\ref{lem:grid} in Section~\ref{sec:opti_form}, CEDAR solves Problem~\eqref{prob:main_reg} by returning a certified optimum of it, or a proven optimality gap at the time limit. Relaxing the routing constraints in Problem~\eqref{prob:main_reg} yields the proposed lower bound in Section~\ref{sec:freeleaf}, which further enhances the convergence performance of CEDAR.

\section{Optimality Function Reformulation}
\label{sec:opti_form}

Evaluating a tree in the MIQP requires solving an optimization problem over binary assignment variables. To make the search suitable for the GPU, this section restates Problem~\eqref{prob:main_reg} directly on trees and introduces the candidate-threshold grid and the sorted-order statistics that turn every split evaluation into an amortized constant-time arithmetic operation. 

\begin{algorithm}[tb]
\caption{CEDAR}
\label{alg:cedar}
\textbf{Input}: dataset $(X, Y)$, maximum depth $D$, penalty $\alpha$, minimum leaf size $n_{\min}$, small-gap cutoff $g_0$\\
\textbf{Output}: optimal tree $F^\star$; on timeout, the incumbent with a proven optimality gap
\begin{algorithmic}[1]
\STATE $(U, F^\star) \gets$ the better of the no-split tree ($J = \hat{L}$) and the CART warm start \alglabel{alg:init}
\STATE $B_{\max} \gets$ wave cap from the dataset and the device (Section~\ref{sec:bnb}) \alglabel{alg:cap}
\STATE evaluate the scout thresholds in waves of at most $B_{\max}$ \alglabel{alg:scout}
\STATE $\mathcal{Q} \gets$ gaps between evaluated thresholds, ordered by $\mathrm{Gap}_{\mathrm{LB}}$ \COMMENT{Eq.~\eqref{eq:composite-lb}} \alglabel{alg:queue}
\WHILE{$\mathcal{Q} \neq \emptyset$} \alglabel{alg:loop}
    \STATE $\mathcal{W} \gets \emptyset$
    \WHILE{$|\mathcal{W}| < B_{\max}$ \AND $\mathcal{Q} \neq \emptyset$}
        \STATE $(j_1, k_p, k_n) \gets \mathrm{pop}(\mathcal{Q})$ \alglabel{alg:pop}
        \IF{$\mathrm{Gap}_{\mathrm{LB}}(j_1, k_p, k_n) \ge U$} \alglabel{alg:prune}
            \STATE prune the interior of the gap \alglabel{alg:prunegap} \COMMENT{root-axis bound; $n_{\min} = 1$ costs if $n_{\min} > 1$}
        \ELSE
            \STATE add to $\mathcal{W}$ every interior threshold if the gap holds at most $g_0$, otherwise the two trisection points \alglabel{alg:sched}
        \ENDIF
    \ENDWHILE
    \STATE solve both sub-problems of every $k \in \mathcal{W}$ exactly on the GPU in one wave \COMMENT{inner-axis bounds, Section~\ref{sec:bnb}; $n_{\min} = 1$ costs if $n_{\min} > 1$} \alglabel{alg:wave}
    \FOR{$k \in \mathcal{W}$}
        \STATE update $(U, F^\star)$ and store $J^\star_L(k)$, $J^\star_R(k)$ as gap endpoint terms \alglabel{alg:update}
    \ENDFOR
    \STATE push sub-gaps with $\mathrm{Gap}_{\mathrm{LB}} < U$ into $\mathcal{Q}$ \alglabel{alg:push}
\ENDWHILE
\RETURN $F^\star$ \alglabel{alg:return}
\end{algorithmic}
\end{algorithm}

\begin{proposition}[Active-Tree Reformulation]\label{prop:activetree}
Problem~\eqref{prob:main_reg} is equivalent to the problem of minimizing
\begin{equation}
J(F) \;=\; \mathrm{SSE}(F) \;+\; \alpha \, \bigl|\mathcal{T}_D^\star(F)\bigr|,
\qquad \alpha = \lambda \hat{L},
\label{eq:activetree}
\end{equation}
over the axis-aligned trees $F$ of depth at most $D$ with at least
$n_{\min}$ training samples in every leaf, where
$\mathcal{T}_D^\star(F) \subseteq \mathcal{T}_D$ is the set of decision
nodes at which $F$ applies an active split, so that
$|\mathcal{T}_D^\star(F)| = R(F)$. The optimal value of
Problem~\eqref{prob:main_reg} equals $\hat{L}^{-1}$ times the optimal value of
Problem~\eqref{eq:activetree}. From any optimal solution of Problem~\eqref{prob:main_reg}
one obtains an optimal tree for Problem~\eqref{eq:activetree}, and from any
optimal tree an optimal solution of Problem~\eqref{prob:main_reg}, in both cases
inducing the same partition of the training samples.
\end{proposition}

The proof is in Appendix~\ref{sec:proof_prop1}.

 The candidate-threshold grid is defined as follows. For any feature $j \in \mathcal{P}$, let $x_i^j$ denote the $j$-th feature
of the $i$-th observation, and let $\sigma_j$ be the permutation
that sorts these values, $x_{\sigma_j(1)}^j \le \dots \le
x_{\sigma_j(n)}^j$. A candidate split at sorted position $k$ is considered
valid only if it separates strictly distinct feature values
($x_{\sigma_j(k)}^j < x_{\sigma_j(k+1)}^j$) and respects the
minimum-leaf-size parameter $n_{\min}$ on both sides
($k \ge n_{\min}$, $n - k \ge n_{\min}$), a condition the search
re-checks against the subset that reaches each deeper node. Its
threshold, denoted $\tau_{j,k}$, is placed at the midpoint of the two
separated values. Any threshold strictly between two consecutive
distinct values induces the same partition as their midpoint.

\begin{lemma}[Lossless Discretization]\label{lem:grid}
Every axis-aligned tree of depth at most $D$ that places at least
$n_{\min}$ training samples in every leaf admits an equivalent tree
whose splits all lie on the candidate grid: the two trees induce the
same partition of the training samples and the same value of
the objective of Problem~\eqref{eq:activetree}. The minima of Problem~\eqref{eq:activetree} over the
candidate grid and over all real-valued thresholds coincide.
\end{lemma}

The proof is in Appendix~\ref{sec:proof_lemgrid}.

The solver stores, for every feature $j$, the rank table
$\sigma_j^{-1}$ of sorted positions and the prefix sums of $y$ and
$y^2$ along the sorted order, which give the optimal within-leaf SSE of any subset $S \subseteq \mathcal{N}$, attained by the within-leaf mean:
\begin{equation}
\mathrm{LeafSSE}(S) = \sum_{i \in S} y_i^2 - \frac{1}{|S|}\left(\sum_{i \in S} y_i\right)^2
\label{eq:leafsse}
\end{equation}

These statistics are constant-time lookups when $S$ is contiguous in that order; otherwise a single running-sum sweep evaluates every candidate threshold of feature $j$ in amortized constant time (Appendix~\ref{sec:proof_lemgrid}).

Algorithm~\ref{alg:cedar} summarizes CEDAR, which minimizes the active-tree form (Problem~\eqref{eq:activetree}) by branch and bound over the gaps of the candidate-threshold grid (Lemma~\ref{lem:grid}). Sections~\ref{sec:lbs} and~\ref{sec:bnb} detail its bounds and its search, citing the lines of Algorithm~\ref{alg:cedar}.

\section{Lower Bound Calculation Techniques} \label{sec:lbs}

CEDAR prunes a threshold interval by constructing a lower bound on the cost of all possible thresholds within it. Specifically, Sub-Interval Pruning obtains it from the subtree optima at the interval ends, and the MIQP Relaxation relaxes Problem~\eqref{prob:main_reg} to add the error of the observations between them. Together they form the composite bound
\begin{equation}
\mathrm{Gap}_{\mathrm{LB}}(j_1, k_p, k_n)
\;=\;
\Delta_{\mathrm{SP}} + \Delta_{\mathrm{free}}.
\label{eq:composite-lb}
\end{equation}
Only $\Delta_{\mathrm{SP}}$ is always active, and
$\Delta_{\mathrm{free}}$ can be enabled per run. When $\mathrm{Gap}_{\mathrm{LB}}$ reaches the incumbent, the whole interval is discarded without evaluating its thresholds. Algorithm~\ref{alg:cedar} applies $\mathrm{Gap}_{\mathrm{LB}}$ at lines~\ref{alg:queue}, \ref{alg:prune} and~\ref{alg:push}, and the inner-axis bounds at line~\ref{alg:wave}.

\subsection{Sub-Interval Pruning}

Fixing a root feature $j_1 \in \mathcal{P}$ at a candidate split
position $k$ with threshold value $b_1 = \tau_{j_1, k}$ partitions
the observations into two subsets,
\begin{equation}
\begin{split}
\mathcal{N}_L(j_1, b_1) &= \{\, i \in \mathcal{N} : x_{i}^{j_1} < b_1 \,\}, \\
\mathcal{N}_R(j_1, b_1) &= \mathcal{N} \setminus \mathcal{N}_L(j_1, b_1),
\end{split}
\label{eq:root-partition}
\end{equation}
and decomposes the active-tree form of Problem~\eqref{eq:activetree} into
independent components:
\begin{equation}
J(F) \;=\; J\!\bigl( F_L \mid \mathcal{N}_L(j_1, b_1) \bigr) \;+\; J\!\bigl( F_R \mid \mathcal{N}_R(j_1, b_1) \bigr) \;+\; \alpha,
\label{eq:decomp}
\end{equation}
where $F_L$ and $F_R$ are the subtrees rooted at the left and right
children of the root and $J(\cdot \mid S)$ is the objective restricted
to a sample subset $S$, and $\alpha$ accounts for the root split. The bound applies to a \emph{gap}, an open
interval $(k_p, k_n)$ of candidate root threshold positions for a fixed
feature $j_1$, bounded by two already-evaluated thresholds at positions
$k_p$ and $k_n$. A split at position $k$ routes the first $k$ sorted
positions to the left, so splits at $k_p$ and $k_n$ fix the sides of
positions $1$ to $k_p$ and $k_n + 1$ to $n$, and the observations between
the two endpoint splits form the \emph{ambiguous} set:
\begin{equation}
\mathcal{A}(j_1, k_p, k_n) \;=\; \bigl\{\, \sigma_{j_1}(r) \,:\, k_p < r \le k_n \,\bigr\}.
\label{eq:ambiguous}
\end{equation}

Sub-Interval Pruning (SP) adapts the interval bound of ConTree
\cite{brita_optimal_2025} to the penalized regression objective. Let
$J^\star_L(k)$ and $J^\star_R(k)$ denote the optimal left- and
right-subtree costs of the root split at position $k$, so that
$J^\star(k) = J^\star_L(k) + J^\star_R(k) + \alpha$ is the objective of
the best tree whose root splits there by Eq.~\eqref{eq:decomp}. Moving the
threshold to the right only adds samples to the left side, and the right
side only loses samples. For $n_{\min} = 1$, the relaxation the bound
applies at every axis, the optimal subtree cost is monotone under sample
inclusion. Hence, for every interior position
$k_p < k < k_n$,
\begin{equation}
J^\star(k)
\;\ge\;
J^\star_L(k_p) + J^\star_R(k_n) + \alpha
\;=:\;
\Delta_{\mathrm{SP}}(j_1, k_p, k_n).
\label{eq:sp-bound}
\end{equation}

Both terms of Eq.~\eqref{eq:sp-bound} are evaluations the GPU has
already produced at the gap endpoints, so assembling the bound requires no
additional computation, and every subdivision narrows the gap
and tightens the bound. The same inclusion argument, applied to the two
halves of a child split, yields the bracket bounds used on every inner
threshold axis of Section~\ref{sec:bnb}. The proof is in Appendix~\ref{sec:proof_sp}.

\subsection{MIQP Relaxation} \label{sec:freeleaf}

The MIQP Relaxation bounds the error contribution of the
ambiguous set itself, yielding the \emph{free-leaf bound}
$\Delta_{\mathrm{free}}$ of Eq.~\eqref{eq:composite-lb}. Dropping  the
routing constraints~\eqref{con:reg_e}--\eqref{con:reg_f} from Problem~\eqref{prob:main_reg} decouples the
leaf-assignment variables $z_{it}$ of the ambiguous samples from the tree
geometry, so each ambiguous response may join whichever of the at most
$L = 2^D$ leaves of the complete tree fits it best. Under this relaxation,
the minimal squared error of
$\mathcal{A}$ is attained by partitioning its sorted responses into at
most $L$ contiguous groups, computed exactly in
$O(n_A L \log n_A)$ time for $n_A = |\mathcal{A}|$. Since
the endpoint terms of $\Delta_{\mathrm{SP}}$ account only for the
samples outside $\mathcal{A}$ and within-leaf errors are superadditive across disjoint groups,
the sum in Eq.~\eqref{eq:composite-lb} never charges an observation twice.
OSRT \citep{Zhang2023} proposed a similar approach, but it applies clustering to the unsplit leaves of a partial tree rather than to the ambiguous set of a gap.

This relaxation can be strengthened by conditioning on the
location of the root threshold within the gap, which restores part of the
discarded routing geometry. Every ambiguous sample ranked below the
threshold can only occupy the $L/2$ leaves of the left subtree, and every
sample ranked above it only the $L/2$ leaves of the right subtree. Anchoring a small set
of checkpoint positions inside $\mathcal{A}$ therefore splits it into a
prefix charged against $L/2$ leaves, a suffix charged against $L/2$
leaves, and only the central band charged against all $L$ leaves. The
minimum of these charges over the checkpoint intervals remains a valid
bound for every threshold in the gap.

In addition, maximal runs of observations tied on the root
feature fall entirely on one side of every threshold in the gap, so each
run is bounded independently against the $L/2$ leaves of a single subtree
and the per-run charges accumulate over the disjoint runs. All of
$\Delta_{\mathrm{free}}$ is computed on the host, so the stronger bound adds no GPU work. Appendix~\ref{sec:proof_freeleaf} proves this bound and Appendix~\ref{supp:ablation} evaluates it.

\begin{proposition}[Convergence of the Composite Bound]\label{prop:gapconv}
Let $n_{\min} = 1$ and $\omega = \max_i y_i - \min_i y_i$. For every gap
$(k_p, k_n)$ of a root feature $j_1$ and every candidate position $k$
with $k_p < k < k_n$,
\[
J^\star(k) - |\mathcal{A}|\,\omega^2
\;\le\; \mathrm{Gap}_{\mathrm{LB}}(j_1, k_p, k_n)
\;\le\; J^\star(k),
\]
where $\mathcal{A} = \mathcal{A}(j_1, k_p, k_n)$ is the ambiguous set
of Eq.~\eqref{eq:ambiguous}.
\end{proposition}

The composite bound therefore approaches the cost of every
threshold in the gap as subdivision shrinks the ambiguous set. The proof is in
Appendix~\ref{sec:proof_gapconv}.

\section{GPU-Enhanced Branch-and-Bound Search} \label{sec:bnb}

CEDAR's outer search runs branch and bound over the root
thresholds of the candidate grid (Algorithm~\ref{alg:cedar}, lines~\ref{alg:loop}--\ref{alg:return}).

The two sub-problems  of the root decomposition in Eq.~\eqref{eq:decomp} share no decisions,
so CEDAR solves them independently while the outer search runs. The
host explores the root thresholds while the GPU solves batches of
depth-$(D-1)$ sub-problems exactly.

\subsection{Best-First Search over Root Thresholds}

The search branches on the gaps $(k_p, k_n)$ of Section~\ref{sec:lbs}, and the composite
bound in Eq.~\eqref{eq:composite-lb} is valid for every tree whose root threshold lies inside a gap. It can therefore prune entire
contiguous ranges of root thresholds without evaluating a single one.

The search explores gaps in best-first order. A
global priority queue $\mathcal{Q}$ manages the active gaps, ordering them
by their composite lower bound $\mathrm{Gap}_{\mathrm{LB}}$ (Algorithm~\ref{alg:cedar}, line~\ref{alg:queue}).
Alongside the queue, CEDAR maintains an upper bound $U$ on the
optimal value of Problem~\eqref{eq:activetree}, initialized  at line~\ref{alg:init}, and $U$ improves monotonically as evaluated thresholds reveal
better trees (line~\ref{alg:update}). A \emph{scout phase} seeds the queue by evaluating a small set
of promising thresholds per feature together with the boundary extremes (line~\ref{alg:scout}),
so that every candidate threshold is interior to some bounded gap from
the start.

When the search pops a gap from $\mathcal{Q}$ (line~\ref{alg:pop}), it recomputes the
lower bound against the current incumbent $U$ and, if
$\mathrm{Gap}_{\mathrm{LB}} \ge U$, prunes the entire interval (line~\ref{alg:prune}).
Pruning a gap whose bound equals $U$ preserves optimality, since
no tree with its root threshold inside the gap can attain an objective
below $U$.
Otherwise, the search subdivides the gap according to its size
$g$, the number of candidate thresholds strictly inside it, (line~\ref{alg:sched}). For gaps with $g \le g_0$ it schedules every interior threshold
for evaluation. For larger gaps it instead trisects the interval,
scheduling exactly two interior thresholds, the
$\lfloor g/3 \rfloor$-th and the $\lfloor 2g/3 \rfloor$-th.
Trisection shrinks the ambiguous set of each sub-gap faster
than bisection, so the endpoint terms tighten sooner and the bound
converges in fewer  waves.

The search terminates when $\mathcal{Q}$ is exhausted (lines~\ref{alg:loop} and~\ref{alg:return}), at which
point the incumbent is proved globally optimal. Under a wall-clock
budget, the solver instead interrupts the running kernels
through a cooperative stop flag and returns the incumbent together with
a proven optimality gap, computed against a global
lower bound on Problem~\eqref{eq:activetree} that accounts for every unexplored
candidate. Appendix~\ref{supp:running} traces a full run.

\subsection{Batched-Wave Evaluation}

\begin{figure}[t]
\centering
\includegraphics[width=0.95\columnwidth]{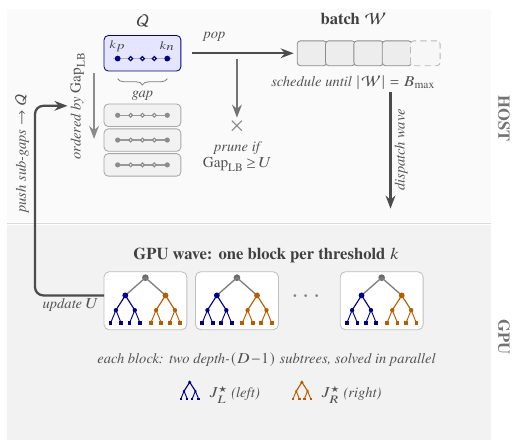}
\caption{The host--GPU cycle of the outer search: gaps popped
from $\mathcal{Q}$ are pruned against $U$ or batched into a wave; the
GPU solves both depth-$(D-1)$ sub-problems of every batched threshold,
and the results update $U$ and the sub-gaps pushed back into
$\mathcal{Q}$.}
\label{fig:bnb-gpu}
\end{figure}

While conventional branch-and-bound implementations evaluate
scheduled candidates sequentially on the CPU, such a design would
critically underutilize the massive parallel computing resources of a
GPU. To maximize hardware occupancy, CEDAR decouples candidate generation
from evaluation via a \emph{batched wave} architecture. The host
keeps popping promising gaps from $\mathcal{Q}$ and gathers the
scheduled thresholds of every popped gap into a unified execution batch (Algorithm~\ref{alg:cedar}, lines~\ref{alg:pop}--\ref{alg:sched}).
Once the batch reaches an adaptive threshold cap $B_{\max}$, the host
dispatches it to the GPU as a single coordinated execution wave that
solves the two depth-$(D-1)$ sub-problems of every batched threshold
exactly (line~\ref{alg:wave}), whose results update $U$ and the sub-gaps of $\mathcal{Q}$ (lines~\ref{alg:update}--\ref{alg:push}). The solver computes the wave cap $B_{\max}$ at runtime from the
dataset dimensions and current hardware telemetry (line~\ref{alg:cap}), balancing grid
occupancy against device memory. Batching thus introduces the knowledge-sharing
delay of parallel branch and bound, which lasts at most one wave and
affects only the root axis, since a tree found within a wave prunes
only from the next wave on. Figure~\ref{fig:bnb-gpu}
illustrates the complete host--GPU cycle.

CEDAR obtains these optima by applying the same
branch-and-bound treatment to every threshold axis of the subtree. A
node at depth $d$ contributes a child threshold axis of its own. The
solver first evaluates a small set of positions along that axis, and
each evaluation returns, besides its candidate objective, the optimal
cost of each of the two sub-problems the split induces, its left and
right \emph{halves}. For an unevaluated position bracketed by
two evaluated ones, the left-half cost of its left neighbor plus the
right-half cost of its right neighbor, plus the split penalty, is a
valid lower bound by the  inclusion argument 
that yields $\Delta_{\mathrm{SP}}$  in Eq.~\eqref{eq:sp-bound}. When $n_{\min} > 1$ the
bound instead uses the half costs of the relaxed problem with
$n_{\min} = 1$ (Algorithm~\ref{alg:cedar}, line~\ref{alg:wave}), since the constrained costs are not monotone under
sample inclusion and bounding with them could prune the optimum.
At the innermost axis the stored half costs also omit the inner split
penalties, since the sweep already produces these relaxed values and
omitting a penalty only loosens the bound. The solver discards every bracketed candidate whose
bound strictly exceeds the incumbent of that axis without evaluating it. Costs and bounds are computed in double precision.

Surviving candidates descend one level, and the innermost level
reduces to depth-1 stumps, resolved by the single running-sum sweep of
Section~\ref{sec:opti_form}. The host drives the outer axes, batching
surviving candidates as it batches root thresholds into waves, while the
kernels sample, prune, and sweep the innermost axes cooperatively. The
rank tables of Section~\ref{sec:opti_form} decide the side of any
observation with a single integer comparison, and each wave precomputes
prefix statistics of both root sides along every feature axis, so the
kernels obtain the statistics of any child split in constant time.

The scheme is independent of the target depth. Our
implementation instantiates it for $D \in \{2, 3, 4\}$. Depth 2 needs no
inner pruning at all, depth 3 prunes the child axis inside the kernels,
and depth 4 runs a host-side branch-and-bound over the child axis on top
of the in-kernel pruning of the grandchild axis. Every parallel
reduction resolves ties deterministically, so the tree a wave returns
does not depend on the order in which its candidates are evaluated.

\begin{table}[t]
\centering
\small
\setlength{\tabcolsep}{2.8pt}
\begin{tabular}{l rr rr rr}
\toprule
 & \multicolumn{2}{c}{Depth 2} & \multicolumn{2}{c}{Depth 3} & \multicolumn{2}{c}{Depth 4} \\
\cmidrule(lr){2-3} \cmidrule(lr){4-5} \cmidrule(lr){6-7}
Method & opt. & med.\,s & opt. & med.\,s & opt. & med.\,s \\
\midrule
CEDAR & \textbf{43} & 0.30 & \textbf{43} & 2.06 & \textbf{36} & 165 \\
Quant-BnB & \textbf{43} & 0.97 & 32 & 174 & -- & -- \\
ORT (MIQP) & 5 & 1{,}685 & 0 & -- & 0 & -- \\
STreeD all-thr. & 22 & 7.80 & 17 & 65 & 9 & 335 \\
OSRT all-thr. & 13 & 16 & 8 & 48 & 1 & 30  \\
\bottomrule
\end{tabular}
\caption{Methods searching for the optimal tree over continuous
features: datasets solved to a proven gap below 0.1\% (of 43) and
median runtime over solved datasets. Quant-BnB supports depths
2 and 3 only (--). Bold marks the most datasets solved at each depth.}
\label{tab:optimality}
\end{table}

\begin{table*}[t]
\centering
\small
\setlength{\tabcolsep}{3pt}
\begin{tabular}{l r r rrrr rrrr rrr}
\toprule
 & & & \multicolumn{4}{c}{Depth 2} & \multicolumn{4}{c}{Depth 3} & \multicolumn{3}{c}{Depth 4} \\
\cmidrule(lr){4-7} \cmidrule(lr){8-11} \cmidrule(lr){12-14}
Dataset & $n$ & $p$ & CEDAR & Q-BnB & \shortstack{STreeD\\all-thr.} & \shortstack{OSRT\\all-thr.} & CEDAR & Q-BnB & \shortstack{STreeD\\all-thr.} & \shortstack{OSRT\\all-thr.} & CEDAR & \shortstack{STreeD\\all-thr.} & \shortstack{OSRT\\all-thr.} \\
\midrule
Municipal Debt & 138.5K & 8 & \textbf{0.3} & 7.0 & OoM & TO & \textbf{21.1} & NS & OoM & OoM & \textbf{24{,}171} & OoM & OoM   \\
Mortgages & 214.1K & 4 & \textbf{0.3} & 1.0 & 0.9 & 5.9 & \textbf{0.5} & 59.3 & 1.0 & 11.6 & 11.9 & \textbf{1.2} & TO \\
Real Estate & 253.3K & 5 & \textbf{0.5} & 7.2 & OoM & OoM & \textbf{33.4} & NS & OoM & OoM & \textbf{24{,}214} & OoM & OoM  \\
Electric Vehicle & 264.6K & 9 & \textbf{0.5} & 4.0 & 784$^{*}$ & OoM & \textbf{4.1} & 409 & OoM & OoM & \textbf{300} & TO$^{*}$ & OoM \\
Warehouse Sales & 307.5K & 7 & \textbf{0.3} & 10.8 & OoM & TO & \textbf{15.0} & NS & OoM & OoM & \textbf{12{,}617} & OoM & OoM    \\
NYC Flights & 327.3K & 12 & \textbf{0.4} & 8.6 & OoM & TO & \textbf{7.9} & 883 & OoM & OoM & \textbf{9{,}919} & OoM & OoM \\
NAFLD2 & 400.1K & 10 & \textbf{0.4} & 20.7 & OoM & TO & \textbf{65.0} & TO & OoM & OoM & \textbf{17{,}116} & OoM & OoM    \\
Santiago Taxi & 452.2K & 5 & \textbf{0.7} & 211 & OoM & OoM & \textbf{5{,}309} & TO & OoM & OoM & TO & OoM & OoM \\
Household Power & 2.05M & 5 & \textbf{1.1} & 19.4 & OoM & OoM & \textbf{22.6} & 784 & OoM & OoM & \textbf{1{,}754} & OoM & OoM \\
Austrian Traffic & 7.10M & 8 & \textbf{4.5} & 1{,}024 & OoM & OoM & \textbf{2{,}266} & TO & OoM & OoM & TO & OoM & OoM \\
\bottomrule
\multicolumn{14}{@{}l}{\footnotesize{An asterisk marks a run that exceeded 128\,GB because the HPC scheduler did not enforce the memory limit.}} \\
\end{tabular}
\caption{Outcomes on the ten datasets with more than 100{,}000
samples. Cells show the runtime in seconds when the dataset is
solved, and otherwise the failure (TO time limit reached, OoM out of memory,
NS execution error or no result written). Q-BnB is Quant-BnB. $n$ is the size of the full dataset and $p$ its number of features.
Bold marks the fastest method of each dataset and depth.
ORT is not included, as it solves none of these datasets at any
depth.}
\label{tab:largescale}
\end{table*}

\section{Experiments} \label{sec:experiments}

We evaluate CEDAR on 43 public regression datasets against the
available alternatives: exact methods for continuous data, the direct
MIQP, binarized dynamic programming, and greedy induction. The
comparison addresses the three axes on which an optimal-tree solver
can be judged: how often it finds the optimal tree and proves it, how
fast, and at what problem sizes.

\subsection{Experimental Setup}

The benchmark contains 43 datasets ranging from 392 to 7.1 million
samples and from 2 to 59 continuous features. Each dataset is
split 70/30 into train and test, and
every solver receives the identical split. Every returned
tree is also scored on the test split, by its test MSE and by
$R^2 = 1 - \mathrm{MSE}_{\mathrm{test}} / \mathrm{Var}(y_{\mathrm{test}})$. The code
and the processed datasets that replicate all results are available at
\url{https://github.com/datalab-hua/CEDAR}. Not every solver exposes
a regularization penalty or a minimum leaf size, so we fix
$\lambda = 0$ and $n_{\min} = 1$, making train MSE the common
objective across methods. Appendix~\ref{supp:sweep} analyzes
the effect of both parameters on CEDAR at depths 2 and 3.
Time budgets are 1\,h, 4\,h, and 12\,h at depths 2, 3, and 4 respectively.
CEDAR runs on a single NVIDIA A100 80GB; all CPU baselines run on an
AMD EPYC 9754. Quant-BnB, STreeD, and CART have no parallel
execution and run on one core, OSRT and ORT run on 32 cores, and
CEDAR runs on one core plus the GPU. Appendix~\ref{supp:energy} compares
the energy of these runs. To isolate the effect of the GPU, we also run the same search on the
CPU (\texttt{-{}-device cpu}, Appendix~\ref{supp:cpu}) with 32 threads and
on a single core, under the same time budgets. With 32
threads, CEDAR certifies 43, 41, and 34 datasets at depths 2, 3, and 4, with a median
runtime 0.18, 8.9, and 1.92 times that of the A100. The CPU is faster at depth 2 because
the GPU time includes creating the CUDA context, about 0.2\,s, which dominates runs of a
fraction of a second.

We compare against Quant-BnB \citep{mazumder_quant_2022}, the direct
MIQP of the Preliminaries (ORT) \citep{bertsimas2019ml} solved with
CPLEX Studio 2212, and greedy CART \citep{breiman_classification_1984}
as implemented by scikit-learn's \texttt{DecisionTreeRegressor} 1.5.1
(Python 3.12.7). For the dynamic-programming solvers STreeD, as
implemented by pystreed 1.3.8 \citep{vanderlinden_necessary_2023, van_den_bos_2024}, and OSRT 0.2.2 \citep{Zhang2023}, we run
two binarization regimes per solver and depth. The first is
gradient-boosted threshold guessing following
\citet{mctavish_fast_2022}: a gradient-boosted ensemble is fit on the
training split and the thresholds selected by its splits become the
candidate set, over a grid of nine configurations combining 10, 20,
or 50 estimators with maximum depth 1, 2, or 3. The second, which we
refer to as all-thresholds binarization, encodes every candidate
threshold of the training data and is the only regime whose
optimality guarantee transfers to the continuous problem. Since the
guessed candidate set changes with the ensemble configuration, we
report for every dataset the configuration that reaches the lowest
train MSE and, in case of ties, the fastest one. The runtime of a
binarized solver includes the time spent binarizing the data. A
dataset counts as solved when the proven optimality gap falls below
0.1\%. This optimality gap is a reporting criterion common to all
methods, while CEDAR always closes the gap completely, since
Algorithm~\ref{alg:cedar} has no tolerance stop and every solved run
ends on an empty queue at the exact optimum. The same 0.1\% value serves as the tie
tolerance of every train-error comparison, and differences below it
count as equal.

\begin{table*}[t]
\centering
\small
\setlength{\tabcolsep}{4pt}
\begin{tabular}{l@{\;}l rrr rrr rrr}
\toprule
 & & \multicolumn{3}{c}{Depth 2} & \multicolumn{3}{c}{Depth 3} & \multicolumn{3}{c}{Depth 4} \\
\cmidrule(lr){3-5} \cmidrule(lr){6-8} \cmidrule(lr){9-11}
\multicolumn{2}{l}{Method} & train & test & time & train & test & time & train & test & time \\
\midrule
CART &  & 28/15/0 & 24/10/9 & 0.09$\times$ & 40/3/0 & 30/3/10 & $<$0.01$\times$ & 42/1/0 & 30/2/11 & $<$0.01$\times$ \\
STreeD & guess. & 4/39/0 & 4/33/6 & 1.78$\times$ & 18/25/0 & 9/23/11 & 1.46$\times$ & 32/11/0 & 12/12/19 & 0.16$\times$ \\
 & all-thr. & 21/22/0 & 21/22/0 & 28$\times$ & 24/19/0 & 26/15/2 & 238$\times$ & 29/14/0 & 30/12/1 & 272$\times$ \\
OSRT & guess. & 8/35/0 & 7/29/7 & 12$\times$ & 26/17/0 & 16/16/11 & 5.28$\times$ & 39/4/0 & 24/2/17 & 1.39$\times$ \\
 & all-thr. & 30/13/0 & 30/12/1 & 67$\times$ & 36/7/0 & 37/5/1 & 93$\times$ & 39/4/0 & 39/4/0 & 17{,}563$\times$    \\
\bottomrule
\end{tabular}
\caption{Head-to-head comparison of the returned trees over
the 43 datasets.
Train counts the datasets where the row method ends worse,
equal within 0.1\%, and better than CEDAR on train error,
test counts the same on test error,
and a method that returns no tree counts as worse. Time is the median
runtime relative to CEDAR over the datasets with a returned tree.}
\label{tab:scoreboard}
\end{table*}

\subsection{Closing the Optimality Gap}

Table~\ref{tab:optimality} summarizes how many of the 43 datasets
each method solves at each depth, together with the median runtime
over the solved instances. CEDAR solves the entire benchmark at
depths 2 and 3, and all but seven datasets at depth 4, returning on
the remainder the best tree found together with a proven bound on
its gap.

ORT certifies five datasets at depth 2, the largest holding
1{,}503 samples. Except for one depth-2 run, all its other runs that return a tree reach the time limit with
the proven gap still above 99.9\%.
Quant-BnB loses eleven depth-3 datasets to timeouts and execution errors, and the failures of the all-thresholds encodings mostly leave no tree, and in most cases after exhausting memory.

\begin{figure}[t]
\centering
\includegraphics[width=\columnwidth]{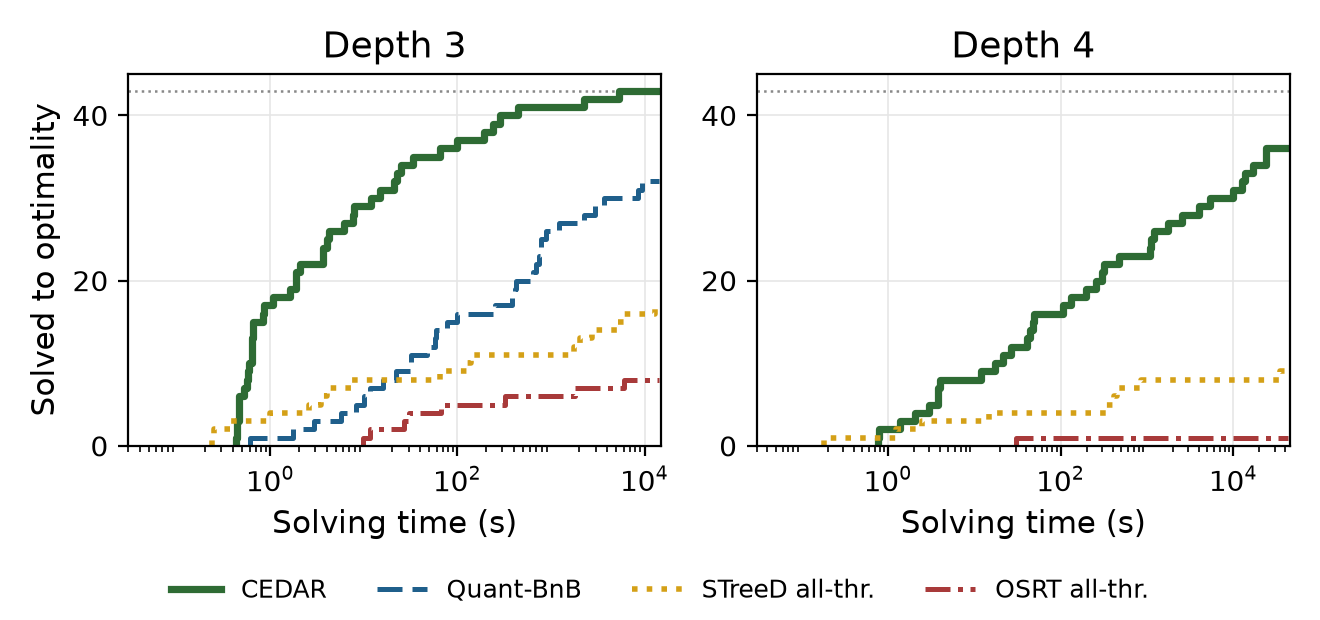}
\caption{Datasets solved to optimality as a function of the solving
time per dataset at depths 3 (left) and 4 (right). A dataset counts
as solved once its proven gap is below 0.1\%.}
\label{fig:cactus}
\end{figure}

Figure~\ref{fig:cactus} plots
the number of datasets solved to
optimality as a function of the solving time. From the time of its
first solved dataset onward, the CEDAR curve stays above those of
Quant-BnB, STreeD, and OSRT at both depths. At depth 3, CEDAR
completes the entire benchmark after 88 minutes, Quant-BnB needs
2.6 hours to reach the 32 datasets it proves, and the STreeD and
OSRT encodings stop at 17 and 8. At depth 4, CEDAR continues
solving datasets throughout the twelve-hour window and ends at 36 of
the 43, while STreeD and OSRT end at 9 and 1, respectively.

\begin{table}[t]
\centering
\small
\setlength{\tabcolsep}{2.0pt}
\begin{tabular}{cc rrrr rrr}
\toprule
 & & \multicolumn{4}{c}{Certified (of 43)} & \multicolumn{3}{c}{Speedup} \\
\cmidrule(lr){3-6} \cmidrule(lr){7-9}
$n_{\min}$ & $D$ & CEDAR & STreeD & OSRT & ORT & STreeD & OSRT & ORT \\
\midrule
{1} & 2 & 43 & 18 & 14 & 3 & 4$\times$ & 38$\times$ & 8{,}094$\times$ \\
1 & 3 & 42 & 16 & 8 & 0 & 78$\times$ & 82$\times$ & n/a \\
5\% & 2 & 43 & 18 & -- & 4 & 3$\times$ & -- & 5{,}327$\times$ \\
5\% & 3 & 40 & 16 & -- & 0 & 50$\times$ & -- & n/a \\
\bottomrule
\end{tabular}
\caption{Regularized objective, $\lambda = 0.01$. Datasets
certified by each method and median speedup of CEDAR where both certify.
OSRT has no minimum leaf size (--), and n/a marks a speedup with no
dataset certified by both. STreeD and OSRT use all-thresholds binarization.}
\label{tab:regularized}
\end{table}

Table~\ref{tab:largescale} follows the ten datasets with more than
100{,}000 samples across the three depths. Increasing the depth
affects each method differently. Quant-BnB solves all ten datasets
at depth 2 and four of them at depth 3. The all-thresholds
encodings fail on the other eight datasets at every depth. Mortgages, whose features
take few distinct values, is the only large dataset STreeD solves at
every depth, with Electric Vehicle solved only at depth 2.

CEDAR is the only method whose coverage persists as the
depth grows. It solves all ten datasets at depths 2 and 3, and
eight of them at depth 4. It searches
the original continuous data directly, without building an enlarged
representation of the dataset, so its persistent memory depends only on the dataset and the depth, and each wave adapts to the free device memory. It records no memory failure across the
entire benchmark, nor on an A40 48GB and a Titan RTX 24GB (Appendix~\ref{supp:gpus}), and on the A100 80GB its only unsolved large instances are the two depth-4 timeouts on Santiago Taxi and Austrian Traffic.
For CEDAR the cost of depth is measured in time alone.
In Appendix~\ref{supp:ablation-search}, we identify the components that speed up CEDAR through an
ablation. Replacing the batched wave with one root threshold per wave makes it
11.1$\times$ slower in geometric mean on the 17 datasets whose default run
takes 5\,s or more, a lower bound since two of these runs reach the 4\,h limit,
and removing the Sub-Interval bound at the root makes it 8.9$\times$ slower in
geometric mean on the 38 datasets it still certifies.

Table~\ref{tab:regularized} repeats the comparison under the
regularized objective, with $\lambda = 0.01$ and $n_{\min}$ of 1 or 5\%
of the training samples, against the exact solvers that expose these
parameters, with the rest of the experimental setup unchanged. CEDAR again certifies the most datasets and is faster on the
datasets that both certify. No tree returned by a baseline, including those
that stop at the time limit, reaches a lower objective.

\subsection{Error of the Returned Trees}

Table~\ref{tab:scoreboard} demonstrates the consistent superiority of CEDAR across all 43 datasets. Among all trees returned by the competing methods—including incumbent solutions produced before timeout—no method achieves a lower train error than CEDAR at any tree depth. The advantage becomes increasingly pronounced as the depth grows. At depth 2, threshold-guessing variants of STreeD and OSRT produce solutions within 0.1\% of CEDAR on 39 and 35 datasets, respectively; however, these counts drop sharply to 25 and 17 at depth 3, and to only 11 and 4 at depth 4, indicating that CEDAR scales substantially better as model complexity increases. In contrast, CART yields strictly worse solutions on 28, 40, and 42 datasets at depths 2, 3, and 4, respectively.

Relative to the train error of the trees CEDAR returns, half of
the STreeD guessing runs at depth 4 end more than 0.33\% higher and a
quarter end more than 0.9\% higher, with a worst case of 173\%. The
differences are larger for OSRT guessing, whose upper quartile lies
at 12.3\% with a worst case of 491\%, and larger still for CART,
whose median alone is 8.9\%. At depths 2 and 3 the differences
shrink, with the same ordering of the methods. Without a certificate, the all-thresholds encodings may stop
short of the trees CEDAR returns. At depth 4, six of the STreeD incumbents
end between 0.4\% and 241\% above them. Appendix~\ref{supp:excess} summarizes these
distributions per method and depth, on the datasets CEDAR solves.

The advantage of CEDAR over CART carries over to the test
split. Its tree ends below CART on test error on most datasets at
every depth (Table~\ref{tab:scoreboard}), and its median test $R^2$
exceeds that of CART at depths 3 and 4 (0.59 against 0.55 at depth
4). The trees of STreeD guessing, in contrast, end below the trees CEDAR returns on test error more often than above them at every depth, 19
against 12 at depth 4, consistent with the coarser candidate set
acting as a regularizer. Their median test $R^2$ nevertheless never
exceeds that of CEDAR, and OSRT guessing ends above CEDAR more often
than below at depth 4. Test error thus depends on
the objective and the candidate set rather than on how well a fixed
objective is solved; under the leaf-size constraint
$n_{\min} = 1\%$, the remaining losses of CEDAR against CART are
small and concentrate on small datasets, as Appendix~\ref{supp:sweep}
shows.

On time, CART keeps its speed at every depth and pays for it
with the largest errors of the comparison. Threshold guessing holds
no time advantage at depths 2 and 3, where the median guessing run of
either solver takes 1.5 to 12 times longer than CEDAR, so at these
depths CEDAR delivers the certified optimum in less time than the
median guessing run. At depth 4 the median STreeD guessing run takes
about a sixth of CEDAR's time and gives up the certificate, with half
of its trees ending more than 0.33\% above the trees CEDAR returns. The
full per-dataset runtimes and train errors for every solver, depth,
and binarization regime are provided in Appendix~\ref{supp:optimality}, and the dataset descriptions in Appendix~\ref{supp:datasets}.

\section{Conclusion}

This paper presented CEDAR, a GPU-native branch-and-bound solver
that learns provably optimal regression trees directly over
continuous features. The solver decomposes the problem along the
root threshold, evaluates thousands of sub-problems per wave on the
GPU, and prunes the search with lower bounds applied at the root and
inside every subtree.

The experiments show that optimality on continuous data can be
proven at depths and sample sizes beyond the reach of the existing
methods, and that in the cases where CEDAR cannot guarantee
optimality, it returns an incumbent tree that matches or improves on
the tree of every faster method. CEDAR is limited to axis-aligned
splits with constant leaf predictions under the squared-error
objective. The search extends unchanged to deeper trees, and the
depth-4 runtimes on the largest datasets mark the practical frontier
of a single GPU. Future work includes linear regression models at
the leaves, multi-GPU search, and tighter lower bounds for the
deeper levels of the tree.

\bibliography{cites}

\begin{thebibliography}{73}
\providecommand{\natexlab}[1]{#1}

\bibitem[{Ac{\i} and Avc{\i}(2016)}]{aci2016carbon}
Ac{\i}, M.; and Avc{\i}, M. 2016.
\newblock Artificial neural network approach for atomic coordinate prediction
  of carbon nanotubes.
\newblock \emph{Applied Physics A}, 122(6): 631.

\bibitem[{Aghaei, Gómez, and Vayanos(2025)}]{aghaei_strong_2025}
Aghaei, S.; Gómez, A.; and Vayanos, P. 2025.
\newblock Strong {Optimal} {Classification} {Trees}.
\newblock \emph{Operations Research}, 73(4): 2223--2241.
\newblock Publisher: INFORMS.

\bibitem[{Aglin, Nijssen, and Schaus(2020)}]{aglin_learning_2020}
Aglin, G.; Nijssen, S.; and Schaus, P. 2020.
\newblock Learning {Optimal} {Decision} {Trees} {Using} {Caching}
  {Branch}-and-{Bound} {Search}.
\newblock \emph{Proceedings of the AAAI Conference on Artificial Intelligence},
  34(04): 3146--3153.
\newblock Number: 04.

\bibitem[{Allen et~al.(2018)Allen, Therneau, Larson, Coward, Somers, and
  Kamath}]{allen2018nafld}
Allen, A.~M.; Therneau, T.~M.; Larson, J.~J.; Coward, A.; Somers, V.~K.; and
  Kamath, P.~S. 2018.
\newblock Nonalcoholic Fatty Liver Disease Incidence and Impact on Metabolic
  Burden and Death: A 20 Year Community Study.
\newblock \emph{Hepatology}, 67(5): 1726--1736.

\bibitem[{Anagnostopoulos(2018)}]{anagnostopoulos2018query}
Anagnostopoulos, C. 2018.
\newblock {Query Analytics Workloads Dataset}.
\newblock UCI Machine Learning Repository.

\bibitem[{Arzamasov(2018)}]{arzamasov2018}
Arzamasov, V. 2018.
\newblock Electrical Grid Stability Simulated Data.
\newblock
  \url{https://archive.ics.uci.edu/dataset/471/electrical+grid+stability+simulated+data}.

\bibitem[{Ballabio et~al.(2014)Ballabio, Cassotti, Consonni, and
  Todeschini}]{qsar_aquatic2014}
Ballabio, D.; Cassotti, M.; Consonni, V.; and Todeschini, R. 2014.
\newblock QSAR Aquatic Toxicity.
\newblock \url{https://archive.ics.uci.edu/dataset/505/qsar+aquatic+toxicity}.

\bibitem[{Ballabio et~al.(2015)Ballabio, Cassotti, Consonni, and
  Todeschini}]{qsar_fish2015}
Ballabio, D.; Cassotti, M.; Consonni, V.; and Todeschini, R. 2015.
\newblock QSAR Fish Toxicity.
\newblock \url{https://archive.ics.uci.edu/dataset/504/qsar+fish+toxicity}.

\bibitem[{Bates et~al.(2015)Bates, M{\"a}chler, Bolker, and
  Walker}]{bates2015lme4}
Bates, D.; M{\"a}chler, M.; Bolker, B.; and Walker, S. 2015.
\newblock Fitting Linear Mixed-Effects Models Using {lme4}.
\newblock \emph{Journal of Statistical Software}, 67(1): 1--48.

\bibitem[{Benny(2024)}]{benny2024csvdata}
Benny, O. 2024.
\newblock {CSV data}.

\bibitem[{Bertsimas and Dunn(2017)}]{Bertsimas2017}
Bertsimas, D.; and Dunn, J. 2017.
\newblock Optimal classification trees.
\newblock \emph{Machine Learning}, 106(7): 1039--1082.

\bibitem[{Bertsimas and Dunn(2019)}]{bertsimas2019ml}
Bertsimas, D.; and Dunn, J. 2019.
\newblock \emph{Machine Learning Under a Modern Optimization Lens}.
\newblock Belmont, MA, USA: Dynamic Ideas LLC.
\newblock ISBN 978-1-73378-850-2.

\bibitem[{Bertsimas, Dunn, and Wang(2021)}]{bertsimas_near-optimal_2021}
Bertsimas, D.; Dunn, J.; and Wang, Y. 2021.
\newblock Near-optimal Nonlinear Regression Trees.
\newblock \emph{Operations Research Letters}, 49(2): 201--206.

\bibitem[{Bielski et~al.(2024)Bielski, Eismont, Bach, Leiser, Kottonau, and
  B{\"o}hm}]{bielski2024knowledge}
Bielski, P.; Eismont, A.; Bach, J.; Leiser, F.; Kottonau, D.; and B{\"o}hm, K.
  2024.
\newblock Knowledge-Guided Learning of Temporal Dynamics and its Application to
  Gas Turbines.
\newblock In \emph{Proceedings of the 15th ACM International Conference on
  Future and Sustainable Energy Systems (e-Energy '24)}, 279--290.

\bibitem[{Breiman et~al.(1984)Breiman, Friedman, Olshen, and
  Stone}]{breiman_classification_1984}
Breiman, L.; Friedman, J.~H.; Olshen, R.~A.; and Stone, C.~J. 1984.
\newblock \emph{Classification and Regression Trees}.
\newblock Belmont, CA: Wadsworth International Group.

\bibitem[{Brita, van~der Linden, and Demirović(2025)}]{brita_optimal_2025}
Brita, C.~E.; van~der Linden, J. G.~M.; and Demirović, E. 2025.
\newblock Optimal Classification Trees for Continuous Feature Data Using
  Dynamic Programming with Branch-and-Bound.
\newblock \emph{Proceedings of the AAAI Conference on Artificial Intelligence},
  39(11): 11131--11139.

\bibitem[{Brooks, Pope, and Marcolini(1989)}]{airfoil1989}
Brooks, T.~F.; Pope, D.~S.; and Marcolini, M.~A. 1989.
\newblock Airfoil Self-Noise.
\newblock \url{https://archive.ics.uci.edu/dataset/291/airfoil+self+noise}.

\bibitem[{Camacho(n.d.)}]{camacho_elevators}
Camacho, R. n.d.
\newblock {Elevators}: {F16} Aircraft Control Regression Dataset.
\newblock Distributed via L. Torgo's Regression Datasets Collection,
  \url{http://www.dcc.fc.up.pt/~ltorgo/Regression/DataSets.html}.

\bibitem[{Candanedo, Feldheim, and Deramaix(2017)}]{candanedo2017appliances}
Candanedo, L.~M.; Feldheim, V.; and Deramaix, D. 2017.
\newblock Data driven prediction models of energy use of appliances in a
  low-energy house.
\newblock \emph{Energy and Buildings}, 140: 81--97.

\bibitem[{Coleman(1986)}]{pollen1986}
Coleman, D. 1986.
\newblock Pollen Data.
\newblock ASA Statistical Graphics Exposition.
\newblock Synthetic dataset; distributed via PMLB at
  \url{https://epistasislab.github.io/pmlb/profile/529_pollen.html}.

\bibitem[{{Connecticut OPM}(2024)}]{ctopm_realestate_sales}
{Connecticut OPM}. 2024.
\newblock Real Estate Sales 2001--2022 GL.
\newblock State of Connecticut Open Data Portal (data.ct.gov).
\newblock Dataset ID 5mzw-sjtu. Collected under Conn. Gen. Stat. \S\S\,10-261a,
  10-261b.

\bibitem[{Date and Nagi(2019)}]{date_level_2019}
Date, K.; and Nagi, R. 2019.
\newblock Level 2 Reformulation Linearization Technique-Based Parallel
  Algorithms for Solving Large Quadratic Assignment Problems on Graphics
  Processing Unit Clusters.
\newblock \emph{INFORMS Journal on Computing}, 31(4): 771--789.

\bibitem[{Demirović et~al.(2022)Demirović, Lukina, Hebrard, Chan, Bailey,
  Leckie, Ramamohanarao, and Stuckey}]{demirovic_murtree_2022}
Demirović, E.; Lukina, A.; Hebrard, E.; Chan, J.; Bailey, J.; Leckie, C.;
  Ramamohanarao, K.; and Stuckey, P.~J. 2022.
\newblock {MurTree}: {Optimal} {Decision} {Trees} via {Dynamic} {Programming}
  and {Search}.
\newblock \emph{Journal of Machine Learning Research}, 23(26): 1--47.

\bibitem[{{DMS Consulting}(2020)}]{dmsconsulting2020municipal}
{DMS Consulting}. 2020.
\newblock Municipal Debt Risk Analysis.
\newblock Kaggle.
\newblock South African local-government billing data; predicting bad debt.
  Original file MunicipalDebtAnalysis.csv, 138{,}509 accounts, 16 columns.

\bibitem[{Fanaee-T(2013)}]{bike_sharing_275}
Fanaee-T, H. 2013.
\newblock Bike Sharing.
\newblock \url{https://archive.ics.uci.edu/dataset/275/bike+sharing+dataset}.

\bibitem[{Fernandes, Vinagre, and Cortez(2015)}]{fernandes2015news}
Fernandes, K.; Vinagre, P.; and Cortez, P. 2015.
\newblock A Proactive Intelligent Decision Support System for Predicting the
  Popularity of Online News.
\newblock In \emph{Progress in Artificial Intelligence (EPIA 2015)}, volume
  9273 of \emph{Lecture Notes in Computer Science}, 535--546. Springer.

\bibitem[{Fetter(2013)}]{fetter2013mortgage}
Fetter, D.~K. 2013.
\newblock How Do Mortgage Subsidies Affect Home Ownership? Evidence from the
  Mid-Century {GI} Bills.
\newblock \emph{American Economic Journal: Economic Policy}, 5(2): 111--147.
\newblock Data via R package \texttt{causaldata} (Huntington-Klein); original
  microdata from IPUMS U.S. Census.

\bibitem[{Friedman(1991)}]{friedman1991mars}
Friedman, J.~H. 1991.
\newblock Multivariate Adaptive Regression Splines.
\newblock \emph{The Annals of Statistics}, 19(1): 1--67.

\bibitem[{Gmys(2022)}]{gmys_exactly_2022}
Gmys, J. 2022.
\newblock Exactly Solving Hard Permutation Flowshop Scheduling Problems on
  Peta-Scale {GPU}-Accelerated Supercomputers.
\newblock \emph{INFORMS Journal on Computing}, 34(5): 2502--2522.

\bibitem[{G{\"o}bel and Munzert(2022)}]{gobel2022cld}
G{\"o}bel, S.; and Munzert, S. 2022.
\newblock The Comparative Legislators Database.
\newblock \emph{British Journal of Political Science}, 52(3): 1398--1408.

\bibitem[{Hall et~al.(2009)Hall, Frank, Holmes, Pfahringer, Reutemann, and
  Witten}]{hall2009weka}
Hall, M.; Frank, E.; Holmes, G.; Pfahringer, B.; Reutemann, P.; and Witten,
  I.~H. 2009.
\newblock The {WEKA} Data Mining Software: An Update.
\newblock \emph{ACM SIGKDD Explorations Newsletter}, 11(1): 10--18.

\bibitem[{Hebrail and Berard(2006)}]{hebrail2006household}
Hebrail, G.; and Berard, A. 2006.
\newblock Individual Household Electric Power Consumption.
\newblock UCI Machine Learning Repository.

\bibitem[{Heredia, Moreno, and Yushimito(2022)}]{heredia2022taxi}
Heredia, C.; Moreno, S.; and Yushimito, W.~F. 2022.
\newblock Characterization of Mobility Patterns With a Hierarchical Clustering
  of Origin-Destination {GPS} Taxi Data.
\newblock \emph{{IEEE} Transactions on Intelligent Transportation Systems},
  23(8): 12700--12710.

\bibitem[{Hua, Ren, and Cao(2022)}]{hua_scalable_2022}
Hua, K.; Ren, J.; and Cao, Y. 2022.
\newblock A {Scalable} {Deterministic} {Global} {Optimization} {Algorithm} for
  {Training} {Optimal} {Decision} {Tree}.
\newblock \emph{Advances in Neural Information Processing Systems}, 35:
  8347--8359.

\bibitem[{Hyafil and Rivest(1976)}]{hyafil_constructing_1976}
Hyafil, L.; and Rivest, R.~L. 1976.
\newblock Constructing optimal binary decision trees is {NP}-complete.
\newblock \emph{Information Processing Letters}, 5(1): 15--17.

\bibitem[{Jurczuk, Czajkowski, and
  Kretowski(2017)}]{jurczuk_gpuaccelerated_2017}
Jurczuk, K.; Czajkowski, M.; and Kretowski, M. 2017.
\newblock {GPU}-Accelerated Evolutionary Induction of Regression Trees.
\newblock In \emph{Theory and Practice of Natural Computing (TPNC)}, volume
  10687 of \emph{Lecture Notes in Computer Science}. Springer.

\bibitem[{Kaya, T{\"u}fekci, and Uzun(2019)}]{kaya2019gasturbine}
Kaya, H.; T{\"u}fekci, P.; and Uzun, E. 2019.
\newblock Predicting {CO} and {NO}$_x$ emissions from gas turbines: novel data
  and a benchmark {PEMS}.
\newblock \emph{Turkish Journal of Electrical Engineering and Computer
  Sciences}, 27(6): 4783--4796.

\bibitem[{Komusiewicz et~al.(2023)Komusiewicz, Kunz, Sommer, and
  Sorge}]{komusiewicz_computing_2023}
Komusiewicz, C.; Kunz, P.; Sommer, F.; and Sorge, M. 2023.
\newblock On Computing Optimal Tree Ensembles.
\newblock In \emph{Proceedings of the 40th International Conference on Machine
  Learning}, volume 202 of \emph{Proceedings of Machine Learning Research},
  17364--17374. PMLR.

\bibitem[{Lalami and El-Baz(2012)}]{lalami_gpu_2012}
Lalami, M.~E.; and El-Baz, D. 2012.
\newblock {GPU} Implementation of the Branch and Bound Method for Knapsack
  Problems.
\newblock In \emph{2012 IEEE 26th International Parallel and Distributed
  Processing Symposium Workshops {\&} PhD Forum}, 1769--1777.

\bibitem[{Lantz(2013)}]{insurance_lantz}
Lantz, B. 2013.
\newblock Medical Cost Personal Dataset (Insurance).
\newblock
  \url{https://github.com/stedy/Machine-Learning-with-R-datasets/blob/master/insurance.csv}.
\newblock From: Machine Learning with R, 2nd ed., Packt Publishing.

\bibitem[{Lin et~al.(2020)Lin, Zhong, Hu, Rudin, and Seltzer}]{Lin2020}
Lin, J.; Zhong, C.; Hu, D.; Rudin, C.; and Seltzer, M. 2020.
\newblock Generalized and Scalable Optimal Sparse Decision Trees.
\newblock In III, H.~D.; and Singh, A., eds., \emph{Proceedings of the 37th
  International Conference on Machine Learning}, volume 119 of
  \emph{Proceedings of Machine Learning Research}, 6150--6160. PMLR.

\bibitem[{Lo et~al.(2014)Lo, Chang, Sheu, Chiu, and Yuan}]{lo_cudt_2014}
Lo, W.-T.; Chang, Y.-S.; Sheu, R.-K.; Chiu, C.-C.; and Yuan, S.-M. 2014.
\newblock {CUDT}: A {CUDA} Based Decision Tree Algorithm.
\newblock \emph{The Scientific World Journal}, 2014.

\bibitem[{Mazumder, Meng, and Wang(2022)}]{mazumder_quant_2022}
Mazumder, R.; Meng, X.; and Wang, H. 2022.
\newblock {Quant-BnB}: A Scalable Branch-and-Bound Method for Optimal Decision
  Trees with Continuous Features.
\newblock In \emph{Proceedings of the 39th International Conference on Machine
  Learning}, volume 162 of \emph{Proceedings of Machine Learning Research},
  15255--15277. PMLR.

\bibitem[{McTavish et~al.(2022)McTavish, Zhong, Achermann, Karimalis, Chen,
  Rudin, and Seltzer}]{mctavish_fast_2022}
McTavish, H.; Zhong, C.; Achermann, R.; Karimalis, I.; Chen, J.; Rudin, C.; and
  Seltzer, M. 2022.
\newblock Fast Sparse Decision Tree Optimization via Reference Ensembles.
\newblock \emph{Proceedings of the AAAI Conference on Artificial Intelligence},
  36(9): 9604--9613.

\bibitem[{Mienye and Jere(2024)}]{mienye_survey_2024}
Mienye, I.~D.; and Jere, N. 2024.
\newblock A {Survey} of {Decision} {Trees}: {Concepts}, {Algorithms}, and
  {Applications}.
\newblock \emph{IEEE Access}, 12: 86716--86727.

\bibitem[{Mitchell and Frank(2017)}]{mitchell_accelerating_2017}
Mitchell, R.; and Frank, E. 2017.
\newblock Accelerating the {XGBoost} Algorithm using {GPU} Computing.
\newblock \emph{PeerJ Computer Science}, 3: e127.

\bibitem[{{Montgomery County of
  Maryland}(2017)}]{montgomery_warehouse_retail_sales}
{Montgomery County of Maryland}. 2017.
\newblock Warehouse and Retail Sales.
\newblock Montgomery County Open Data Portal (dataMontgomery), dataset
  v76h-r7br.
\newblock Public domain; also mirrored on data.gov.

\bibitem[{Nash et~al.(1994)Nash, Sellers, Talbot, Cawthorn, and
  Ford}]{abalone1994}
Nash, W.; Sellers, T.; Talbot, S.; Cawthorn, A.; and Ford, W. 1994.
\newblock Abalone.
\newblock \url{https://archive.ics.uci.edu/dataset/1/abalone}.

\bibitem[{Ohlsson and Johansson(2010)}]{ohlsson2010nonlife}
Ohlsson, E.; and Johansson, B. 2010.
\newblock \emph{Non-Life Insurance Pricing with Generalized Linear Models}.
\newblock EAA Lecture Notes. Berlin, Heidelberg: Springer.
\newblock ISBN 978-3-642-10790-0.

\bibitem[{Ordyniak and Szeider(2021)}]{ordyniak_parameterized_2021}
Ordyniak, S.; and Szeider, S. 2021.
\newblock Parameterized Complexity of Small Decision Tree Learning.
\newblock \emph{Proceedings of the AAAI Conference on Artificial Intelligence},
  35(7): 6454--6462.

\bibitem[{Pace and Barry(1997)}]{pace1997sparse}
Pace, R.~K.; and Barry, R. 1997.
\newblock Sparse Spatial Autoregressions.
\newblock \emph{Statistics \& Probability Letters}, 33(3): 291--297.

\bibitem[{Parsa(1998)}]{parsa1998kddcup}
Parsa, I. 1998.
\newblock {KDD Cup 1998 Data}.
\newblock UCI Machine Learning Repository.
\newblock Dataset \#129.

\bibitem[{Quinlan(1993)}]{autompg1993}
Quinlan, R. 1993.
\newblock Auto MPG Data Set.
\newblock \url{https://archive.ics.uci.edu/dataset/9/auto+mpg}.

\bibitem[{Rana(2013)}]{rana2013casp}
Rana, P. 2013.
\newblock {Physicochemical Properties of Protein Tertiary Structure}.
\newblock UCI Machine Learning Repository.
\newblock Dataset \#265; data taken from CASP 5--9.

\bibitem[{Rasmussen et~al.(1996)Rasmussen, Neal, Hinton, van Camp, Revow,
  Ghahramani, Kustra, and Tibshirani}]{rasmussen1996delve}
Rasmussen, C.~E.; Neal, R.~M.; Hinton, G.~E.; van Camp, D.; Revow, M.;
  Ghahramani, Z.; Kustra, R.; and Tibshirani, R. 1996.
\newblock The {DELVE} Manual.
\newblock Version 1.1, Department of Computer Science, University of Toronto.

\bibitem[{Ren et~al.(2023)Ren, Osuna-Enciso, Okamoto, Mao, Ji, Cao, Hua, and
  Cao}]{ren_gpu_2023}
Ren, J.; Osuna-Enciso, V.; Okamoto, M.; Mao, Q.; Ji, C.; Cao, L.; Hua, K.; and
  Cao, Y. 2023.
\newblock A {GPU}-Accelerated Moving-Horizon Algorithm for Training Deep
  Classification Trees on Large Datasets.
\newblock ArXiv:2311.06952.

\bibitem[{Rudin(2019)}]{rudin_stop_2019}
Rudin, C. 2019.
\newblock Stop explaining black box machine learning models for high stakes
  decisions and use interpretable models instead.
\newblock \emph{Nature Machine Intelligence}, 1(5): 206--215.
\newblock Publisher: Nature Publishing Group.

\bibitem[{Salam and El~Hibaoui(2018)}]{salam2018tetouan}
Salam, A.; and El~Hibaoui, A. 2018.
\newblock Comparison of Machine Learning Algorithms for the Power Consumption
  Prediction: Case Study of Tetouan City.
\newblock In \emph{2018 6th Int. Renewable and Sustainable Energy Conference
  (IRSEC)}, 1--5. IEEE.

\bibitem[{Sathishkumar, Shin, and Cho(2021)}]{sathishkumar2021steel}
Sathishkumar, V.~E.; Shin, C.; and Cho, Y. 2021.
\newblock Efficient energy consumption prediction model for a data
  analytic-enabled industry building in a smart city.
\newblock \emph{Building Research \& Information}, 49(1): 127--143.

\bibitem[{Stock and Watson(2007)}]{stock2007introduction}
Stock, J.~H.; and Watson, M.~W. 2007.
\newblock \emph{Introduction to Econometrics}.
\newblock Boston: Addison Wesley, 2nd edition.
\newblock CPSSW8: subset of the March Current Population Survey 2008, U.S.
  Census Bureau.

\bibitem[{Strnad and Nerat(2016)}]{strnad_parallel_2016}
Strnad, D.; and Nerat, A. 2016.
\newblock Parallel Construction of Classification Trees on a {GPU}.
\newblock \emph{Concurrency and Computation: Practice and Experience}, 28(5):
  1417--1436.

\bibitem[{T{\"u}fekci and Kaya(2014)}]{ccpp2014}
T{\"u}fekci, P.; and Kaya, H. 2014.
\newblock Combined Cycle Power Plant.
\newblock
  \url{https://archive.ics.uci.edu/dataset/294/combined+cycle+power+plant}.

\bibitem[{{UCI ML Repository}(2020)}]{seoulbike2020}
{UCI ML Repository}. 2020.
\newblock Seoul Bike Sharing Demand.
\newblock
  \url{https://archive.ics.uci.edu/dataset/560/seoul+bike+sharing+demand}.

\bibitem[{Van~den Bos, van~der Linden, and Demirović(2024)}]{van_den_bos_2024}
Van~den Bos, M.; van~der Linden, J. G.~M.; and Demirović, E. 2024.
\newblock Piecewise Constant and Linear Regression Trees: An Optimal Dynamic
  Programming Approach.
\newblock In \emph{Proceedings of the 41st International Conference on Machine
  Learning}, volume 235 of \emph{Proceedings of Machine Learning Research},
  48994--49007. PMLR.

\bibitem[{van~der Linden, de~Weerdt, and
  Demirović(2023)}]{vanderlinden_necessary_2023}
van~der Linden, J. G.~M.; de~Weerdt, M.~M.; and Demirović, E. 2023.
\newblock Necessary and Sufficient Conditions for Optimal Decision Trees using
  Dynamic Programming.
\newblock In \emph{Advances in Neural Information Processing Systems 36
  (NeurIPS 2023)}, volume~36, 9173--9212. Curran Associates, Inc.

\bibitem[{Verwer and Zhang(2019)}]{verwer_learning_2019}
Verwer, S.; and Zhang, Y. 2019.
\newblock Learning {Optimal} {Classification} {Trees} {Using} a {Binary}
  {Linear} {Program} {Formulation}.
\newblock \emph{Proceedings of the AAAI Conference on Artificial Intelligence},
  33(01): 1625--1632.
\newblock Number: 01.

\bibitem[{{Washington State DOL}(2026)}]{wadol_ev_population}
{Washington State DOL}. 2026.
\newblock Electric Vehicle Population Data.
\newblock data.wa.gov, Washington State Open Data Portal, dataset f6w7-q2d2.
\newblock Government dataset; no associated paper.

\bibitem[{Wen et~al.(2019)Wen, Shi, He, Chen, Ramamohanarao, and
  Li}]{wen_exploiting_2019}
Wen, Z.; Shi, J.; He, B.; Chen, J.; Ramamohanarao, K.; and Li, Q. 2019.
\newblock Exploiting {GPU}s for Efficient Gradient Boosting Decision Tree
  Training.
\newblock \emph{IEEE Transactions on Parallel and Distributed Systems}, 30(12):
  2706--2717.

\bibitem[{Wickham(2015)}]{wickham2015ggplot2movies}
Wickham, H. 2015.
\newblock \emph{{ggplot2movies}: Movies Data}.
\newblock R package version 0.0.1; data from IMDb (imdb.com).

\bibitem[{Wickham(2016)}]{wickham2016ggplot2}
Wickham, H. 2016.
\newblock \emph{ggplot2: Elegant Graphics for Data Analysis}.
\newblock Springer-Verlag New York, 2nd edition.
\newblock ISBN 978-3-319-24277-4.

\bibitem[{Wickham(2021)}]{wickham2021nycflights13}
Wickham, H. 2021.
\newblock \emph{{nycflights13}: Flights that Departed NYC in 2013}.
\newblock R package version 1.0.2; data from the U.S. Bureau of Transportation
  Statistics (BTS).

\bibitem[{Yeh(1998)}]{concrete1998}
Yeh, I.-C. 1998.
\newblock Concrete Compressive Strength Data Set.
\newblock
  \url{https://archive.ics.uci.edu/dataset/165/concrete+compressive+strength}.

\bibitem[{Zhang et~al.(2023)Zhang, Xin, Seltzer, and Rudin}]{Zhang2023}
Zhang, R.; Xin, R.; Seltzer, M.; and Rudin, C. 2023.
\newblock Optimal Sparse Regression Trees.
\newblock \emph{Proceedings of the AAAI Conference on Artificial Intelligence},
  37(9): 11270--11279.

\end{thebibliography}

\clearpage
\appendix
\setcounter{equation}{0}\renewcommand{\theequation}{S\arabic{equation}}
\setcounter{table}{0}\renewcommand{\thetable}{S\arabic{table}}
\setcounter{figure}{0}\renewcommand{\thefigure}{S\arabic{figure}}
\section*{Technical Appendix}
\noindent
This document is the technical appendix for the paper ``CEDAR: CUDA-Enabled
Decision-Tree Algorithm for Regression.'' It collects the dataset
descriptions; the proofs of Proposition~\ref{prop:activetree}, Lemma~\ref{lem:grid}, the Sub-Interval bound, the free-leaf bound, and Proposition~\ref{prop:gapconv} of the main paper; and the extended experimental material, in the order of the main text: the per-dataset optimality outcomes, the per-dataset results of the regularized comparison, the effect of the regularization parameters, the excess train error and the test error of the returned trees, the ablations of the free-leaf bound and of the parallelism and search components, and the runs on smaller GPUs and on the CPU, with their energy.

\section{Datasets}
\label{supp:datasets}

Our experimental evaluation spans 43 publicly available regression
datasets, summarized in Tables~\ref{tab:datasets-small}--\ref{tab:datasets-large}.
To aid readability they are partitioned by sample size into three regimes:
\emph{small} ($n < 10^4$), \emph{medium} ($10^4 \le n < 10^5$), and
\emph{large} ($n \ge 10^5$). The suite is
deliberately heterogeneous in scale: the number of instances $n$ ranges
over more than four orders of magnitude, from 392 (Auto MPG) to roughly
7.1 million (Austrian Legislators Wiki Traffic), while the number of
predictor features $p$ spans from 2 to 59. The datasets cover a broad
spectrum of application domains, including energy and power systems,
transportation and mobility, materials science, toxicology and biology,
healthcare, finance and insurance, and database query estimation, and
each is associated with a single continuous-valued target. This
diversity is intentional: it lets us probe the proposed method not only
in terms of predictive accuracy but also in terms of scalability and
robustness as sample size, dimensionality, and the underlying
data-generating processes vary. To keep our results reproducible and to
credit the original data creators, every dataset is cited to its primary
source rather than to a secondary repository or redistributor. Naturally,
to maintain a continuous target domain, we apply preprocessing to each
dataset; the resulting processed datasets and accompanying code
are available at \url{https://github.com/datalab-hua/CEDAR}.

\begin{table*}[t]
  \centering
  \small
  \caption{Small datasets ($n < 10^4$) used in the regression experiments.}
  \label{tab:datasets-small}
  \begin{tabularx}{\textwidth}{@{}>{\raggedright\arraybackslash}X l r r l@{}}
    \toprule
    \textbf{Dataset} & \textbf{Source} & \textbf{\# of observations} & \textbf{\# of features} & \textbf{Target} \\
    \midrule
    Auto MPG                       & \cite{autompg1993}            &   392 &  7 & mpg \\
    QSAR Aquatic Toxicity          & \cite{qsar_aquatic2014}       &   546 &  8 & LC50 \\
    QSAR Fish Toxicity             & \cite{qsar_fish2015}          &   908 &  6 & LC50 \\
    Concrete Compressive Strength  & \cite{concrete1998}           & 1,030 &  8 & strength \\
    Medical Cost (Insurance)       & \cite{insurance_lantz}        & 1,338 &  6 & charges \\
    Airfoil Self-Noise             & \cite{airfoil1989}            & 1,503 &  5 & sound pressure \\
    Pollen                         & \cite{pollen1986}             & 3,848 &  4 & density \\
    Abalone                        & \cite{abalone1994}            & 4,177 &  8 & rings \\
    Computer Activity              & \cite{rasmussen1996delve}     & 8,192 & 21 & usr \\
    Seoul Bike Sharing Demand      & \cite{seoulbike2020}          & 8,760 & 12 & bike count \\
    Combined Cycle Power Plant     & \cite{ccpp2014}               & 9,568 &  4 & PE \\
    \bottomrule
  \end{tabularx}
\end{table*}

\begin{table*}[tp]
  \centering
  \small
  \caption{Medium datasets ($10^4 \le n < 10^5$) used in the regression experiments.}
  \label{tab:datasets-medium}
  \begin{tabularx}{\textwidth}{@{}>{\raggedright\arraybackslash}X l r r l@{}}
    \toprule
    \textbf{Dataset} & \textbf{Source} & \textbf{\# of observations} & \textbf{\# of features} & \textbf{Target} \\
    \midrule
    H460 Cytometry             & \cite{benny2024csvdata}          & 10,000 & 11 & Time \\
    Electrical Grid Stability  & \cite{arzamasov2018}             & 10,000 & 12 & stab \\
    Radius Queries Count       & \cite{anagnostopoulos2018query}  & 10,000 &  3 & count \\
    Carbon Nanotubes           & \cite{aci2016carbon}             & 10,721 &  5 & uc \\
    Elevators                  & \cite{camacho_elevators}         & 16,599 & 18 & goal \\
    Bike Sharing               & \cite{bike_sharing_275}          & 17,379 & 12 & cnt \\
    Appliances Energy          & \cite{candanedo2017appliances}   & 19,735 & 27 & Appliances \\
    California Housing          & \cite{pace1997sparse}            & 20,640 &  8 & median house value \\
    BNG lowbwt                 & \cite{hall2009weka}              & 31,104 &  9 & target \\
    Steel Industry Energy      & \cite{sathishkumar2021steel}     & 35,040 &  8 & Usage kWh \\
    Gas Turbine Emissions      & \cite{kaya2019gasturbine}        & 36,733 & 10 & NOX \\
    Online News Popularity     & \cite{fernandes2015news}         & 39,644 & 59 & shares \\
    Friedman \#1               & \cite{friedman1991mars}          & 40,768 & 10 & y \\
    Protein Tertiary Structure & \cite{rana2013casp}              & 45,730 &  9 & RMSD \\
    Tetouan Power Consumption  & \cite{salam2018tetouan}          & 52,416 &  5 & Zone 1 PC \\
    Diamonds                   & \cite{wickham2016ggplot2}        & 53,940 &  9 & price \\
    Movies                     & \cite{wickham2015ggplot2movies}  & 58,788 & 13 & rating \\
    CPSSW8                     & \cite{stock2007introduction}     & 61,395 &  4 & earnings \\
    Ohlsson Moped Insurance    & \cite{ohlsson2010nonlife}        & 64,548 &  5 & duration \\
    Micro Gas Turbine          & \cite{bielski2024knowledge}      & 71,225 &  2 & el power \\
    InstEval                   & \cite{bates2015lme4}             & 73,421 &  4 & y \\
    KDD Cup 1998               & \cite{parsa1998kddcup}           & 95,412 & 22 & TARGET D \\
    \bottomrule
  \end{tabularx}
\end{table*}

\begin{table*}[tp]
  \centering
  \small
  \caption{Large datasets ($n \ge 10^5$) used in the regression experiments.}
  \label{tab:datasets-large}
  \begin{tabularx}{\textwidth}{@{}>{\raggedright\arraybackslash}X l r r l@{}}
    \toprule
    \textbf{Dataset} & \textbf{Source} & \textbf{\# of observations} & \textbf{\# of features} & \textbf{Target} \\
    \midrule
    Municipal Debt                    & \cite{dmsconsulting2020municipal}          &   138,509 &  8 & total90debt \\
    Mortgages                         & \cite{fetter2013mortgage}                  &   214,144 &  4 & qob minus kw \\
    Real Estate Sales                 & \cite{ctopm_realestate_sales}              &   253,343 &  5 & Sale Amount \\
    Electric Vehicle Population        & \cite{wadol_ev_population}                 &   264,607 &  9 & Electric Range \\
    Warehouse \& Retail Sales         & \cite{montgomery_warehouse_retail_sales}   &   307,477 &  7 & Warehouse Sales \\
    NYC Flights 2013                  & \cite{wickham2021nycflights13}             &   327,346 & 12 & air time \\
    NAFLD2 (Mayo Clinic)              & \cite{allen2018nafld}                      &   400,123 & 10 & value \\
    Santiago Taxi GPS                 & \cite{heredia2022taxi}                     &   452,166 &  5 & TiempoTotal \\
    Household Electric Power          & \cite{hebrail2006household}                & 2,049,280 &  5 & Global active power \\
    Austrian Legislators Wiki Traffic & \cite{gobel2022cld}                        & 7,101,201 &  8 & traffic \\
    \bottomrule
  \end{tabularx}
\end{table*}

\section{Running Example}
\label{supp:running}

To illustrate Algorithm~\ref{alg:cedar}, we follow a single depth-3 run of CEDAR on Auto MPG, with
$\lambda = 0$ (so the objective $J$ is the SSE), $n_{\min} = 1$ and $g_0 = 16$, on an A100.
Auto MPG predicts the fuel consumption of a car, in miles per gallon, from $p = 7$ features:
the number of cylinders, displacement, horsepower, weight, acceleration, model year and
origin. Its training split has $n = 274$ samples, which give 495
candidate thresholds at the root. In this run the free-leaf bound was disabled, so every gap is bounded
by the Sub-Interval bound alone ($\mathrm{Gap}_{\mathrm{LB}} = \Delta_{\mathrm{SP}}$). The goal
of the search is to certify that no root threshold leads to a tree better than the incumbent.

The run starts from the CART warm start, whose objective of 2194.77 already improves on the
no-split tree and becomes the incumbent $U$ (line~\ref{alg:init}). From the dataset dimensions and the free
device memory, CEDAR then sizes each wave at $B_{\max} = 184$ thresholds (line~\ref{alg:cap}). The scout
phase evaluates 30 thresholds, the extremes, the middle and the two best depth-1 splits of each
feature (line~\ref{alg:scout}). One of them, which splits the root on model year at 78.5, lowers $U$ to 2129.13, which
turns out to be the optimum. The rest of the run therefore only has to prove it, by closing the
15 gaps that the scout leaves between its thresholds (line~\ref{alg:queue}).

The main loop starts by taking all 15 gaps into its first wave (line~\ref{alg:pop}). For three of the four gaps of the feature
acceleration, the bound already reaches $U$ (between 2257.72 and 3072.58), so their 35 interior
thresholds are pruned without being evaluated (lines~\ref{alg:prune}--\ref{alg:prunegap}). The remaining 12 gaps are handled
according to their size: the five with at most $g_0$ interior thresholds have all their
thresholds scheduled, whereas each of the seven larger ones contributes only its two trisection
points (line~\ref{alg:sched}). The GPU evaluates these 46 thresholds in a single wave, and none improves on
$U$ (lines~\ref{alg:wave} and~\ref{alg:update}). Their results split the gaps into sub-gaps, of which 8 return to the queue
while 13 are discarded because their bound already reaches $U$ (line~\ref{alg:push}).

The next wave repeats this step on the 8 queued gaps. It evaluates 58 thresholds and discards 8
more sub-gaps, among them a gap of the feature weight between the thresholds 2701 and 2866.5, whose bound of 2130.38 lies just
above $U$. Only one sub-gap survives, also of weight, between 2271.5 and 2447, with a bound of 2027.27.
A final wave evaluates its 14 interior thresholds, the best of which reaches 2256.03, still above
$U$.

With the queue empty, the loop ends (line~\ref{alg:loop}) and CEDAR returns the tree that splits the root on model year at 78.5, with $J = 2129.13$ (train MSE 7.77), as optimal (line~\ref{alg:return}). Of
the 495 root thresholds, the search evaluates 148 and prunes the other 347 without
evaluating them.

\section{Proof of Active-Tree Reformulation}
\label{sec:proof_prop1}

We restate the proposition. Here Problem~\eqref{prob:main_reg} is the MIQP of
the main text and Problem~\eqref{eq:activetree} is the active-tree objective.

\begin{propactivetree}
Problem~\eqref{prob:main_reg} is equivalent to the problem of minimizing
$J(F) = \mathrm{SSE}(F) + \alpha\,|\mathcal{T}_D^\star(F)|$, with
$\alpha = \lambda\hat{L}$, over the axis-aligned trees $F$ of depth at
most $D$ with at least $n_{\min}$ training samples in every leaf, where
$\mathcal{T}_D^\star(F) \subseteq \mathcal{T}_D$ is the set of decision
nodes at which $F$ applies an active split, so that
$|\mathcal{T}_D^\star(F)| = R(F)$. The optimal value of
Problem~\eqref{prob:main_reg} equals $\hat{L}^{-1}$ times the optimal value of
Problem~\eqref{eq:activetree}. From any optimal solution of Problem~\eqref{prob:main_reg}
one obtains an optimal tree for Problem~\eqref{eq:activetree}, and from any
optimal tree an optimal solution of Problem~\eqref{prob:main_reg}, in both cases
inducing the same partition of the training samples.
\end{propactivetree}

The standing assumptions of the Preliminaries are in force, so
$\hat{L} > 0$, $n \ge n_{\min}$ and
$\epsilon_{\min} = \min_j \epsilon_j > 0$. We use repeatedly the gap
fact that any two distinct values of feature $j$ differ by at least
$\epsilon_j$.

\begin{proof}
For a feasible point of Problem~\eqref{prob:main_reg} write
$\mathcal{T}^\star = \{m : d_m = 1\}$ and, when $d_m = 1$, let $j(m)$ be
the unique feature with $a_{j(m)m} = 1$, which exists by
constraints~\eqref{con:reg_g} and \eqref{con:reg_j}. By constraint~\eqref{con:reg_i},
$\mathcal{T}^\star$ is empty or a contiguous subtree rooted at node~$1$.

\smallskip
\noindent\emph{Step 1: objective identity.}
The complexity term of objective~\eqref{con:reg_a} is constant in $i$, so the
objective equals $\hat{L}^{-1}\sum_i L_{i*} + \lambda \sum_t d_t$.
Since $L_{i*}$ appears only in constraint~\eqref{con:reg_b} and in the objective
with positive coefficient, $L_{i*} = (f_i - y_i)^2$ at any optimal
point, and the optimal value of Problem~\eqref{prob:main_reg} is the minimum of
\begin{equation}
\frac{1}{\hat{L}}\Bigl(\sum_{i \in \mathcal{N}} (f_i - y_i)^2
+ \lambda\hat{L} \sum_{t \in \mathcal{T}_D} d_t\Bigr).
\label{eq:supp_objid}
\end{equation}
Hence $\sum_{i \in \mathcal{N}} L_{i*}$ is the sum of squared
errors of the induced tree, $\mathrm{SSE}(F)$.

\smallskip
\noindent\emph{Step 2: routing facts.}
(F1) If $d_m = 0$ then $a_m = 0$ and $b_m = 0$ by constraints~\eqref{con:reg_g},
\eqref{con:reg_j} and \eqref{con:reg_h}. For any leaf node $t \in \mathcal{T}_L$ with
$m \in A_L(t)$, constraint~\eqref{con:reg_e} then reads
$\epsilon_{\min} \le (1 + \epsilon_{\max})(1 - z_{it})$, and
$\epsilon_{\min} > 0$ forces $z_{it} = 0$. Constraint~\eqref{con:reg_f}
reduces to $0 \ge -(1 - z_{it})$ and is vacuous.

(F2) If $d_m = 1$ and $z_{it} = 1$, then $m \in A_L(t)$ in
constraint~\eqref{con:reg_e} gives ${x_i^{j(m)}} + \epsilon_{j(m)} \le b_m$, while
$m \in A_R(t)$ in constraint~\eqref{con:reg_f} gives ${x_i^{j(m)}} \ge b_m$. The two
conditions are mutually exclusive, and neither holds when ${x_i^{j(m)}}$
lies in the open dead zone $(b_m - \epsilon_{j(m)},\, b_m)$, so such a
sample occupies no leaf node below $m$.

(F3) When $z_{it} = 0$ both branching constraints hold automatically,
using only ${x_i^{j}} \in [0,1]$, $0 \le b_m \le d_m$ and
$\epsilon_j \le \epsilon_{\max}$.

(F4) Call $u$ a \emph{region root} if $u = 1$ and
$\mathcal{T}^\star = \emptyset$, or if the parent of $u$ lies in
$\mathcal{T}^\star$ and either $d_u = 0$ or
$u \in \mathcal{T}_L$. Its \emph{region} is the set of leaf nodes of $\mathcal{T}_L$ in the
subtree of the complete tree rooted at $u$, and $\rho(u)$ is the rightmost one, reached from
$u$ by right branches only. The path from $u$ to any other leaf node of its
region turns left at an inactive node, so (F1) gives $z_{it} = 0$ and
samples assigned inside the region pool at $\rho(u)$.

\smallskip
\noindent\emph{Step 3: from a feasible point to a tree.}
Let a feasible point have value $v$, with $L_{i*} = (f_i - y_i)^2$ as
in Step~1. Let $\hat{F}$ have internal nodes $\mathcal{T}^\star$ with
the child relation of the complete tree, the region roots as leaves, and the test
at $m$ sending $x$ left when
$x_{j(m)} {<} \tau_m := b_m - \epsilon_{j(m)}/2$. Its depth is at most
$D$. If $z_{it} = 1$ and $u$ is the region root over $t$, then at every
active ancestor $\hat{F}$ takes the branch of the complete-tree path to $t$, since by (F2)
$m \in A_L(t)$ gives ${x_i^{j(m)}} \le b_m - \epsilon_{j(m)} < \tau_m$ and
$m \in A_R(t)$ gives ${x_i^{j(m)}} \ge b_m > \tau_m$. Hence $\hat{F}$
delivers $x_i$ to the leaf $u$, whose assigned leaf node is $t = \rho(u)$ by (F4), so
the leaf partition of $\hat{F}$ is the partition induced by $z$.

If the region of $u$ receives a sample then $z_{i\rho(u)} = 1$ for some
$i$, so $l_{\rho(u)} = 1$ by constraint~\eqref{con:reg_leafuse} and the region
holds at least $n_{\min}$ samples by constraint~\eqref{con:reg_minleaf}. Every
nonempty leaf of $\hat{F}$ therefore holds at least $n_{\min}$ samples.

Empty leaves may exist. Prune them. While some internal node
has a child subtree none of whose leaves contains a sample, delete that
node and splice the other child subtree into its place. Each deletion
removes at least one split, reroutes no sample and does not increase
depth, so the loop terminates. Call the result $\tilde{F}$ and let each leaf
predict the conditional mean of its responses. Every leaf of
$\tilde{F}$ is nonempty, since an empty leaf would give its parent an
empty child subtree, contradicting termination, and a single-leaf tree
holds all $n \ge n_{\min}$ samples. The leaves of $\tilde{F}$ are
exactly the nonempty leaves of $\hat{F}$, so every leaf holds at least
$n_{\min}$ samples and the partition is unchanged. Thus $\tilde{F}$ is
feasible for Problem~\eqref{eq:activetree}.

Since $z_{it} = 1$ collapses constraint~\eqref{con:reg_c} to $f_i = c_t$ and leaf
means minimize the within-leaf sum of squares,
$\mathrm{SSE}(\tilde{F}) \le \sum_i (f_i - y_i)^2$, while
$|\mathcal{T}_D^\star(\tilde{F})| \le \sum_t d_t$ with equality exactly
when no split was pruned. With Eq.~\eqref{eq:supp_objid},
$J(\tilde{F}) \le \hat{L}\, v$.

\smallskip
\noindent\emph{Step 4: from a tree to a feasible point.}
Let $F$ be feasible for Problem~\eqref{eq:activetree} with leaves
$\Lambda_1, \dots, \Lambda_K$, each holding at least $n_{\min}$
samples. We may assume mean leaf predictions, which changes neither the
partition nor $R(F)$ and does not increase $J$. Embed $F$ in the
complete tree by $\pi(\mathrm{root}) = 1$ with children $2\pi(q)$ and
$2\pi(q)+1$, set $d_t = 1$ exactly on images of internal nodes of $F$,
and set $a_m = 0$, $b_m = 0$ at every inactive node.

At an internal node of $F$ testing feature $j$, let $A$ and $B$ be the
samples routed left and right, both nonempty because every leaf of $F$
is, so $\max_{i \in A} {x_i^{j}} < \min_{i \in B} {x_i^{j}}$. At the image
node $m$ set $a_m$ one-hot on $j$ and
$b_m := \min_{i \in B} {x_i^{j}} \in [0,1]$. The placement of $b_m$ at a
data value is essential. A threshold placed strictly between two
consecutive values, for instance a midpoint, can violate
constraint~\eqref{con:reg_e}, which requires ${x_i^{j}} + \epsilon_j \le b_m$ for
left-routed samples, since a midpoint exceeds the largest left value by
only half a gap. With the choice above, every $i \in B$ satisfies
${x_i^{j}} \ge b_m$, and every $i \in A$ satisfies ${x_i^{j}} < b_m$, hence
${x_i^{j}} + \epsilon_j \le b_m$ by the gap fact. The rule of $F$ and the
MIQP inequalities therefore route the samples identically.

For each $\Lambda_k$ let $\rho(k)$ be the rightmost leaf node of the region
of $\pi(\Lambda_k)$, set $z_{i\rho(k)} = 1$ for $i \in \Lambda_k$ and
$z_{it} = 0$ otherwise, set $l_t = 1$ exactly on the pairwise distinct
leaf nodes $\rho(1), \dots, \rho(K)$, set $c_{\rho(k)}$ to the mean response
of $\Lambda_k$, $c_t = \bar{y}$ at unused leaf nodes,
$f_i = c_{\rho(k)} = F(x_i)$ and $L_{i*} = (f_i - y_i)^2$. The nodes
$\pi(\Lambda_k)$ are distinct region roots, none an ancestor of
another, so their regions are disjoint and the $\rho(k)$ are pairwise
distinct. Constraint~\eqref{con:reg_i} holds because the internal nodes of
$F$ form a subtree containing its root, constraints~\eqref{con:reg_g},
\eqref{con:reg_h} and the domain constraints~\eqref{con:reg_j},
\eqref{con:reg_k}, \eqref{con:reg_l}, \eqref{con:reg_m} hold by
construction, and constraints~\eqref{con:reg_d}, \eqref{con:reg_leafuse} and
\eqref{con:reg_minleaf} hold because the leaves partition the samples
with $|\Lambda_k| \ge n_{\min}$. For $z_{it} = 1$, every left ancestor of
$\rho(k)$ is active because the path from $\pi(\Lambda_k)$ to $\rho(k)$
turns right only, so constraint~\eqref{con:reg_e} holds by the threshold
placement, and constraint~\eqref{con:reg_f} holds at active right ancestors since
${x_i^{j}} \ge b_m$ and at inactive ones as $0 \ge 0$. For $z_{it} = 0$
both hold by (F3). Constraint~\eqref{con:reg_b} holds with equality for every $i$, and
constraint~\eqref{con:reg_c} holds with equality when $z_{it} = 1$ and otherwise
because $f_i, c_t$ lie in
$[\min_i y_i, \max_i y_i]$ with $M_f$ at least the response range. By
Eq.~\eqref{eq:supp_objid} the value of this point is $J(F)/\hat{L}$, and it
induces the same partition as $F$.

\smallskip
\noindent\emph{Step 5: equivalence.}
The no-split tree is feasible for Problem~\eqref{eq:activetree} and Step~4 maps
it into Problem~\eqref{prob:main_reg}, so both problems are feasible. Both
optima are attained. Problem~\eqref{eq:activetree} depends on $F$ only
through finitely many realizable partition and split-count pairs.
Each binary pattern of Problem~\eqref{prob:main_reg} that admits a continuous
completion leaves, after substituting $L_{i*} = (f_i - y_i)^2$ into
the objective, a convex quadratic function over a nonempty
polyhedron, bounded below by zero, which attains its minimum by the
Frank and Wolfe theorem, and infeasible patterns contribute nothing. Let $v^\ast$ and $J^\ast$
be the optimal values. Step~4 on an optimal tree gives
$v^\ast \le J^\ast/\hat{L}$, and Step~3 on an optimal point gives
$J^\ast \le J(\tilde{F}) \le \hat{L}\, v^\ast$. Hence
$v^\ast = J^\ast/\hat{L}$, the tree $\tilde{F}$ is optimal for
Problem~\eqref{eq:activetree}, and the point of Step~4 attains $v^\ast$. Both
maps preserve the induced partition, which proves every claim.
\end{proof}

\begin{remark}
The correspondence is many to one. When $\lambda = 0$ an optimal point
of Problem~\eqref{prob:main_reg} may activate splits that separate no samples,
which Step~3 prunes. When $\lambda > 0$ the equality
$J(\tilde{F}) = \hat{L}\, v^\ast$ forces both componentwise bounds of
Step~3 to be tight, so an optimal point activates no degenerate split.
\end{remark}

\section{Proof of Lossless Discretization}
\label{sec:proof_lemgrid}

We restate the lemma. The candidate grid, the thresholds $\tau_{j,k}$,
and their validity conditions are those defined in the main text, and
Problem~\eqref{eq:activetree} is the active-tree objective.

\begin{lemgrid}
Every axis-aligned tree of depth at most $D$ that places at least
$n_{\min}$ training samples in every leaf admits an equivalent tree
whose splits all lie on the candidate grid: the two trees induce the
same partition of the training samples and the same value of
the objective of Problem~\eqref{eq:activetree}. The minima of Problem~\eqref{eq:activetree} over the
candidate grid and over all real-valued thresholds coincide.
\end{lemgrid}

\begin{proof}
Let $F$ be such a tree. Every leaf of $F$ holds at least
$n_{\min} \ge 1$ samples, so the sample set $S$ that reaches any
internal node splits into two nonempty sides
$S_L = \{\, i \in S : x_i^j {<} b \,\}$ and $S_R = S \setminus S_L$,
each containing the leaves of one child subtree and therefore at
least $n_{\min}$ samples, where $j$ and $b$ are the feature and the
real threshold the node tests.

Fix such a node. Set $u = \max_{i \in S_L} x_i^j$ and
$v = \min_{i \in S_R} x_i^j$, let $w$ be the smallest value of
feature $j$ over the full sample that exceeds $u$, so that
$u < w \le v$, and let $k$ be the number of samples $i \in \mathcal{N}$
with $x_i^j \le u$. Under any tie order of $\sigma_j$ the first $k$ sorted
positions hold exactly the values at most $u$, and $u$ and $w$ are
attained sample values, so $x_{\sigma_j(k)}^j = u$,
$x_{\sigma_j(k+1)}^j = w$ and $1 \le k < n$. Position $k$ therefore
separates strictly distinct values, its threshold is the midpoint
$\tau_{j,k} = (u + w)/2 \in (u, w)$, and it is valid, since
$k \ge |S_L| \ge n_{\min}$ and $n - k \ge |S_R| \ge n_{\min}$.
Replacing $b$ by $\tau_{j,k}$ leaves the routing of $S$ unchanged,
since every $i \in S$ has $x_i^j \le u < \tau_{j,k}$ or
$x_i^j \ge v \ge w > \tau_{j,k}$.

Apply this replacement at every internal node of $F$ and keep every
leaf prediction. Each replacement preserves the partition of the set
that reaches its node, so by induction on the depth every node
receives the same set and the replacements do not interfere. The
resulting tree has every split on the candidate grid and the same
shape, split count, leaf partition, and leaf predictions as $F$,
hence the same feasibility and the same value of
the objective of Problem~\eqref{eq:activetree}, which proves the first claim.

Grid trees are trees with real-valued thresholds, and the
construction maps every feasible tree to a grid tree of equal value,
so the two minima coincide. The grid admits finitely many split
patterns, the within-leaf means are the optimal predictions, and the
feasible class contains the no-split tree by the standing assumption
$n \ge n_{\min}$, so both minima are attained.
\end{proof}

\begin{remark}
A corollary is invariance under strictly monotone transformations of
individual features. A strictly increasing transformation of the
values of feature $j$ preserves $\sigma_j$, the valid positions, and
the index sets each position separates, moving the thresholds to the
transformed midpoints, and a strictly decreasing one reverses the
sorted order, maps position $k$ to $n - k$, and swaps the two sides
of every split. The achievable partitions, and with them the optimal
value of Problem~\eqref{eq:activetree} and the optimal partitions, are
unchanged.
\end{remark}

The search evaluates the candidate grid with precomputed
sorted-order statistics. To route observations without moving or
resorting data in GPU memory, the solver stores the inverse permutation
$\sigma_j^{-1}$, a rank table that maps each observation $i$ to its
sorted position under feature $j$. During initialization it also
computes the cumulative sums of the target variable
$S_y(j, k) = \sum_{r=1}^{k} y_{\sigma_j(r)}$ and its squares
$S_{y^2}(j, k) = \sum_{r=1}^{k} y_{\sigma_j(r)}^2$ along the sorted
order of each feature $j$. For any data subset $S \subseteq \mathcal{N}$
that occupies a contiguous interval of sorted positions of feature
$j$, its target sum, sum of squares, and count $|S|$ follow in
constant time from the prefix sums, yielding the optimal within-leaf
SSE $\mathrm{LeafSSE}(S)$ of Eq.~\eqref{eq:leafsse}, attained when the leaf predicts the
within-leaf mean. A subset defined by splits on the same feature $j$
occupies a contiguous interval of the sorted order, so its statistics
are constant-time lookups. For a subset defined by splits on other
features, the solver sweeps the sorted order of feature $j$ once,
accumulating running sums over the members of the subset, and
evaluates every candidate threshold of feature $j$ in amortized
constant time.

\section{Proof of the Sub-Interval Bound}

\label{sec:proof_sp}

This section proves the bound of Eq.~\eqref{eq:sp-bound}, its variant on the
inner threshold axes, and the validity of the relaxed half costs that
the search of Section~\ref{sec:bnb} of the main text substitutes when
$n_{\min} > 1$.

For a nonempty subset $S \subseteq \mathcal{N}$ and a depth budget
$d \ge 0$, let $J^\star_d(S)$ denote the minimum of
$J(F \mid S) = \mathrm{SSE}_S(F) + \alpha\, R(F)$ over the
axis-aligned trees $F$ of depth at most $d$ that place at least
$n_{\min}$ samples of $S$ in every leaf, where $\mathrm{SSE}_S(F)$
sums the squared errors of the samples of $S$. Let
$\tilde{J}^\star_d(S)$ denote the same minimum over the trees whose splits all lie on the candidate grid, with the leaf-size
requirement relaxed to one sample of $S$ per leaf. We set
$J^\star_d(S) = +\infty$ when its class is empty, which the
constrained class can be, and $\tilde{J}^\star_d(\emptyset) = 0$, a
valid floor since every cost is nonnegative. Each nonempty class
attains its minimum, since only finitely many pairs of an induced
partition of $S$ and a split count are realizable and the within-leaf
means are the optimal predictions, and the constrained minimum is unchanged when
the splits are restricted to the candidate grid, by the argument of
the preceding section applied to $S$. Every grid tree feasible for the
constrained problem is feasible for the relaxed one, hence
\begin{equation}
\tilde{J}^\star_d(S) \;\le\; J^\star_d(S),
\label{eq:supp_relax}
\end{equation}
the relation that licenses the substitution of relaxed half costs.

\begin{lemmono}
Let $S \subseteq S' \subseteq \mathcal{N}$ with $S$ nonempty and let
$d \ge 0$. Then $\tilde{J}^\star_d(S) \le \tilde{J}^\star_d(S')$.
\end{lemmono}

\begin{proof}
Let $F'$ attain $\tilde{J}^\star_d(S')$ and route the samples of $S$
through it, each reaching the same leaf as under $S'$. While some
internal node has a child subtree whose leaves hold no sample of $S$,
delete that node and splice the other child subtree into its place,
as in Step~3 of the proof of Proposition~\ref{prop:activetree} applied to the samples of
$S$. The loop terminates, reroutes no sample of $S$, does not
increase the depth, removes at least one active split per deletion,
keeps every remaining split, and hence the candidate grid,
and ends with every leaf holding a sample of $S$, so the resulting
tree $F$ is feasible with $R(F) \le R(F')$. Every leaf of $F$ holds
exactly the samples of $S$ of one leaf of $F'$, and for a leaf of
$F'$ with sample set $A \subseteq S'$ and prediction $c_A$, the
samples of $B = A \cap S$ satisfy
\[
\min_{c} \sum_{i \in B} (y_i - c)^2
\;\le\; \sum_{i \in B} (y_i - c_A)^2
\;\le\; \sum_{i \in A} (y_i - c_A)^2,
\]
since squared errors are nonnegative. Summing over the leaves of $F$
gives $\mathrm{SSE}_S(F) \le \mathrm{SSE}_{S'}(F')$, hence
$\tilde{J}^\star_d(S) \le J(F \mid S) \le J(F' \mid S') =
\tilde{J}^\star_d(S')$.
\end{proof}

No such lemma holds for the constrained cost. With $n_{\min} = 2$,
depth one, and $\alpha = 0$, responses $0, 0, 10, 10$ along one
feature split into two pure leaves at zero cost, while dropping one
of the zeros leaves only the single-leaf tree feasible and the
optimum rises. This is why the bound applies the relaxation at every
axis.

Fix the root feature $j_1$ and write $\mathcal{N}_L(k)$ and
$\mathcal{N}_R(k)$ for the root partition of
Eq.~\eqref{eq:root-partition} at threshold $\tau_{j_1,k}$, so that
$J^\star_L(k) = J^\star_{D-1}(\mathcal{N}_L(k))$ and
$J^\star_R(k) = J^\star_{D-1}(\mathcal{N}_R(k))$. A tree of depth at
most $D$ whose root splits at position $k$ consists of the root split
and one feasible subtree on each side, and any such pair of subtrees
combines into one tree, so the minimum separates by Eq.~\eqref{eq:decomp}
and $J^\star(k) = J^\star_{D-1}(\mathcal{N}_L(k)) +
J^\star_{D-1}(\mathcal{N}_R(k)) + \alpha$, with
$J^\star(k) = +\infty$ when no feasible tree splits at $k$.

For a gap $(k_p, k_n)$ and any candidate position $k$ with
$k_p < k < k_n$, a split at position $k$ routes the first $k$ sorted
positions to the left, so
$\mathcal{N}_L(k) \supseteq \mathcal{N}_L(k_p)$ and
$\mathcal{N}_R(k) \supseteq \mathcal{N}_R(k_n)$. By
Eq.~\eqref{eq:supp_relax} and the lemma applied to both sides,
\begin{align*}
J^\star(k)
&\ge \tilde{J}^\star_{D-1}(\mathcal{N}_L(k)) +
\tilde{J}^\star_{D-1}(\mathcal{N}_R(k)) + \alpha \\
&\ge \tilde{J}^\star_{D-1}(\mathcal{N}_L(k_p)) +
\tilde{J}^\star_{D-1}(\mathcal{N}_R(k_n)) + \alpha,
\end{align*}
which is Eq.~\eqref{eq:sp-bound} with the endpoint terms of the relaxed
problem. When $n_{\min} = 1$ the relaxation is vacuous and
Eq.~\eqref{eq:sp-bound} holds with the constrained optima themselves.

The argument uses nothing specific to the root. At a child axis
inside the evaluation of a subtree on a sample set $S$ with depth
budget $d$, a split partitions $S$ into a left half that grows with
the position and a right half that shrinks, and the same separation
and the same chain, applied with budget $d - 1$, give the bracket
bound of Section~\ref{sec:bnb} of the main text, the left-half cost
of the left neighbor plus the right-half cost of the right neighbor
plus the split penalty. Finally, replacing either endpoint term by
any lower bound on it only weakens the right-hand side. Since
$\alpha \ge 0$, omitting all or part of the split penalties inside a
half can only lower the minimized value, and zero is always a valid
replacement, so the half costs stored at the innermost axes, with or
without the inner split penalties folded in, yield valid bounds.

\section{Proof of the Free-Leaf Bound}
\label{sec:proof_freeleaf}

This section proves the composite bound of Eq.~\eqref{eq:composite-lb}
valid for every tree whose root threshold lies inside the gap, for
the three charges behind $\Delta_{\mathrm{free}}$ and their
combination. By Proposition~\ref{prop:activetree} the argument works on trees, where
dropping the routing constraints
\eqref{con:reg_e}--\eqref{con:reg_f} of the MIQP becomes freeing the
leaf assignment of the ambiguous samples, and by Lemma~\ref{lem:grid} it suffices
to consider grid trees. A grid tree whose root threshold lies inside
the gap splits at a valid position $k$ with $k_p < k < k_n$, and
real thresholds that induce the endpoint partitions coincide in
value with the trees already evaluated at the endpoints.

Fix the root feature $j_1$ and a gap $(k_p, k_n)$ with ambiguous set
$\mathcal{A}$ of Eq.~\eqref{eq:ambiguous}. For a finite sample set $X$
and an integer $m \ge 1$, let $G_m(X)$ denote the minimum of
$\sum_g \mathrm{LeafSSE}(X_g)$ over all partitions of $X$ into at
most $m$ groups $X_g$, where $\mathrm{LeafSSE}$ is defined in
Eq.~\eqref{eq:leafsse}, with the conventions
$\mathrm{LeafSSE}(\emptyset) = 0$ and $G_m(\emptyset) = 0$. The
solver evaluates this minimum over groups that are contiguous in the
sorted order of the responses. The first lemma shows that the
restriction loses nothing.

\begin{lemcontig}
For every finite $X$ and $m \ge 1$, some partition of $X$ into at
most $m$ groups contiguous in the sorted order of the responses
attains $G_m(X)$.
\end{lemcontig}

\begin{proof}
Writing each group's cost with its optimal constant, $G_m(X)$ is the
minimum of $\sum_{i \in X} (y_i - c_{g(i)})^2$ over centers
$c_1, \dots, c_m \in \mathbb{R}$ and assignments $g$ of the samples
to the $m$ groups. Fix an optimal pair. Assume the centers pairwise
distinct, since otherwise moving every sample of a duplicated center
to a single copy of it changes no term and only empties groups.
Reassigning every sample to a center nearest to its response does not
increase any term. After the reassignment each group is the preimage
of an interval of the real line, with a tie between two equidistant
centers broken toward the same side for every sample sharing that
response, so the groups are contiguous in the sorted order of the
responses. Replacing each center by the mean of its group does not
increase the sum.
\end{proof}

For any sample set $C$ and any partition of $C$ into parts $P$,
evaluating every part at the optimal constant of $C$ gives the
superadditivity relation
\begin{equation}
\mathrm{LeafSSE}(C) \;\ge\; \sum_{P} \mathrm{LeafSSE}(P).
\label{eq:supp_superadd}
\end{equation}

Let $k$ be a valid candidate position with $k_p < k < k_n$. If no
feasible tree splits at $k$ the bound is trivial. Otherwise let $F$
attain $J^\star(k)$, with mean leaf predictions and subtrees $F_L$
and $F_R$. Its leaf sample sets $C_\ell$ number at most $L = 2^D$,
with at most $L/2$ in each subtree. Splitting every leaf into its
ambiguous and unambiguous parts by Eq.~\eqref{eq:supp_superadd} gives
$\mathrm{SSE}(F) \ge \sum_\ell \mathrm{LeafSSE}(C_\ell \setminus
\mathcal{A}) + \sum_\ell \mathrm{LeafSSE}(C_\ell \cap \mathcal{A})$.
The unambiguous samples of the left subtree are exactly
$\mathcal{N}_L(k) \setminus \mathcal{A} = \mathcal{N}_L(k_p)$, and
the argument of the Subtree-Cost Monotonicity lemma, applied to
$F_L$ and the subset $\mathcal{N}_L(k_p)$, gives
$\tilde{J}^\star_{D-1}(\mathcal{N}_L(k_p)) \le \sum_{\ell \in F_L}
\mathrm{LeafSSE}(C_\ell \setminus \mathcal{A}) + \alpha R(F_L)$,
trivially so when $\mathcal{N}_L(k_p)$ is empty, since
$\tilde{J}^\star_{D-1}(\emptyset) = 0$. The right subtree gives the
same with $\mathcal{N}_R(k_n)$ and $F_R$. Since
$R(F) = 1 + R(F_L) + R(F_R)$,
\begin{equation}
J^\star(k) \;\ge\; \Delta_{\mathrm{SP}}(j_1, k_p, k_n)
\;+\; \sum_\ell \mathrm{LeafSSE}(C_\ell \cap \mathcal{A}),
\label{eq:supp_split}
\end{equation}
with the endpoint terms of $\Delta_{\mathrm{SP}}$ taken from the
relaxed problem as in the preceding section, where zero also remains
a valid substitute for either endpoint term. The two terms of
Eq.~\eqref{eq:supp_split} involve disjoint sample sets, the complement
of $\mathcal{A}$ and $\mathcal{A}$ itself, so the composite bound
never charges a sample twice. It remains to lower-bound the
ambiguous term of Eq.~\eqref{eq:supp_split} by quantities that do not
depend on $k$. The leaves of $F$ partition $\mathcal{A}$ into at
most $L$ groups, so the ambiguous term is at least
$G_L(\mathcal{A})$, the free-leaf charge.

For the checkpoint charges, fix positions
$k_p = t_0 < t_1 < \dots < t_c = k_n$. The position $k$ falls in
exactly one interval $(t_{i-1}, t_i]$. Split $\mathcal{A}$ into the
prefix $P_i$ of its positions at most $t_{i-1}$, the band $M_i$ of
its positions in $(t_{i-1}, t_i]$, and the suffix $S_i$ of its
positions above $t_i$. Every sample of $P_i$ has position at most
$t_{i-1} < k$ and routes left, so the prefix occupies only the at
most $L/2$ leaves of $F_L$, and every sample of $S_i$ has position
above $t_i \ge k$ and routes right. Applying
Eq.~\eqref{eq:supp_superadd} inside every leaf and grouping by part,
\begin{multline*}
\sum_\ell \mathrm{LeafSSE}(C_\ell \cap \mathcal{A}) \\
\ge G_{L/2}(P_i) + G_{L}(M_i) + G_{L/2}(S_i) \;=:\; B_i.
\end{multline*}
Only the interval membership of $k$ enters the argument, and the
index $i$ is the only quantity that depends on $k$, so the minimum
$\min_i B_i$ over the checkpoint intervals is valid for every
candidate position in the gap, for any integer checkpoint positions,
snapped to candidate thresholds or not.

For the per-run charges, let $\mathcal{R}_1, \dots, \mathcal{R}_Q$
be the maximal groups of consecutive sorted positions of
$\mathcal{A}$ whose samples share the value of the root feature. The
runs partition $\mathcal{A}$ by maximality, and no valid candidate
position falls strictly inside a run, since candidates separate
strictly distinct values, so each run falls entirely on one side of
the split at $k$ and occupies only the at most $L/2$ leaves of one
subtree. Applying Eq.~\eqref{eq:supp_superadd} across the runs inside
every leaf, the disjoint run charges add,
\[
\sum_\ell \mathrm{LeafSSE}(C_\ell \cap \mathcal{A})
\;\ge\; \sum_{q=1}^{Q} G_{L/2}(\mathcal{R}_q).
\]

The three charges lower-bound the same ambiguous term of
Eq.~\eqref{eq:supp_split}, so they combine by maximum, never by sum, and
the maximum of any collection of lower bounds on that term is a
valid choice of $\Delta_{\mathrm{free}}$. In every case
$J^\star(k) \ge \Delta_{\mathrm{SP}} + \Delta_{\mathrm{free}} =
\mathrm{Gap}_{\mathrm{LB}}(j_1, k_p, k_n)$, which proves
Eq.~\eqref{eq:composite-lb} valid for every tree whose root threshold
lies inside the gap.

\section{Proof of the Convergence of the Composite Bound}
\label{sec:proof_gapconv}

We restate the proposition. Here Eq.~\eqref{eq:ambiguous} is the ambiguous set and
Eq.~\eqref{eq:composite-lb} is the composite bound.

\begin{propgapconv}
Let $n_{\min} = 1$ and $\omega = \max_i y_i - \min_i y_i$. For every gap
$(k_p, k_n)$ of a root feature $j_1$ and every candidate position $k$
with $k_p < k < k_n$,
\[
J^\star(k) - |\mathcal{A}|\,\omega^2
\;\le\; \mathrm{Gap}_{\mathrm{LB}}(j_1, k_p, k_n)
\;\le\; J^\star(k),
\]
where $\mathcal{A} = \mathcal{A}(j_1, k_p, k_n)$ is the ambiguous set
of Eq.~\eqref{eq:ambiguous}.
\end{propgapconv}

\begin{proof}
The right inequality is the validity of the composite bound,
proved in Sections~\ref{sec:proof_sp} and~\ref{sec:proof_freeleaf}.
For the left one, let $S \subseteq S'$ be nonempty sets of samples,
with $J^\star_d$ as in Section~\ref{sec:proof_sp}, and let $F$ attain
$J^\star_d(S)$ with mean leaf predictions. Routing the samples of $S'$
through $F$ leaves no leaf empty and keeps its splits, depth and
predictions, so $F$ is feasible for $S'$. Each prediction lies between
$\min_i y_i$ and $\max_i y_i$, so each added sample costs at most
$\omega^2$, and
\begin{equation}
J^\star_d(S') \;\le\; J^\star_d(S) + |S' \setminus S|\,\omega^2.
\label{eq:supp_addrows}
\end{equation}
Since $k_p$ and $k_n$ are valid positions, $\mathcal{N}_L(k_p)$ and
$\mathcal{N}_R(k_n)$ are nonempty, and $J^\star_L(k) =
J^\star_{D-1}(\mathcal{N}_L(k))$, $J^\star_R(k) =
J^\star_{D-1}(\mathcal{N}_R(k))$. For $k_p < k < k_n$, the left side
of $k$ adds to $\mathcal{N}_L(k_p)$ the samples at sorted positions $k_p+1, \dots, k$,
and the right side adds to $\mathcal{N}_R(k_n)$ those at positions
$k+1, \dots, k_n$. These two sets partition $\mathcal{A}$, so
Eq.~\eqref{eq:supp_addrows} with $d = D-1$ on both sides gives
$J^\star(k) \le \Delta_{\mathrm{SP}} + |\mathcal{A}|\,\omega^2 \le
\mathrm{Gap}_{\mathrm{LB}}(j_1, k_p, k_n) + |\mathcal{A}|\,\omega^2$,
since $\Delta_{\mathrm{free}} \ge 0$.
\end{proof}

Without ties on the root feature, each trisection leaves about
a third of $\mathcal{A}$ in each sub-gap, so after $m$ nested
trisections the bound lies within about $3^{-m}|\mathcal{A}|\,\omega^2$ of
the cost of every threshold in the sub-gap, until the sub-gap has
at most $g_0$ interior positions and all of them are evaluated. The left inequality also gives a
sufficient condition for pruning, since a gap is pruned whenever
one of its thresholds costs at least $U + |\mathcal{A}|\,\omega^2$. The
proposition gives no instance-independent pruning guarantee, since it
does not separate thresholds whose costs lie within
$|\mathcal{A}|\,\omega^2$ of the optimum.

With $n_{\min} > 1$ the endpoint terms are the relaxed costs,
so only the right inequality is guaranteed. With $n_{\min} = 1$ the
implementation stores the exact endpoint optima, so the proposition
holds for the computed bound up to floating-point rounding.

\section{Per-Dataset Optimality Outcomes}

\label{supp:optimality}

Tables~\ref{tab:supp-time-d2}--\ref{tab:supp-mse-d4} give the per-dataset
detail behind Table~\ref{tab:optimality} of the main text, one pair of
tables per depth. The first table of each pair reports a time or status
per method. It is the runtime in seconds when the method reports
optimality to a gap below 0.1\%; otherwise it is the proven optimality
gap for the two continuous-optimum solvers that report one (CEDAR and
ORT), or TO for Quant-BnB and the STreeD/OSRT all-thresholds columns,
which report no gap. The optimality gap is $(U - \mathrm{LB})/U$, where $U$ is the objective of the returned tree and LB the proven lower bound. The threshold-guessing columns report the build and solve time of the selected configuration, or TO when it reached the time limit. CART is a greedy heuristic whose runtime is always
under one second, not comparable to the optimality-based methods, so
its time entry is dashed; its train error is still reported. The second table reports the train MSE of the
returned tree, the raw value, in scientific notation only for very large
or very small magnitudes. TO marks a run that reached the time limit, and the train-MSE table then shows the value of the tree it returned, or NS when it returned none. A run that exhausted memory shows OoM in both tables, and NS in a time table marks an execution error or no result written. An asterisk marks a run that finished using more than 128\,GB of memory, because the cluster scheduler did not enforce the requested 128\,GB limit on some nodes. In each row the best value is set in bold and the
second best underlined; nothing is marked when every value is equal.
In the time tables, a threshold-guessing column that is faster than
CEDAR on a dataset CEDAR solves to optimality is annotated in parentheses with its relative train-error excess
over CEDAR. STreeD and OSRT appear in both binarization regimes:
\emph{all-thr.} (full binarization, the only regime whose optimality
certificate transfers to the continuous problem) and \emph{guess.}
(gradient-boosted threshold guessing, a heuristic, reported for the
configuration with the lowest train MSE per dataset). Quant-BnB is
defined only for depths 2 and 3. Datasets are ordered by sample size; all results use seed~42, and every reported result
is a single run. All experiments ran on Linux machines with
128\,GB of system RAM and CUDA 12.1, on the hardware and software
listed in the Experimental Setup of the main text.
Every CEDAR run outside the free-leaf ablation uses the solver's
best configuration of the lower bounds of
Section~\ref{sec:lbs} of the main text.

\begin{table*}[p]
  \centering
  \footnotesize
  \setlength{\tabcolsep}{3pt}
  \renewcommand{\arraystretch}{1.3}
  \caption{Depth-2 per-dataset time and status.}
  \label{tab:supp-time-d2}
  \begin{tabular}{l rrrrrrrr}
\toprule
Dataset & CEDAR & CART & Q-BnB & ORT & STreeD all-thr. & OSRT all-thr. & STreeD guess. & OSRT guess. \\
\midrule
Auto MPG & 0.21 & -- & \underline{0.05} & 279.50 & \textbf{0.04} & 1.26 & \underline{0.05} (+0.0\%) & 0.11 (+0.0\%) \\
QSAR Aquatic & 0.22 & -- & \underline{0.06} & 11.31\% & 0.25 & 14.82 & \textbf{0.03} (+0.0\%) & 0.07 (+0.0\%) \\
QSAR Fish & 0.23 & -- & \underline{0.06} & 1685.47 & 0.49 & 54.73 & \textbf{0.04} (+0.0\%) & 0.12 (+0.0\%) \\
Concrete & 0.23 & -- & \underline{0.04} & 2633.52 & 0.50 & 78.24 & \textbf{0.03} (+0.0\%) & 0.07 (+0.0\%) \\
Medical Cost & 0.24 & -- & \underline{0.04} & 300.89 & 0.10 & 15.51 & \textbf{0.02} (+0.0\%) & 0.07 (+0.0\%) \\
Airfoil & 0.26 & -- & \textbf{0.02} & 1899.01 & \textbf{0.02} & 3.17 & \textbf{0.02} (+0.0\%) & \underline{0.09} (+0.0\%) \\
Pollen & 0.28 & -- & \textbf{0.10} & 100\% & 77.55 & TO & \underline{0.18} (+0.1\%) & 1.01 \\
Abalone & 0.23 & -- & 0.33 & 100\% & 26.60 & 1709.62 & \textbf{0.06} (+0.0\%) & \underline{0.11} (+0.0\%) \\
Computer Activity & \underline{0.79} & -- & 1.22 & 100\% & OoM & OoM & \textbf{0.42} (+0.0\%) & 0.83 \\
Seoul Bike & \underline{0.28} & -- & 0.59 & 100\% & 19.22 & TO & \textbf{0.11} (+0.3\%) & 0.68 \\
CC Power Plant & 0.26 & -- & \underline{0.13} & 100\% & 134.86 & OoM & \textbf{0.12} (+0.0\%) & 1.40 \\
Electrical Grid & \textbf{0.29} & -- & 0.91 & 100\% & TO & TO & \underline{0.56} & 10.84 \\
Radius Queries & 0.25 & -- & \textbf{0.06} & 100\% & OoM & OoM & \underline{0.24} (+0.0\%) & 1.12 \\
H460 Cytometry & \textbf{0.32} & -- & 13.88 & 100\% & OoM & OoM & \underline{0.62} & 5.16 \\
Carbon Nanotubes & 0.26 & -- & \underline{0.19} & 100\% & 514.10$^{*}$ & OoM & \textbf{0.14} (+0.0\%) & 3.18 \\
Elevators & \underline{0.28} & -- & 2.12 & 100\% & 14.51 & 1613.86 & \textbf{0.22} (+0.0\%) & 0.41  \\
Bike Sharing & \textbf{0.26} & -- & 0.52 & 100\% & \underline{0.41} & 118.80 & 0.65 & 3.49 \\
Appliances & \textbf{0.35} & -- & 18.08 & 100\% & TO & TO & \underline{0.62} & 0.88 \\
California & \textbf{0.28} & -- & 0.50 & 100\% & OoM & OoM & \underline{0.32} & 2.63 \\
BNG lowbwt & \underline{0.30} & -- & 0.38 & 100\% & TO & TO & \textbf{0.26} (+0.0\%) & 30.59 \\
Steel Industry & \underline{0.29} & -- & 0.65 & 100\% & 528.86$^{*}$ & OoM & \textbf{0.14} (+0.0\%) & 3.71 \\
Gas Turbine & \textbf{0.32} & -- & \underline{1.63} & 100\% & TO & TO & 6.56 & 62.47 \\
Online News & \textbf{0.54} & -- & 158.30 & 100\% & OoM & TO & \underline{20.24} & 40.33   \\
Friedman \#1 & \textbf{0.30} & -- & 1.45 & 100\% & 782.40$^{*}$ & OoM & \underline{0.78} & 32.55 \\
Protein Tertiary & \textbf{0.33} & -- & 3.01 & 100\% & TO & TO & \underline{0.96} & 20.93  \\
Tetouan Power & \textbf{0.30} & -- & 1.89 & 100\% & OoM & TO & \underline{0.70} & 39.28  \\
Diamonds & \textbf{0.30} & -- & \underline{2.10} & 100\% & 63.78 & OoM & 3.16 & 24.88 \\
Movies & \textbf{0.32} & -- & 2.43 & 100\% & 434.40 & OoM & \underline{0.55} & 2.43 \\
CPSSW8 & \underline{0.27} & -- & 0.38 & 100\% & \textbf{0.18} & 16.46 & 0.34 & 11.40 \\
Ohlsson Moped & \textbf{0.29} & -- & \underline{0.67} & 100\% & 1.09 & 205.06 & 1.89 & 5.52 \\
Micro Gas Turb. & \underline{0.28} & -- & \textbf{0.20} & 100\% & TO & TO & 0.57 & 169.17 \\
InstEval & \underline{0.27} & -- & 0.40 & 100\% & \textbf{0.16} & 3.67 & 0.48 & 2.57 \\
KDD Cup & \textbf{0.47} & -- & 71.56 & 100\% & TO & OoM & \underline{4.35} & 5.61 \\
Municipal Debt & \textbf{0.33} & -- & \underline{6.97} & 100\% & OoM & TO & 307.26 & 80.04   \\
Mortgages & \textbf{0.30} & -- & 0.97 & 100\% & 0.92 & 5.92 & \underline{0.46} & 1.48 \\
Real Estate & \textbf{0.50} & -- & \underline{7.17} & 100\% & OoM & OoM & 159.26 & 362.30   \\
Electric Vehicle & \textbf{0.46} & -- & 4.02 & 100\% & 784.12$^{*}$ & OoM & \underline{2.60} & 5.60 \\
Warehouse Sales & \textbf{0.34} & -- & \underline{10.84} & 100\% & OoM & TO & 1774.93 & 81.44   \\
NYC Flights & \textbf{0.40} & -- & 8.61 & 100\% & OoM & TO & \underline{5.11} & 11.67 \\
NAFLD2 & \textbf{0.43} & -- & 20.74 & 100\% & OoM & TO & \underline{4.17} & 51.08   \\
Santiago Taxi & \textbf{0.72} & -- & 210.61 & 100\% & OoM & OoM & 2333.69 & \underline{109.47} \\
Household Power & \textbf{1.05} & -- & \underline{19.37} & TO & OoM & OoM & 190.06 & TO  \\
Austrian Traffic & \textbf{4.47} & -- & 1024.39 & TO & OoM & OoM & \underline{101.37} & TO  \\
\bottomrule
\end{tabular}
\end{table*}

\begin{table*}[p]
  \centering
  \footnotesize
  \setlength{\tabcolsep}{3pt}
  \renewcommand{\arraystretch}{1.3}
  \caption{Depth-2 per-dataset train MSE of the returned tree.}
  \label{tab:supp-mse-d2}
  \begin{tabular}{l rrrrrrrr}
\toprule
Dataset & CEDAR & CART & Q-BnB & ORT & STreeD all-thr. & OSRT all-thr. & STreeD guess. & OSRT guess. \\
\midrule
Auto MPG & \textbf{14.55} & \underline{15.79} & \textbf{14.55} & \textbf{14.55} & \textbf{14.55} & \textbf{14.55} & \textbf{14.55} & \textbf{14.55} \\
QSAR Aquatic & \textbf{1.65} & \underline{1.79} & \textbf{1.65} & \textbf{1.65} & \textbf{1.65} & \textbf{1.65} & \textbf{1.65} & \textbf{1.65} \\
QSAR Fish & \textbf{1.16} & \underline{1.18} & \textbf{1.16} & \textbf{1.16} & \textbf{1.16} & \textbf{1.16} & \textbf{1.16} & \textbf{1.16} \\
Concrete & \textbf{145.64} & \underline{148.37} & \textbf{145.64} & \textbf{145.64} & \textbf{145.64} & \textbf{145.64} & \textbf{145.64} & \textbf{145.64} \\
Medical Cost & 2.59e7 & 2.59e7 & 2.59e7 & 2.59e7 & 2.59e7 & 2.59e7 & 2.59e7 & 2.59e7 \\
Airfoil & \textbf{29.70} & \underline{29.82} & \textbf{29.70} & \textbf{29.70} & \textbf{29.70} & \textbf{29.70} & \textbf{29.70} & \textbf{29.70} \\
Pollen & \textbf{6.54} & \underline{6.64} & \textbf{6.54} & \underline{6.64} & \textbf{6.54} & NS & \textbf{6.54} & \textbf{6.54} \\
Abalone & 6.24 & 6.24 & 6.24 & 6.24 & 6.24 & 6.24 & 6.24 & 6.24 \\
Computer Activity & \textbf{36.01} & \underline{36.15} & \textbf{36.01} & \underline{36.15} & OoM & OoM & \textbf{36.01} & \textbf{36.01} \\
Seoul Bike & 2.30e5 & 2.30e5 & 2.30e5 & 2.30e5 & 2.30e5 & NS & 2.30e5 & 2.30e5 \\
CC Power Plant & \textbf{40.88} & \underline{40.89} & \textbf{40.88} & \underline{40.89} & \textbf{40.88} & OoM & \textbf{40.88} & \textbf{40.88} \\
Electrical Grid & \textbf{1.04e-3} & \underline{1.07e-3} & \textbf{1.04e-3} & \underline{1.07e-3} & NS & NS & \textbf{1.04e-3} & \textbf{1.04e-3} \\
Radius Queries & \textbf{2964.40} & \underline{3833.23} & \textbf{2964.40} & \underline{3833.23} & OoM & OoM & \textbf{2964.40} & \textbf{2964.40} \\
H460 Cytometry & 2.48e4 & 2.48e4 & 2.48e4 & 2.48e4 & OoM & OoM & 2.48e4 & 2.48e4 \\
Carbon Nanotubes & 3.88e-3 & 3.88e-3 & 3.88e-3 & 3.88e-3 & 3.88e-3$^{*}$ & OoM & 3.88e-3 & 3.88e-3 \\
Elevators & 2.75e-5 & 2.75e-5 & 2.75e-5 & 2.75e-5 & 2.75e-5 & 2.75e-5 & 2.75e-5 & 2.75e-5  \\
Bike Sharing & \textbf{1.86e4} & \underline{1.94e4} & \textbf{1.86e4} & \underline{1.94e4} & \textbf{1.86e4} & \textbf{1.86e4} & \textbf{1.86e4} & \textbf{1.86e4} \\
Appliances & 9891.58 & 9891.58 & 9891.58 & 9891.58 & NS & NS & 9891.58 & 9891.58 \\
California & 7.35e9 & 7.35e9 & 7.35e9 & 7.35e9 & OoM & OoM & 7.35e9 & 7.35e9 \\
BNG lowbwt & 2.33e5 & 2.33e5 & 2.33e5 & 2.33e5 & NS & NS & 2.33e5 & 2.33e5 \\
Steel Industry & \textbf{60.19} & \underline{72.40} & \textbf{60.19} & \underline{72.40} & \textbf{60.19}$^{*}$ & OoM & \textbf{60.19} & \textbf{60.19} \\
Gas Turbine & \textbf{74.59} & 74.98 & \textbf{74.59} & 74.98 & NS & NS & \underline{74.60} & \underline{74.60} \\
Online News & \textbf{1.38e8} & 1.63e8 & \textbf{1.38e8} & 1.63e8 & OoM & NS & \underline{1.44e8} & \underline{1.44e8}  \\
Friedman \#1 & 14.54 & 14.54 & 14.54 & 14.54 & 14.54$^{*}$ & OoM & 14.54 & 14.54 \\
Protein Tertiary & \textbf{31.12} & 31.48 & \textbf{31.12} & 31.48 & NS & NS & \underline{31.13} & \underline{31.13} \\
Tetouan Power & \textbf{4.11e7} & \underline{4.12e7} & \textbf{4.11e7} & \underline{4.12e7} & OoM & NS & \textbf{4.11e7} & \textbf{4.11e7}  \\
Diamonds & 2.70e6 & 2.70e6 & 2.70e6 & 2.70e6 & 2.70e6 & OoM & 2.70e6 & 2.70e6 \\
Movies & 1.34 & 1.34 & 1.34 & 1.34 & 1.34 & OoM & 1.34 & 1.34 \\
CPSSW8 & 83.19 & 83.19 & 83.19 & 83.19 & 83.19 & 83.19 & 83.19 & 83.19 \\
Ohlsson Moped & 1.59 & 1.59 & 1.59 & 1.59 & 1.59 & 1.59 & 1.59 & 1.59 \\
Micro Gas Turb. & 1.22e5 & 1.22e5 & 1.22e5 & 1.22e5 & NS & NS & 1.22e5 & 1.22e5 \\
InstEval & 1.77 & 1.77 & 1.77 & 1.77 & 1.77 & 1.77 & 1.77 & 1.77 \\
KDD Cup & \textbf{18.92} & 20.02 & \textbf{18.92} & 20.02 & NS & OoM & \underline{19.37} & \underline{19.37} \\
Municipal Debt & \textbf{2.33e9} & \underline{2.57e9} & \textbf{2.33e9} & \underline{2.57e9} & OoM & NS & \textbf{2.33e9} & 2.60e9  \\
Mortgages & 368.11 & 368.11 & 368.11 & 368.11 & 368.11 & 368.11 & 368.11 & 368.11 \\
Real Estate & \textbf{3.82e11} & \underline{5.31e11} & \textbf{3.82e11} & \underline{5.31e11} & OoM & OoM & \textbf{3.82e11} & \textbf{3.82e11}   \\
Electric Vehicle & \textbf{944.43} & \underline{1080.90} & \textbf{944.43} & \underline{1080.90} & \textbf{944.43}$^{*}$ & OoM & \textbf{944.43} & \textbf{944.43} \\
Warehouse Sales & \textbf{3.90e4} & 4.01e4 & \textbf{3.90e4} & 4.01e4 & OoM & NS & \textbf{3.90e4} & \underline{3.93e4}  \\
NYC Flights & \textbf{676.99} & \underline{955.00} & \textbf{676.99} & \underline{955.00} & OoM & NS & \textbf{676.99} & \textbf{676.99} \\
NAFLD2 & \textbf{1895.28} & \underline{2139.99} & \textbf{1895.28} & \underline{2139.99} & OoM & NS & \textbf{1895.28} & \textbf{1895.28}  \\
Santiago Taxi & \textbf{8.44e7} & 8.50e7 & \textbf{8.44e7} & 8.50e7 & OoM & OoM & \underline{8.47e7} & \underline{8.47e7} \\
Household Power & \textbf{0.08} & \underline{0.09} & \textbf{0.08} & NS & OoM & OoM & \textbf{0.08} & NS \\
Austrian Traffic & \textbf{4.93e4} & \underline{4.94e4} & \textbf{4.93e4} & NS & OoM & OoM & \textbf{4.93e4} & NS \\
\bottomrule
\end{tabular}
\end{table*}

\begin{table*}[p]
  \centering
  \footnotesize
  \setlength{\tabcolsep}{3pt}
  \renewcommand{\arraystretch}{1.3}
  \caption{Depth-3 per-dataset time and status.}
  \label{tab:supp-time-d3}
  \begin{tabular}{l rrrrrrrr}
\toprule
Dataset & CEDAR & CART & Q-BnB & ORT & STreeD all-thr. & OSRT all-thr. & STreeD guess. & OSRT guess. \\
\midrule
Auto MPG & 0.56 & -- & 1.76 & 99.94\% & 2.61 & 66.49 & \textbf{0.03} (+0.4\%) & \underline{0.08} (+0.4\%) \\
QSAR Aquatic & \underline{0.44} & -- & 5.74 & 100\% & 65.04 & 1791.58 & \textbf{0.36} (+2.1\%) & 7.66 \\
QSAR Fish & 0.44 & -- & 10.06 & 100\% & 125.37 & 5985.03 & \textbf{0.02} (+0.0\%) & \underline{0.24} (+0.0\%) \\
Concrete & 0.58 & -- & 46.92 & 100\% & 138.48 & OoM & \textbf{0.06} (+0.0\%) & \underline{0.07} (+0.0\%) \\
Medical Cost & 0.46 & -- & 0.60 & 100\% & 3.51 & 324.07 & \textbf{0.03} (+0.0\%) & \underline{0.11} (+0.0\%) \\
Airfoil & 0.59 & -- & 2.92 & 100\% & \textbf{0.25} & 26.82 & \underline{0.26} (+0.1\%) & 7.56 \\
Pollen & \textbf{0.43} & -- & 31.26 & 100\% & TO & OoM & \underline{1.07} & 61.27 \\
Abalone & \underline{0.63} & -- & 386.51 & 100\% & 13039.20 & OoM & \textbf{0.31} (+0.0\%) & 5.90 \\
Computer Activity & \textbf{4.25} & -- & 9397.33 & 100\% & OoM & OoM & \underline{6.19} & 89.30 \\
Seoul Bike & \textbf{0.63} & -- & 636.39 & 100\% & 5982.57 & OoM & \underline{0.82} & 8.85 \\
CC Power Plant & \textbf{0.63} & -- & 16.05 & 100\% & TO & OoM & \underline{1.12} & 39.51 \\
Electrical Grid & \textbf{11.86} & -- & 696.33 & 100\% & OoM & OoM & \underline{20.65} & 40.69 \\
Radius Queries & \textbf{0.84} & -- & 11.70 & 100\% & OoM & OoM & \underline{1.24} & 4.47 \\
H460 Cytometry & 193.12 & -- & NS & 100\% & OoM & OoM & \underline{58.02} (+0.1\%) & \textbf{25.67} (+0.2\%) \\
Carbon Nanotubes & \underline{1.63} & -- & 21.86 & 100\% & 2722.75$^{*}$ & OoM & \textbf{0.24} (+0.1\%) & 3.94 \\
Elevators & \underline{2.06} & -- & 2270.90 & 100\% & 1769.42 & OoM & \textbf{1.30} (+0.0\%) & 4.18 \\
Bike Sharing & \textbf{0.65} & -- & 98.00 & 100\% & 4.03 & OoM & \underline{1.26} & 16.04 \\
Appliances & 242.39 & -- & TO & 100\% & OoM & OoM & \underline{16.56} (+0.5\%) & \textbf{15.75} (+1.2\%) \\
California & \textbf{3.65} & -- & 422.38 & 100\% & OoM & OoM & 12.62 & \underline{6.86} \\
BNG lowbwt & \underline{7.67} & -- & 77.36 & 100\% & OoM & OoM & \textbf{0.56} (+0.0\%) & 31.82 \\
Steel Industry & \textbf{0.85} & -- & 2956.37 & 100\% & OoM & OoM & \underline{1.17} & 5.47 \\
Gas Turbine & \textbf{24.89} & -- & 3666.70 & 100\% & TO & TO & 166.84 & \underline{25.38} \\
Online News & 282.58 & -- & TO & 100\% & OoM & OoM & \underline{19.57} (+26\%) & \textbf{12.01} (+27\%) \\
Friedman \#1 & \textbf{3.68} & -- & 736.86 & 100\% & OoM & OoM & \underline{9.02} & 34.35 \\
Protein Tertiary & 99.94 & -- & 8443.45 & 100\% & TO & OoM & \underline{97.94} (+0.1\%) & \textbf{23.90} (+1.0\%) \\
Tetouan Power & \textbf{6.06} & -- & TO & 100\% & OoM & OoM & \underline{50.91} & 55.10 \\
Diamonds & \textbf{1.87} & -- & 782.24 & 100\% & 2036.46 & OoM & \underline{19.87} & 25.62 \\
Movies & \textbf{1.90} & -- & 1227.72 & 100\% & 5087.51 & OoM & \underline{3.20} & 11.05 \\
CPSSW8 & \underline{0.46} & -- & 32.16 & 100\% & \textbf{0.37} & 30.16 & 0.74 & 14.09 \\
Ohlsson Moped & \underline{0.66} & -- & 250.39 & 100\% & 7.41 & OoM & \textbf{0.35} (+0.0\%) & 6.54 \\
Micro Gas Turb. & \textbf{1.06} & -- & 57.68 & 100\% & OoM & TO & \underline{8.45} & 193.43 \\
InstEval & \underline{0.46} & -- & 8.30 & 100\% & \textbf{0.24} & 9.90 & 1.48 & 8.53 \\
KDD Cup & 449.39 & -- & TO & 100\% & TO & OoM & \underline{416.17} (+4.8\%) & \textbf{138.26} (+5.7\%) \\
Municipal Debt & \textbf{21.14} & -- & NS & 100\% & OoM & OoM & 310.39 & \underline{110.24} \\
Mortgages & \textbf{0.52} & -- & 59.30 & 100\% & \underline{1.00} & 11.60 & 1.39 & 2.80 \\
Real Estate & \textbf{33.41} & -- & NS & 100\% & OoM & OoM & 181.27 & \underline{140.63}  \\
Electric Vehicle & \textbf{4.06} & -- & 408.52 & 100\% & OoM & OoM & \underline{8.92} & 43.51 \\
Warehouse Sales & \textbf{15.00} & -- & NS & 100\% & OoM & OoM & 1869.98 & \underline{43.01}  \\
NYC Flights & \textbf{7.90} & -- & 882.53 & 100\% & OoM & OoM & \underline{14.01} & 23.92 \\
NAFLD2 & 65.02 & -- & TO & 100\% & OoM & OoM & \textbf{9.38} (+65\%) & \underline{59.92} (+65\%)  \\
Santiago Taxi & 5309.19 & -- & TO & 100\% & OoM & OoM & \underline{91.80} (+1.4\%) & \textbf{40.66} (+2.1\%) \\
Household Power & \textbf{22.58} & -- & 784.05 & OoM & OoM & OoM & \underline{195.51} & 269.99  \\
Austrian Traffic & \underline{2266.17} & -- & TO & OoM & OoM & OoM & \textbf{2002.60} (+3.8\%) & NS  \\
\bottomrule
\end{tabular}
\end{table*}

\begin{table*}[p]
  \centering
  \footnotesize
  \setlength{\tabcolsep}{3pt}
  \renewcommand{\arraystretch}{1.3}
  \caption{Depth-3 per-dataset train MSE of the returned tree.}
  \label{tab:supp-mse-d3}
  \begin{tabular}{l rrrrrrrr}
\toprule
Dataset & CEDAR & CART & Q-BnB & ORT & STreeD all-thr. & OSRT all-thr. & STreeD guess. & OSRT guess. \\
\midrule
Auto MPG & \textbf{7.77} & 8.01 & \textbf{7.77} & 8.01 & \textbf{7.77} & \underline{7.80} & \underline{7.80} & \underline{7.80} \\
QSAR Aquatic & \textbf{1.14} & 1.48 & \textbf{1.14} & 1.48 & \textbf{1.14} & \textbf{1.14} & \underline{1.17} & \underline{1.17} \\
QSAR Fish & \textbf{0.92} & \underline{0.99} & \textbf{0.92} & \underline{0.99} & \textbf{0.92} & \textbf{0.92} & \textbf{0.92} & \textbf{0.92} \\
Concrete & \textbf{94.90} & \underline{101.35} & \textbf{94.90} & \underline{101.35} & \textbf{94.90} & OoM & \textbf{94.90} & \textbf{94.90} \\
Medical Cost & \textbf{2.14e7} & \underline{2.16e7} & \textbf{2.14e7} & \underline{2.16e7} & \textbf{2.14e7} & \textbf{2.14e7} & \textbf{2.14e7} & \textbf{2.14e7} \\
Airfoil & \textbf{22.43} & 24.42 & \textbf{22.43} & 24.42 & \textbf{22.43} & \textbf{22.43} & \underline{22.45} & \underline{22.45} \\
Pollen & \textbf{5.41} & 5.81 & \textbf{5.41} & 5.81 & \textbf{5.41} & OoM & \underline{5.43} & \underline{5.43} \\
Abalone & \textbf{5.42} & \underline{5.72} & \textbf{5.42} & \underline{5.72} & \textbf{5.42} & OoM & \textbf{5.42} & \textbf{5.42} \\
Computer Activity & \textbf{21.70} & 21.85 & \textbf{21.70} & 21.85 & OoM & OoM & \textbf{21.70} & \underline{21.73} \\
Seoul Bike & \textbf{1.68e5} & 1.71e5 & \textbf{1.68e5} & 1.71e5 & \textbf{1.68e5} & OoM & \underline{1.69e5} & \underline{1.69e5} \\
CC Power Plant & \textbf{26.24} & 26.65 & \textbf{26.24} & 26.65 & \textbf{26.24} & OoM & \underline{26.30} & \underline{26.30} \\
Electrical Grid & \textbf{8.63e-4} & 9.01e-4 & \textbf{8.63e-4} & 9.01e-4 & OoM & OoM & \underline{8.67e-4} & 8.69e-4 \\
Radius Queries & \textbf{1399.24} & 2037.72 & \textbf{1399.24} & 2037.72 & OoM & OoM & \underline{1399.36} & 1429.20 \\
H460 Cytometry & \textbf{2.46e4} & \underline{2.47e4} & NS & \underline{2.47e4} & OoM & OoM & \textbf{2.46e4} & \textbf{2.46e4} \\
Carbon Nanotubes & \textbf{9.88e-4} & \underline{9.89e-4} & \textbf{9.88e-4} & \underline{9.89e-4} & \textbf{9.88e-4}$^{*}$ & OoM & \underline{9.89e-4} & \underline{9.89e-4} \\
Elevators & \textbf{2.29e-5} & \underline{2.33e-5} & \textbf{2.29e-5} & \underline{2.33e-5} & \textbf{2.29e-5} & OoM & \textbf{2.29e-5} & \textbf{2.29e-5} \\
Bike Sharing & \textbf{1.44e4} & \underline{1.67e4} & \textbf{1.44e4} & \underline{1.67e4} & \textbf{1.44e4} & OoM & \textbf{1.44e4} & \textbf{1.44e4} \\
Appliances & \textbf{9369.12} & 9523.84 & 9447.50 & 9523.84 & OoM & OoM & \underline{9415.60} & 9482.58 \\
California & \textbf{6.40e9} & 6.71e9 & \textbf{6.40e9} & 6.71e9 & OoM & OoM & \textbf{6.40e9} & \underline{6.43e9} \\
BNG lowbwt & \textbf{2.23e5} & 2.26e5 & \underline{2.24e5} & 2.26e5 & OoM & OoM & \textbf{2.23e5} & \textbf{2.23e5} \\
Steel Industry & \textbf{17.91} & \underline{21.02} & \textbf{17.91} & \underline{21.02} & OoM & OoM & \textbf{17.91} & \textbf{17.91} \\
Gas Turbine & \textbf{60.18} & 63.19 & \textbf{60.18} & 63.19 & NS & NS & \underline{60.37} & 62.87 \\
Online News & \textbf{9.23e7} & 1.40e8 & 1.23e8 & 1.40e8 & OoM & OoM & \underline{1.16e8} & 1.17e8 \\
Friedman \#1 & \textbf{10.20} & 10.24 & \textbf{10.20} & 10.24 & OoM & OoM & \textbf{10.20} & \underline{10.22} \\
Protein Tertiary & \textbf{28.85} & 29.27 & \textbf{28.85} & 29.27 & NS & OoM & \underline{28.88} & 29.14 \\
Tetouan Power & \textbf{3.93e7} & \underline{3.95e7} & \textbf{3.93e7} & \underline{3.95e7} & OoM & OoM & \textbf{3.93e7} & \textbf{3.93e7} \\
Diamonds & \textbf{1.64e6} & 1.73e6 & \textbf{1.64e6} & 1.73e6 & \textbf{1.64e6} & OoM & \textbf{1.64e6} & \underline{1.65e6} \\
Movies & \textbf{1.10} & \underline{1.12} & \textbf{1.10} & \underline{1.12} & \textbf{1.10} & OoM & \textbf{1.10} & \textbf{1.10} \\
CPSSW8 & \textbf{78.99} & \underline{79.00} & \textbf{78.99} & \underline{79.00} & \textbf{78.99} & \textbf{78.99} & \textbf{78.99} & \textbf{78.99} \\
Ohlsson Moped & 1.53 & 1.53 & 1.53 & 1.53 & 1.53 & OoM & 1.53 & 1.53 \\
Micro Gas Turb. & \textbf{1.01e5} & \underline{1.10e5} & \textbf{1.01e5} & \underline{1.10e5} & OoM & NS & \textbf{1.01e5} & \textbf{1.01e5} \\
InstEval & \textbf{1.76} & \underline{1.77} & \textbf{1.76} & \underline{1.77} & \textbf{1.76} & \textbf{1.76} & \textbf{1.76} & \textbf{1.76} \\
KDD Cup & \textbf{18.10} & 19.89 & \underline{18.84} & 19.89 & NS & OoM & 18.97 & 19.14 \\
Municipal Debt & \textbf{1.73e9} & 2.28e9 & NS & 2.28e9 & OoM & OoM & \textbf{1.73e9} & \underline{1.88e9} \\
Mortgages & 364.53 & 364.53 & 364.53 & 364.53 & 364.53 & 364.53 & 364.53 & 364.53 \\
Real Estate & \textbf{1.67e11} & 5.01e11 & NS & 5.01e11 & OoM & OoM & \textbf{1.67e11} & \underline{4.85e11}  \\
Electric Vehicle & \textbf{407.30} & \underline{571.73} & \textbf{407.30} & \underline{571.73} & OoM & OoM & \textbf{407.30} & \textbf{407.30} \\
Warehouse Sales & \textbf{2.78e4} & 3.28e4 & NS & 3.28e4 & OoM & OoM & \underline{2.92e4} & 3.31e4  \\
NYC Flights & \textbf{216.71} & \underline{342.75} & \textbf{216.71} & \underline{342.75} & OoM & OoM & \textbf{216.71} & \textbf{216.71} \\
NAFLD2 & \textbf{953.95} & 1604.19 & \underline{1578.20} & 1604.19 & OoM & OoM & \underline{1578.20} & \underline{1578.20}  \\
Santiago Taxi & \textbf{8.29e7} & 8.50e7 & \underline{8.40e7} & 8.50e7 & OoM & OoM & \underline{8.40e7} & 8.46e7 \\
Household Power & \textbf{0.03} & \textbf{0.03} & \textbf{0.03} & OoM & OoM & OoM & \textbf{0.03} & \underline{0.07}  \\
Austrian Traffic & \textbf{4.70e4} & 4.93e4 & 4.91e4 & OoM & OoM & OoM & \underline{4.89e4} & NS  \\
\bottomrule
\end{tabular}
\end{table*}

\begin{table*}[p]
  \centering
  \footnotesize
  \setlength{\tabcolsep}{3pt}
  \renewcommand{\arraystretch}{1.3}
  \caption{Depth-4 per-dataset time and status.}
  \label{tab:supp-time-d4}
  \begin{tabular}{l rrrrrrr}
\toprule
Dataset & CEDAR & CART & ORT & STreeD all-thr. & OSRT all-thr. & STreeD guess. & OSRT guess. \\
\midrule
Auto MPG & \textbf{1.38} & -- & 100\% & 448.59 & TO & \underline{2.27} & TO \\
QSAR Aquatic & \textbf{2.97} & -- & 100\% & 34736.10 & OoM & \underline{15.65} & TO \\
QSAR Fish & \textbf{3.78} & -- & 100\% & TO & OoM & \underline{15.58} & TO \\
Concrete & \underline{3.78} & -- & 99.99\% & TO & OoM & \textbf{0.96} (+0.8\%) & TO \\
Medical Cost & \textbf{0.77} & -- & 100\% & 842.09 & OoM & \underline{1.99} & 17.78 \\
Airfoil & \textbf{0.78} & -- & 100\% & 14.64 & TO & \underline{1.71} & TO \\
Pollen & \underline{49.59} & -- & 100\% & TO & OoM & \textbf{14.44} (+0.9\%) & TO \\
Abalone & \underline{131.07} & -- & 100\% & TO & OoM & \textbf{48.95} (+0.9\%) & TO \\
Computer Activity & \underline{4024.98} & -- & 100\% & OoM & OoM & \textbf{11.61} (+1.9\%) & TO \\
Seoul Bike & \underline{48.00} & -- & 100\% & TO & OoM & \textbf{1.86} (+0.8\%) & TO \\
CC Power Plant & \textbf{41.20} & -- & 100\% & TO & OoM & \underline{161.57} & TO \\
Electrical Grid & 5317.82 & -- & 100\% & OoM & OoM & \underline{116.72} (+0.7\%) & \textbf{20.52} (+1.8\%) \\
Radius Queries & \underline{106.70} & -- & 100\% & OoM & OoM & 368.86 & \textbf{18.52} (+14\%) \\
H460 Cytometry & 89.19\% & -- & 100\% & OoM & OoM & \underline{223.29} & \textbf{38.69} \\
Carbon Nanotubes & \underline{26.60} & -- & 100\% & TO$^{*}$ & OoM & \textbf{4.22} (+0.0\%) & TO \\
Elevators & 472.18 & -- & 100\% & TO & OoM & \underline{97.49} (+0.1\%) & \textbf{14.53} (+7.3\%) \\
Bike Sharing & \underline{21.43} & -- & 100\% & 412.85 & OoM & \textbf{3.07} (+0.3\%) & TO \\
Appliances & 82.68\% & -- & 100\% & OoM & OoM & 450.81 & TO \\
California & 1099.04 & -- & 100\% & OoM & OoM & \underline{355.50} (+0.3\%) & \textbf{9.44} (+7.3\%) \\
BNG lowbwt & \underline{1199.40} & -- & 100\% & OoM & OoM & \textbf{54.05} (+0.0\%) & TO \\
Steel Industry & \underline{43.84} & -- & 100\% & OoM & OoM & \textbf{30.11} (+0.1\%) & TO \\
Gas Turbine & \underline{13782.53} & -- & 100\% & OoM & OoM & \textbf{1606.53} (+0.4\%) & TO \\
Online News & 98.54\% & -- & 100\% & OoM & OoM & \underline{406.98} & \textbf{27.75}  \\
Friedman \#1 & \underline{1090.37} & -- & 100\% & OoM & OoM & 3119.58 & \textbf{37.08} (+2.8\%) \\
Protein Tertiary & 99.53\% & -- & 100\% & TO & OoM & \underline{1567.27} & \textbf{29.76} \\
Tetouan Power & 2532.12 & -- & 100\% & OoM & OoM & \underline{1209.81} (+0.2\%) & \textbf{46.10} (+1.4\%) \\
Diamonds & 198.12 & -- & 100\% & TO & OoM & \underline{88.16} (+0.9\%) & \textbf{22.03} (+85\%) \\
Movies & 320.13 & -- & 100\% & TO & OoM & \textbf{1.69} (+0.0\%) & \underline{9.75} (+1.3\%) \\
CPSSW8 & 4.03 & -- & 100\% & \underline{2.45} & OoM & \textbf{0.77} (+0.0\%) & 16.56 \\
Ohlsson Moped & 17.25 & -- & 100\% & 335.13 & OoM & \textbf{0.74} (+0.0\%) & \underline{13.72} (+0.0\%) \\
Micro Gas Turb. & 256.90 & -- & 100\% & OoM & OoM & \textbf{26.67} (+1.6\%) & \underline{199.89} (+12\%) \\
InstEval & \underline{2.04} & -- & 100\% & \textbf{0.18} & 30.04 & 4.18 & 7.75 \\
KDD Cup & 99.83\% & -- & 100\% & OoM & OoM & 852.69 & TO \\
Municipal Debt & 24170.76 & -- & 100\% & OoM & OoM & \underline{378.90} (+1.2\%) & \textbf{86.25} (+32\%) \\
Mortgages & \underline{11.94} & -- & 100\% & \textbf{1.24} & TO & 19.24 & TO \\
Real Estate & \underline{24213.74} & -- & 100\% & OoM & OoM & \textbf{331.92} (+0.0\%) & TO  \\
Electric Vehicle & 299.63 & -- & 100\% & TO$^{*}$ & OoM & \textbf{8.52} (+23\%) & \underline{12.78} (+184\%) \\
Warehouse Sales & 12617.49 & -- & 100\% & OoM & OoM & \underline{1997.33} (+9.3\%) & \textbf{40.34} (+124\%) \\
NYC Flights & \underline{9919.22} & -- & 100\% & OoM & OoM & \textbf{65.72} (+0.0\%) & TO \\
NAFLD2 & 17116.19 & -- & 100\% & OoM & OoM & \underline{641.79} (+173\%) & \textbf{65.90} (+491\%) \\
Santiago Taxi & 99.99\% & -- & 100\% & OoM & OoM & \underline{2318.23} & \textbf{47.39} \\
Household Power & 1754.25 & -- & OoM & OoM & OoM & \underline{1126.09} (+0.0\%) & \textbf{299.13} (+173\%)  \\
Austrian Traffic & 98.99\% & -- & OoM & OoM & OoM & 2258.90 & NS  \\
\bottomrule
\end{tabular}
\end{table*}

\begin{table*}[p]
  \centering
  \footnotesize
  \setlength{\tabcolsep}{3pt}
  \renewcommand{\arraystretch}{1.3}
  \caption{Depth-4 per-dataset train MSE of the returned tree.}
  \label{tab:supp-mse-d4}
  \begin{tabular}{l rrrrrrr}
\toprule
Dataset & CEDAR & CART & ORT & STreeD all-thr. & OSRT all-thr. & STreeD guess. & OSRT guess. \\
\midrule
Auto MPG & \textbf{4.70} & 5.37 & 5.37 & \textbf{4.70} & \textbf{4.70} & \underline{4.72} & \underline{4.72} \\
QSAR Aquatic & \textbf{0.79} & 1.18 & 1.18 & \textbf{0.79} & OoM & \underline{0.81} & \underline{0.81} \\
QSAR Fish & \textbf{0.71} & \underline{0.78} & \underline{0.78} & \textbf{0.71} & OoM & \textbf{0.71} & \textbf{0.71} \\
Concrete & \textbf{64.27} & 72.07 & 72.07 & \underline{64.28} & OoM & 64.78 & 64.77 \\
Medical Cost & \textbf{1.88e7} & \underline{1.91e7} & 1.92e7 & \textbf{1.88e7} & OoM & \textbf{1.88e7} & \textbf{1.88e7} \\
Airfoil & \textbf{15.22} & 19.40 & 19.40 & \textbf{15.22} & \textbf{15.22} & \underline{15.52} & \underline{15.52} \\
Pollen & \textbf{4.22} & 4.65 & 4.65 & 5.41 & OoM & \underline{4.25} & \underline{4.25} \\
Abalone & \textbf{4.61} & 4.94 & 4.94 & 4.86 & OoM & \underline{4.66} & 4.68 \\
Computer Activity & \textbf{14.50} & 15.46 & 15.46 & OoM & OoM & \underline{14.78} & 14.79 \\
Seoul Bike & \textbf{1.27e5} & 1.30e5 & 1.30e5 & \textbf{1.27e5} & OoM & \underline{1.28e5} & \underline{1.28e5} \\
CC Power Plant & \textbf{21.22} & 21.80 & 21.80 & 26.24 & OoM & \underline{21.25} & 21.43 \\
Electrical Grid & \textbf{7.01e-4} & 7.41e-4 & 7.41e-4 & OoM & OoM & \underline{7.06e-4} & 7.13e-4 \\
Radius Queries & \textbf{813.60} & 1477.18 & 1477.18 & OoM & OoM & \underline{820.95} & 925.28 \\
H460 Cytometry & \textbf{2.42e4} & 2.44e4 & 2.44e4 & OoM & OoM & \underline{2.43e4} & 2.45e4 \\
Carbon Nanotubes & \textbf{2.60e-4} & \underline{2.61e-4} & \underline{2.61e-4} & \textbf{2.60e-4}$^{*}$ & OoM & \textbf{2.60e-4} & \underline{2.61e-4} \\
Elevators & \textbf{1.85e-5} & \underline{1.97e-5} & \underline{1.97e-5} & \textbf{1.85e-5} & OoM & \textbf{1.85e-5} & 1.98e-5 \\
Bike Sharing & \textbf{9764.61} & 1.41e4 & 1.41e4 & \textbf{9764.61} & OoM & \underline{9790.07} & 1.17e4 \\
Appliances & \textbf{8731.74} & 9132.45 & 9132.45 & OoM & OoM & \underline{8844.66} & 9122.02 \\
California & \textbf{5.19e9} & 5.95e9 & 5.95e9 & OoM & OoM & \underline{5.20e9} & 5.57e9 \\
BNG lowbwt & \textbf{2.15e5} & \underline{2.16e5} & \underline{2.16e5} & OoM & OoM & \textbf{2.15e5} & \textbf{2.15e5} \\
Steel Industry & \textbf{13.69} & 14.73 & 14.73 & OoM & OoM & \underline{13.70} & 13.98 \\
Gas Turbine & \textbf{50.83} & 54.59 & 54.59 & OoM & OoM & \underline{51.01} & 56.52 \\
Online News & \textbf{6.51e7} & 1.25e8 & 1.25e8 & OoM & OoM & \underline{7.97e7} & 1.07e8  \\
Friedman \#1 & \textbf{8.30} & 8.61 & 8.61 & OoM & OoM & \underline{8.32} & 8.53 \\
Protein Tertiary & \textbf{26.12} & 27.85 & 27.85 & NS & OoM & \underline{26.21} & 27.87 \\
Tetouan Power & \textbf{3.70e7} & 3.77e7 & 3.77e7 & OoM & OoM & \underline{3.71e7} & 3.75e7 \\
Diamonds & \textbf{1.04e6} & 1.29e6 & 1.29e6 & 1.27e6 & OoM & \underline{1.05e6} & 1.92e6 \\
Movies & \textbf{0.95} & 0.97 & 0.97 & \textbf{0.95} & OoM & \textbf{0.95} & \underline{0.96} \\
CPSSW8 & \textbf{75.75} & \underline{75.99} & \underline{75.99} & \textbf{75.75} & OoM & \textbf{75.75} & \textbf{75.75} \\
Ohlsson Moped & \textbf{1.46} & 1.48 & 1.48 & \textbf{1.46} & OoM & \textbf{1.46} & \underline{1.47} \\
Micro Gas Turb. & \textbf{7.89e4} & 9.73e4 & 9.73e4 & OoM & OoM & \underline{8.02e4} & 8.82e4 \\
InstEval & 1.76 & 1.76 & 1.76 & 1.76 & 1.76 & 1.76 & 1.76 \\
KDD Cup & \textbf{17.19} & 19.26 & 19.26 & OoM & OoM & \underline{17.96} & 18.76 \\
Municipal Debt & \textbf{1.10e9} & 2.00e9 & 2.00e9 & OoM & OoM & \underline{1.11e9} & 1.44e9 \\
Mortgages & \textbf{364.19} & \underline{364.25} & \underline{364.25} & \textbf{364.19} & \textbf{364.19} & \textbf{364.19} & \textbf{364.19} \\
Real Estate & \textbf{1.06e11} & 4.75e11 & 4.75e11 & OoM & OoM & \textbf{1.06e11} & \underline{4.71e11}  \\
Electric Vehicle & \textbf{119.27} & 291.84 & 291.84 & 407.30$^{*}$ & OoM & \underline{146.25} & 338.59 \\
Warehouse Sales & \textbf{1.93e4} & 2.84e4 & 2.84e4 & OoM & OoM & \underline{2.11e4} & 4.32e4 \\
NYC Flights & \textbf{154.83} & 178.25 & 178.25 & OoM & OoM & \textbf{154.83} & \underline{159.24} \\
NAFLD2 & \textbf{264.35} & 1576.06 & 1576.06 & OoM & OoM & \underline{722.80} & 1562.49 \\
Santiago Taxi & \textbf{8.15e7} & 8.50e7 & 8.50e7 & OoM & OoM & \underline{8.29e7} & 8.44e7 \\
Household Power & \textbf{8.76e-3} & \underline{9.64e-3} & OoM & OoM & OoM & \textbf{8.76e-3} & 0.02  \\
Austrian Traffic & \textbf{4.11e4} & 4.90e4 & OoM & OoM & OoM & \underline{4.76e4} & NS  \\
\bottomrule
\end{tabular}
\end{table*}

\section{Per-Dataset Results of the Regularized Comparison}
\label{supp:regularized}

\begin{table*}[p]
  \centering
  \footnotesize
  \setlength{\tabcolsep}{3pt}
  \renewcommand{\arraystretch}{1.3}
  \caption{Depth-2 per-dataset time and status under the regularized objective, $\lambda = 0.01$, with $n_{\min} = 1$ and $n_{\min} = 5\%$ of the training samples.}
  \label{tab:supp-reg-time-d2}
  \begin{tabular}{l rrrr rrr}
\toprule
 & \multicolumn{4}{c}{$n_{\min} = 1$} & \multicolumn{3}{c}{$n_{\min} = 5\%$} \\
\cmidrule(lr){2-5} \cmidrule(lr){6-8}
Dataset & CEDAR & STreeD all-thr. & OSRT all-thr. & ORT & CEDAR & STreeD all-thr. & ORT \\
\midrule
{Auto MPG} & \underline{0.22} & \textbf{0.05} & 0.40 & 1742.57 & \underline{0.22} & \textbf{0.05} & 353.19 \\
QSAR Aquatic & \textbf{0.20} & \underline{0.26} & 3.00 & 24.34\% & \textbf{0.23} & \underline{0.27} & 20.73\% \\
QSAR Fish & \textbf{0.20} & \underline{0.45} & 7.00 & 3424.30 & \textbf{0.23} & \underline{0.45} & 2922.73 \\
Concrete & \textbf{0.20} & \underline{0.60} & 8.14 & 42.87\% & \textbf{0.24} & \underline{0.48} & 13.97\% \\
Medical Cost & \underline{0.20} & \textbf{0.11} & 1.49 & 264.59 & \underline{0.24} & \textbf{0.14} & 340.84 \\
Airfoil & \underline{0.19} & \textbf{0.02} & 0.43 & 95.81\% & \underline{0.22} & \textbf{0.02} & 2016.95 \\
Pollen & \textbf{0.20} & \underline{73.22} & TO & 98.59\% & \textbf{0.24} & \underline{71.69} & 98.59\% \\
Abalone & \textbf{0.22} & \underline{22.63} & 360.18 & 98.45\% & \textbf{0.24} & \underline{20.79} & 98.44\% \\
Computer Activity & 0.25 & OoM & OoM & 100\% & 0.27 & OoM & 100\% \\
Seoul Bike & \textbf{0.21} & \underline{18.04} & 1830.10 & 99.46\% & \textbf{0.26} & \underline{25.75} & 99.36\% \\
CC Power Plant & \textbf{0.21} & \underline{118.30} & OoM & 98.27\% & \textbf{0.17} & \underline{118.11} & 94.08\% \\
Electrical Grid & 0.22 & OoM & OoM & 100\% & 0.18 & OoM & 100\% \\
Radius Queries & 0.23 & OoM & OoM & 100\% & 0.25 & OoM & 100\% \\
H460 Cytometry & 0.23 & OoM & OoM & 100\% & 0.24 & OoM & 100\% \\
Carbon Nanotubes & 0.22 & OoM & OoM & 100\% & 0.18 & OoM & 100\% \\
Elevators & \textbf{0.23} & \underline{15.62} & 2750.17 & 99.44\% & \textbf{0.27} & \underline{14.30} & 100\% \\
Bike Sharing & \textbf{0.21} & \underline{0.54} & 17.48 & 100\% & \textbf{0.24} & \underline{0.53} & 100\% \\
Appliances & 0.29 & TO & OoM & 100\% & 0.33 & TO & 100\% \\
California & 0.26 & OoM & OoM & 100\% & 0.28 & OoM & 100\% \\
BNG lowbwt & 0.22 & OoM & OoM & 100\% & 0.25 & OoM & 100\% \\
Steel Industry & 0.25 & OoM & OoM & 100\% & 0.22 & OoM & 100\% \\
Gas Turbine & 0.24 & TO & TO & 100\% & 0.31 & TO & 100\% \\
Online News & 0.57 & OoM & TO & 100\% & 0.74 & OoM & 100\% \\
Friedman \#1 & 0.31 & OoM & OoM & 100\% & 0.32 & OoM & 100\% \\
Protein Tertiary & 0.28 & TO & TO & 100\% & 0.31 & TO & 100\% \\
Tetouan Power & 0.30 & OoM & OoM & 100\% & 0.25 & OoM & 100\% \\
Diamonds & \textbf{0.25} & \underline{45.14} & OoM & 100\% & \textbf{0.28} & \underline{51.27} & 100\% \\
Movies & \textbf{0.29} & \underline{233.79} & OoM & 100\% & \textbf{0.30} & \underline{222.89} & 100\% \\
CPSSW8 & \textbf{0.21} & \underline{0.22} & 15.38 & 100\% & \textbf{0.25} & \underline{0.26} & 100\% \\
Ohlsson Moped & \textbf{0.22} & \underline{1.09} & 43.80 & 100\% & \textbf{0.25} & \underline{1.10} & 100\% \\
Micro Gas Turb. & 0.24 & TO & TO & 100\% & 0.26 & TO & 100\% \\
InstEval & \underline{0.23} & \textbf{0.20} & 2.14 & 100\% & \underline{0.26} & \textbf{0.14} & 100\% \\
KDD Cup & 0.48 & TO & OoM & 100\% & 0.58 & TO & 100\% \\
Municipal Debt & 0.29 & OoM & TO & 100\% & 0.60 & OoM & 100\%   \\
Mortgages & \textbf{0.27} & \underline{1.24} & 5.76 & 100\% & \textbf{0.28} & \underline{0.84} & TO \\
Real Estate & 0.39 & OoM & OoM & 100\% & 0.41 & OoM & TO \\
Electric Vehicle & 0.51 & OoM & OoM & 100\% & 0.47 & OoM & 100\% \\
Warehouse Sales & 0.38 & OoM & TO & 100\% & 0.49 & OoM & TO   \\
NYC Flights & 0.79 & OoM & OoM & 100\% & 0.72 & OoM & 100\% \\
NAFLD2 & 0.51 & OoM & TO & 100\% & 1.81 & OoM & 100\%   \\
Santiago Taxi & 0.65 & OoM & OoM & 100\% & 0.59 & OoM & 100\% \\
Household Power & 1.58 & OoM & OoM & TO & 2.17 & OoM & OoM  \\
Austrian Traffic & 5.35 & OoM & OoM & TO & 5.66 & OoM & TO \\
\bottomrule
\end{tabular}
\end{table*}

\begin{table*}[p]
  \centering
  \footnotesize
  \setlength{\tabcolsep}{3pt}
  \renewcommand{\arraystretch}{1.3}
  \caption{Depth-3 per-dataset time and status under the regularized objective, $\lambda = 0.01$, with $n_{\min} = 1$ and $n_{\min} = 5\%$ of the training samples.}
  \label{tab:supp-reg-time-d3}
  \begin{tabular}{l rrrr rrr}
\toprule
 & \multicolumn{4}{c}{$n_{\min} = 1$} & \multicolumn{3}{c}{$n_{\min} = 5\%$} \\
\cmidrule(lr){2-5} \cmidrule(lr){6-8}
Dataset & CEDAR & STreeD all-thr. & OSRT all-thr. & ORT & CEDAR & STreeD all-thr. & ORT \\
\midrule
{Auto MPG} & \textbf{0.41} & \underline{2.45} & 39.51 & 85.35\% & \textbf{0.23} & \underline{1.50} & 85.89\% \\
QSAR Aquatic & \textbf{0.40} & \underline{59.03} & 998.34 & 95.84\% & \textbf{0.43} & \underline{39.75} & 98.24\% \\
QSAR Fish & \textbf{0.42} & \underline{106.89} & TO & OoM & \textbf{0.44} & \underline{62.77} & 94.22\% \\
Concrete & \textbf{0.41} & \underline{123.53} & 1361.46 & 95.20\% & \textbf{0.25} & \underline{85.17} & 95.32\% \\
Medical Cost & \textbf{0.41} & \underline{3.23} & 63.30 & 87.73\% & \textbf{0.44} & \underline{1.54} & 93.12\% \\
Airfoil & \underline{0.40} & \textbf{0.24} & 3.91 & 95.14\% & \underline{0.23} & \textbf{0.17} & 95.05\% \\
Pollen & 0.43 & TO & OoM & 98.49\% & 0.63 & TO & 99.46\% \\
Abalone & \textbf{0.62} & \underline{10801.13} & OoM & 98.42\% & \textbf{0.87} & \underline{6701.40} & 96.82\% \\
Computer Activity & 2.05 & OoM & OoM & 100\% & 875.55 & OoM & 100\% \\
Seoul Bike & \textbf{0.63} & \underline{5510.32} & OoM & 98.98\% & \textbf{0.67} & \underline{4336.56} & 99.26\% \\
CC Power Plant & 0.61 & TO & OoM & 100\% & 0.89 & TO & 93.94\% \\
Electrical Grid & 8.03 & OoM & OoM & 100\% & 21.28 & OoM & 100\% \\
Radius Queries & 1.01 & OoM & OoM & 100\% & 1.64 & OoM & 100\% \\
H460 Cytometry & 56.04 & OoM & OoM & 100\% & 63.51 & OoM & 100\% \\
Carbon Nanotubes & 1.81 & OoM & OoM & 100\% & 2.68 & OoM & 100\% \\
Elevators & \textbf{2.04} & \underline{1971.44} & OoM & 100\% & \textbf{2.07} & \underline{1129.98} & 100\% \\
Bike Sharing & \textbf{0.64} & \underline{4.24} & OoM & 100\% & \textbf{0.48} & \underline{3.57} & 100\% \\
Appliances & 239.97 & OoM & OoM & 100\% & 1001.25 & OoM & 100\% \\
California & 2.84 & OoM & OoM & 100\% & 11.38 & OoM & 100\% \\
BNG lowbwt & 3.24 & OoM & OoM & 100\% & 8.60 & OoM & 100\% \\
Steel Industry & 0.86 & OoM & OoM & 100\% & 1.21 & OoM & 100\% \\
Gas Turbine & 17.71 & TO & OoM & 100\% & 51.33 & TO & 100\% \\
Online News & 473.36 & OoM & OoM & 100\% & 23.91\% & OoM & 100\% \\
Friedman \#1 & 2.90 & OoM & OoM & 100\% & 4.93 & OoM & 100\% \\
Protein Tertiary & 96.75 & TO & OoM & 100\% & 184.71 & OoM & 100\% \\
Tetouan Power & 5.89 & OoM & OoM & 100\% & 10.50 & OoM & 100\% \\
Diamonds & \textbf{2.09} & \underline{882.30} & OoM & 100\% & \textbf{1.92} & \underline{631.98} & 100\% \\
Movies & \textbf{1.99} & \underline{9155.11} & OoM & 100\% & \textbf{2.42} & \underline{4437.92} & 100\% \\
CPSSW8 & \underline{0.44} & \textbf{0.25} & 30.06 & 100\% & \underline{0.50} & \textbf{0.29} & 100\% \\
Ohlsson Moped & \textbf{0.65} & \underline{4.73} & OoM & 100\% & \textbf{0.48} & \underline{2.89} & 100\% \\
Micro Gas Turb. & 1.44 & OoM & OoM & 100\% & 4.31 & OoM & 100\% \\
InstEval & \underline{0.45} & \textbf{0.15} & 2.38 & 100\% & \underline{0.47} & \textbf{0.12} & 100\% \\
KDD Cup & 1452.35 & TO & OoM & 100\% & 6156.17 & TO & 100\% \\
Municipal Debt & 42.19 & OoM & OoM & 100\% & 6372.92 & OoM & 100\% \\
Mortgages & \textbf{0.59} & \underline{2.05} & 14.34 & 100\% & \textbf{0.62} & \underline{2.24} & TO \\
Real Estate & 47.28 & OoM & OoM & 100\% & 2.59\% & OoM & TO \\
Electric Vehicle & 3.23 & OoM & OoM & 100\% & 4.82 & OoM & 100\% \\
Warehouse Sales & 17.79 & OoM & OoM & 100\% & 2900.73 & OoM & TO \\
NYC Flights & 10.52 & OoM & OoM & 100\% & 15.33 & OoM & TO \\
NAFLD2 & 46.10 & OoM & OoM & 100\% & 1209.49 & OoM & 100\% \\
Santiago Taxi & 3.97\% & OoM & OoM & 100\% & 3.94\% & OoM & TO \\
Household Power & 18.16 & OoM & OoM & OoM & 16.33 & OoM & OoM \\
Austrian Traffic & 4646.02 & OoM & OoM & OoM & 3674.59 & OoM & OoM \\
\bottomrule
\end{tabular}
\end{table*}

\begin{table*}[p]
  \centering
  \footnotesize
  \setlength{\tabcolsep}{3pt}
  \renewcommand{\arraystretch}{1.3}
  \caption{Depth-2 per-dataset penalized objective of the returned tree under the regularized objective, $\lambda = 0.01$, with $n_{\min} = 1$ and $n_{\min} = 5\%$ of the training samples.}
  \label{tab:supp-reg-obj-d2}
  \begin{tabular}{l rrrr rrr}
\toprule
 & \multicolumn{4}{c}{$n_{\min} = 1$} & \multicolumn{3}{c}{$n_{\min} = 5\%$} \\
\cmidrule(lr){2-5} \cmidrule(lr){6-8}
Dataset & CEDAR & STreeD all-thr. & OSRT all-thr. & ORT & CEDAR & STreeD all-thr. & ORT \\
\midrule
{Auto MPG} & 0.2761 & 0.2761 & 0.2761 & 0.2761 & 0.2761 & 0.2761 & 0.2761 \\
QSAR Aquatic & \textbf{0.6405} & \textbf{0.6405} & \textbf{0.6405} & \underline{0.6498} & \textbf{0.6405} & \textbf{0.6405} & \underline{0.6498} \\
QSAR Fish & 0.5598 & 0.5598 & 0.5598 & 0.5598 & 0.5598 & 0.5598 & 0.5598 \\
Concrete & \textbf{0.5324} & \textbf{0.5324} & \textbf{0.5324} & \underline{0.5340} & \textbf{0.5324} & \textbf{0.5324} & \underline{0.5352} \\
Medical Cost & 0.1966 & 0.1966 & 0.1966 & 0.1966 & 0.1966 & 0.1966 & 0.1966 \\
Airfoil & \textbf{0.6498} & \textbf{0.6498} & \textbf{0.6498} & \underline{0.6522} & 0.6498 & 0.6498 & 0.6498 \\
Pollen & \textbf{0.6965} & \textbf{0.6965} & NS & \underline{0.7072} & \textbf{0.6965} & \textbf{0.6965} & \underline{0.7072} \\
Abalone & \textbf{0.6432} & \textbf{0.6432} & \textbf{0.6432} & \underline{0.6434} & 0.6434 & 0.6434 & 0.6434 \\
Computer Activity & \textbf{0.1258} & OoM & OoM & \underline{0.1358} & 0.2932 & OoM & 0.2932 \\
Seoul Bike & \textbf{0.5841} & \textbf{0.5841} & \textbf{0.5841} & \underline{0.5858} & \textbf{0.5841} & \textbf{0.5841} & \underline{0.5858} \\
CC Power Plant & 0.1690 & 0.1690 & OoM & 0.1690 & 0.1690 & 0.1690 & 0.1690 \\
Electrical Grid & \textbf{0.8008} & OoM & OoM & \underline{0.8253} & \textbf{0.8008} & OoM & \underline{0.8253} \\
Radius Queries & \textbf{0.2050} & OoM & OoM & \underline{0.2563} & \textbf{0.2050} & OoM & \underline{0.2563} \\
H460 Cytometry & \textbf{1.0000} & OoM & OoM & \underline{1.0251} & \textbf{1.0000} & OoM & \underline{1.0255} \\
Carbon Nanotubes & 0.0760 & OoM & OoM & 0.0760 & 0.0760 & OoM & 0.0760 \\
Elevators & \textbf{0.6470} & \textbf{0.6470} & \textbf{0.6470} & \underline{0.6474} & 0.6564 & 0.6564 & 0.6564 \\
Bike Sharing & \textbf{0.5934} & \textbf{0.5934} & \textbf{0.5934} & \underline{0.6173} & \textbf{0.5934} & \textbf{0.5934} & \underline{0.6192} \\
Appliances & 0.9552 & NS & OoM & 0.9552 & \textbf{0.9557} & NS & \underline{0.9566} \\
California & 0.5804 & OoM & OoM & 0.5804 & 0.5804 & OoM & 0.5804 \\
BNG lowbwt & \textbf{0.4657} & OoM & OoM & \underline{0.4720} & \textbf{0.4657} & OoM & \underline{0.4720} \\
Steel Industry & \textbf{0.0841} & OoM & OoM & \underline{0.0951} & \textbf{0.0841} & OoM & \underline{0.1087} \\
Gas Turbine & \textbf{0.5820} & NS & NS & \underline{0.5850} & \textbf{0.5920} & NS & \underline{0.5965} \\
Online News & \textbf{0.8571} & OoM & NS & \underline{1.0034} & \textbf{0.9995} & OoM & \underline{1.0141} \\
Friedman \#1 & 0.6104 & OoM & OoM & 0.6104 & 0.6104 & OoM & 0.6104 \\
Protein Tertiary & \textbf{0.8571} & NS & NS & \underline{0.8669} & \textbf{0.8571} & NS & \underline{0.8669} \\
Tetouan Power & \textbf{0.8420} & OoM & OoM & \underline{0.8430} & \textbf{0.8420} & OoM & \underline{0.8430} \\
Diamonds & \textbf{0.2010} & \textbf{0.2010} & OoM & \underline{0.2014} & 0.2014 & 0.2014 & 0.2014 \\
Movies & 0.5857 & 0.5857 & OoM & 0.5857 & 0.5857 & 0.5857 & 0.5857 \\
CPSSW8 & 0.8433 & 0.8433 & 0.8433 & 0.8433 & 0.8435 & 0.8435 & 0.8435 \\
Ohlsson Moped & \textbf{0.9227} & \textbf{0.9227} & \textbf{0.9227} & \underline{0.9291} & \textbf{0.9227} & \textbf{0.9227} & \underline{0.9291} \\
Micro Gas Turb. & \textbf{0.2475} & NS & NS & \underline{0.2476} & \textbf{0.2475} & NS & \underline{0.2476} \\
InstEval & \textbf{1.0000} & \textbf{1.0000} & \textbf{1.0000} & \underline{1.0256} & \textbf{1.0000} & \textbf{1.0000} & \underline{1.0256} \\
KDD Cup & \textbf{0.9699} & NS & OoM & \underline{1.0245} & \textbf{1.0000} & NS & \underline{1.0261} \\
Municipal Debt & \textbf{0.4070} & OoM & NS & \underline{0.4446} & \textbf{0.9566} & OoM & \underline{0.9766}   \\
Mortgages & 0.6555 & 0.6555 & 0.6555 & 0.6555 & 0.6555 & 0.6555 & NS \\
Real Estate & \textbf{0.5189} & OoM & OoM & \underline{0.7094} & 0.7847 & OoM & NS \\
Electric Vehicle & \textbf{0.1695} & OoM & OoM & \underline{0.1976} & \textbf{0.1695} & OoM & \underline{0.1976} \\
Warehouse Sales & \textbf{0.6491} & OoM & NS & \underline{0.6660} & 0.9457 & OoM & NS   \\
NYC Flights & \textbf{0.1070} & OoM & OoM & \underline{0.1387} & \textbf{0.1070} & OoM & \underline{0.1397} \\
NAFLD2 & \textbf{0.7209} & OoM & NS & \underline{0.8101} & \textbf{0.7209} & OoM & \underline{0.9034}   \\
Santiago Taxi & \textbf{1.0000} & OoM & OoM & \underline{1.0283} & \textbf{1.0000} & OoM & \underline{1.0299} \\
Household Power & 0.1057 & OoM & OoM & NS & 0.1077 & OoM & OoM  \\
Austrian Traffic & 1.0000 & OoM & OoM & NS & 1.0000 & OoM & NS \\
\bottomrule
\end{tabular}
\end{table*}

\begin{table*}[p]
  \centering
  \footnotesize
  \setlength{\tabcolsep}{3pt}
  \renewcommand{\arraystretch}{1.3}
  \caption{Depth-3 per-dataset penalized objective of the returned tree under the regularized objective, $\lambda = 0.01$, with $n_{\min} = 1$ and $n_{\min} = 5\%$ of the training samples.}
  \label{tab:supp-reg-obj-d3}
  \begin{tabular}{l rrrr rrr}
\toprule
 & \multicolumn{4}{c}{$n_{\min} = 1$} & \multicolumn{3}{c}{$n_{\min} = 5\%$} \\
\cmidrule(lr){2-5} \cmidrule(lr){6-8}
Dataset & CEDAR & STreeD all-thr. & OSRT all-thr. & ORT & CEDAR & STreeD all-thr. & ORT \\
\midrule
{Auto MPG} & \textbf{0.1984} & \textbf{0.1984} & \textbf{0.1984} & \underline{0.2055} & \textbf{0.2086} & \textbf{0.2086} & \underline{0.2200} \\
QSAR Aquatic & \textbf{0.4947} & \textbf{0.4947} & \textbf{0.4947} & \underline{0.6188} & \textbf{0.5172} & \textbf{0.5172} & \underline{0.6640} \\
QSAR Fish & 0.4876 & 0.4876 & 0.4876 & OoM & \textbf{0.5009} & \textbf{0.5009} & \underline{0.5194} \\
Concrete & \textbf{0.3974} & \textbf{0.3974} & \textbf{0.3974} & \underline{0.4196} & \textbf{0.3974} & \textbf{0.3974} & \underline{0.4274} \\
Medical Cost & \textbf{0.1966} & \textbf{0.1966} & \textbf{0.1966} & \underline{0.2066} & \textbf{0.1966} & \textbf{0.1966} & \underline{0.2092} \\
Airfoil & \textbf{0.5380} & \textbf{0.5380} & \textbf{0.5380} & \underline{0.5795} & \textbf{0.5539} & \textbf{0.5539} & \underline{0.6056} \\
Pollen & \textbf{0.6217} & \underline{0.6218} & OoM & 0.6624 & \textbf{0.6221} & \textbf{0.6221} & \underline{0.6649} \\
Abalone & \textbf{0.6022} & \textbf{0.6022} & OoM & \underline{0.6321} & \textbf{0.6088} & \textbf{0.6088} & \underline{0.6295} \\
Computer Activity & \textbf{0.1039} & OoM & OoM & \underline{0.1239} & 0.2739 & OoM & 0.2739 \\
Seoul Bike & \textbf{0.4679} & \textbf{0.4679} & OoM & \underline{0.4828} & \textbf{0.4869} & \textbf{0.4869} & \underline{0.5081} \\
CC Power Plant & \textbf{0.1515} & \textbf{0.1515} & OoM & \underline{0.1606} & \textbf{0.1515} & \textbf{0.1515} & \underline{0.1609} \\
Electrical Grid & \textbf{0.7115} & OoM & OoM & \underline{0.7396} & \textbf{0.7118} & OoM & \underline{0.7467} \\
Radius Queries & \textbf{0.1516} & OoM & OoM & \underline{0.1903} & \textbf{0.1516} & OoM & \underline{0.2048} \\
H460 Cytometry & \textbf{1.0000} & OoM & OoM & \underline{1.0600} & \textbf{1.0000} & OoM & \underline{1.0442} \\
Carbon Nanotubes & \textbf{0.0693} & OoM & OoM & \underline{0.0817} & \textbf{0.0693} & OoM & \underline{0.0817} \\
Elevators & \textbf{0.5849} & \textbf{0.5849} & OoM & \underline{0.5941} & \textbf{0.6216} & \underline{0.6219} & 0.6248 \\
Bike Sharing & \textbf{0.4997} & \textbf{0.4997} & OoM & \underline{0.5748} & \textbf{0.4997} & \textbf{0.4997} & \underline{0.5683} \\
Appliances & \textbf{0.9457} & OoM & OoM & \underline{0.9608} & \textbf{0.9555} & OoM & \underline{0.9624} \\
California & \textbf{0.5487} & OoM & OoM & \underline{0.5722} & \textbf{0.5525} & OoM & \underline{0.5709} \\
BNG lowbwt & \textbf{0.4657} & OoM & OoM & \underline{0.4979} & \textbf{0.4657} & OoM & \underline{0.4798} \\
Steel Industry & \textbf{0.0778} & OoM & OoM & \underline{0.0889} & \textbf{0.0778} & OoM & \underline{0.1055} \\
Gas Turbine & \textbf{0.5147} & NS & OoM & \underline{0.5377} & \textbf{0.5147} & NS & \underline{0.5527} \\
Online News & \textbf{0.6223} & OoM & OoM & \underline{0.9104} & \textbf{0.9995} & OoM & \underline{1.0324} \\
Friedman \#1 & \textbf{0.4740} & OoM & OoM & \underline{0.4787} & \textbf{0.4740} & OoM & \underline{0.4787} \\
Protein Tertiary & \textbf{0.8315} & NS & OoM & \underline{0.8479} & \textbf{0.8315} & OoM & \underline{0.8413} \\
Tetouan Power & \textbf{0.8321} & OoM & OoM & \underline{0.8495} & \textbf{0.8321} & OoM & \underline{0.8540} \\
Diamonds & \textbf{0.1684} & \textbf{0.1684} & OoM & \underline{0.1799} & \textbf{0.1709} & \textbf{0.1709} & \underline{0.1823} \\
Movies & \textbf{0.5207} & \textbf{0.5207} & OoM & \underline{0.5331} & \textbf{0.5339} & \textbf{0.5339} & \underline{0.5407} \\
CPSSW8 & \textbf{0.8274} & \textbf{0.8274} & \textbf{0.8274} & \underline{0.8423} & \textbf{0.8274} & \textbf{0.8274} & \underline{0.8349} \\
Ohlsson Moped & \textbf{0.9088} & \textbf{0.9088} & OoM & \underline{0.9397} & \textbf{0.9088} & \textbf{0.9088} & \underline{0.9346} \\
Micro Gas Turb. & \textbf{0.2459} & OoM & OoM & \underline{0.2674} & \textbf{0.2473} & OoM & \underline{0.2729} \\
InstEval & \textbf{1.0000} & \textbf{1.0000} & \textbf{1.0000} & \underline{1.0616} & \textbf{1.0000} & \textbf{1.0000} & \underline{1.0528} \\
KDD Cup & \textbf{0.9692} & NS & OoM & \underline{1.0578} & \textbf{1.0000} & NS & \underline{1.0456} \\
Municipal Debt & \textbf{0.3476} & OoM & OoM & \underline{0.4283} & \textbf{0.9566} & OoM & \underline{1.0051} \\
Mortgages & \textbf{0.6555} & \textbf{0.6555} & \textbf{0.6555} & \underline{0.6895} & 0.6555 & 0.6555 & NS \\
Real Estate & \textbf{0.2837} & OoM & OoM & \underline{0.7119} & 0.7847 & OoM & NS \\
Electric Vehicle & \textbf{0.1085} & OoM & OoM & \underline{0.1586} & \textbf{0.1233} & OoM & \underline{0.1616} \\
Warehouse Sales & \textbf{0.5117} & OoM & OoM & \underline{0.5901} & 0.9457 & OoM & NS \\
NYC Flights & \textbf{0.0874} & OoM & OoM & \underline{0.1090} & 0.0981 & OoM & NS \\
NAFLD2 & \textbf{0.4150} & OoM & OoM & \underline{0.6548} & \textbf{0.7209} & OoM & \underline{0.7307} \\
Santiago Taxi & \textbf{1.0000} & OoM & OoM & \underline{1.0581} & 1.0000 & OoM & NS \\
Household Power & 0.0893 & OoM & OoM & OoM & 0.1051 & OoM & OoM \\
Austrian Traffic & 0.9918 & OoM & OoM & OoM & 1.0000 & OoM & OoM \\
\bottomrule
\end{tabular}
\end{table*}

Tables~\ref{tab:supp-reg-time-d2}--\ref{tab:supp-reg-obj-d3} give the
per-dataset detail behind Table~\ref{tab:regularized} of the main text, with $\lambda = 0.01$
and $n_{\min}$ of 1 or 5\% of the training samples. The time tables follow
the format of Section~\ref{supp:optimality}. When a run stops at the time
limit, CEDAR and ORT show their proven gap when they return a tree, and TO otherwise, and STreeD and OSRT show TO. The objective tables follow the legend of the train-MSE tables of Section~\ref{supp:optimality}. The
objective tables report the penalized objective of the returned tree, which
equals 1 for the tree without splits. OSRT has no minimum leaf size and
appears only with $n_{\min} = 1$. In each row and setting the best value is
set in bold and the second best underlined.

\section{Effect of the Regularization Parameters}
\label{supp:sweep}

\begin{figure}[t]
\centering
\includegraphics[width=\columnwidth]{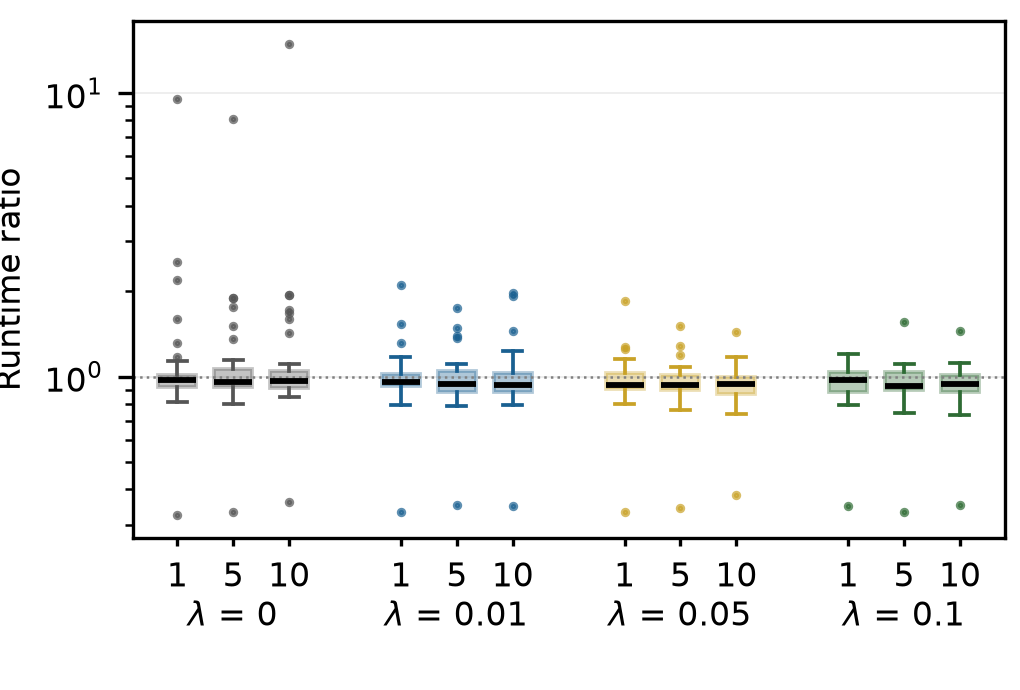}
\caption{Depth-2 runtime of every regularized configuration relative
to the unregularized run, over the 43 datasets. Boxes span the
quartiles with the median marked, whiskers extend to 1.5 times the
interquartile range, and dots are the datasets beyond them.}
\label{fig:supp-sweep-d2}
\end{figure}

\begin{figure}[t]
\centering
\includegraphics[width=\columnwidth]{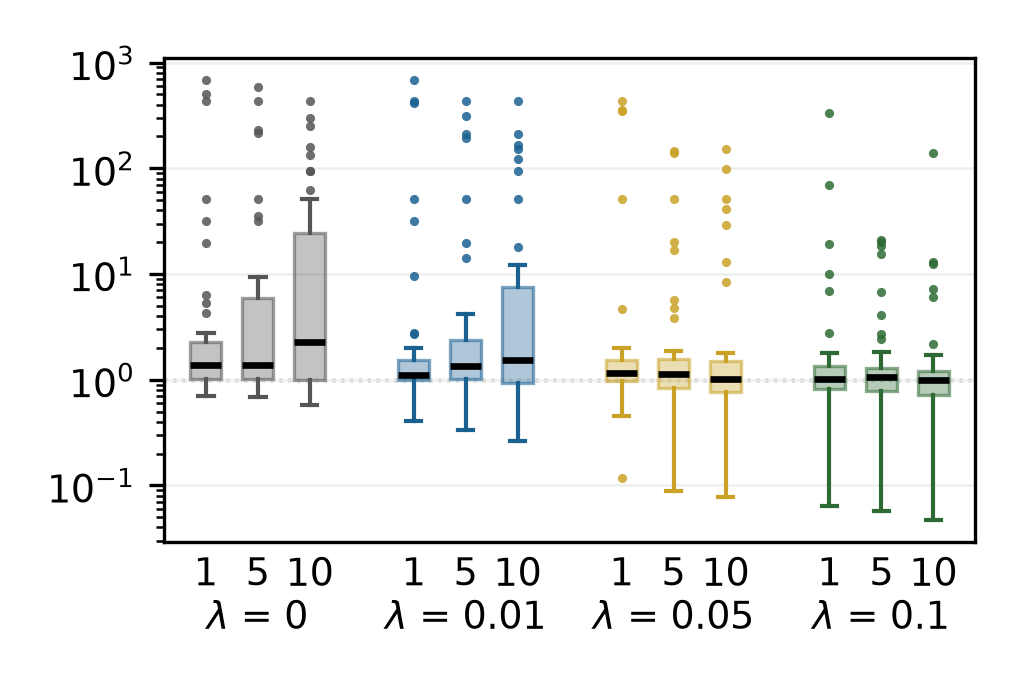}
\caption{Depth-3 runtime of every regularized configuration relative
to the unregularized run, over the 43 datasets. Boxes span the
quartiles with the median marked, whiskers extend to 1.5 times the
interquartile range, and dots are the datasets beyond them.}
\label{fig:supp-sweep-d3}
\end{figure}

The main experiments fix the setting every solver supports: $\lambda = 0$ and $n_{\min} = 1$. This section reports the effect of
the two parameters on CEDAR over a full sweep at depths 2 and 3,
with $\lambda \in \{0, 0.01, 0.05, 0.1\}$ and $n_{\min}$ set to
1\%, 5\%, and 10\% of the training samples, on the 43 datasets and
under the budgets of the main experiments.
Table~\ref{tab:supp-sweep-lam} reports datasets solved and median
runtimes for every configuration,
Table~\ref{tab:supp-sweep-msl} compares the leaf-size constraint
against CART, and Figures~\ref{fig:supp-sweep-d2} and~\ref{fig:supp-sweep-d3} show the per-dataset runtime distributions.

For this experiment, the minimum value that $n_{\min}$ takes is $1\%$ of the data. At depth 2 the complexity penalty leaves the runtime unchanged. At depth 3 it
helps at every level: at $n_{\min} = 1\%$, the median runtime relative to the unregularized run
falls from 1.38 at $\lambda = 0$ to 1.11 and
1.17 at the two smaller penalties and to 1.02 at the largest, and
the solved count climbs from 37 to 38, 41, and all 43. The
penalty enters every bound of Section~\ref{sec:lbs} of the main
text through $\alpha = \lambda \hat{L}$, so a larger penalty prunes
more of every axis. It also changes the objective, so the error of
its trees is not comparable against CART and is not the object of this analysis.

On the other side, with $\lambda = 0$
the objective coincides with the training error CART minimizes, and
Table~\ref{tab:supp-sweep-msl} compares the constrained optimum
against CART fitted with the same leaf-size floor. Each vs-CART cell reads win/tie/loss from the
perspective of CEDAR, with the largest of the three counts set in
bold: for example, the depth-2 train entry at $n_{\min} = 10\%$,
25/18/0, records that the tree of CEDAR ends with lower train error
than the tree of CART on 25 of the 43 datasets, matches it within
0.1\% on 18, and ends above it on none. The tree of
CEDAR never ends above the tree of CART on train error. On test error, the tree of CEDAR ends below the tree of CART
more often than above it in every configuration. At
$n_{\min} = 1\%$, it ends below by a median of about 3\% of the test
error of CART at depth 2 and 4\% at depth 3, and above by a median of
about 1\% at both depths. The datasets where it ends above are mostly
small ($n < 10^4$).

The constraint itself,
however, slows the depth-3 search. Raising $n_{\min}$ to 10\% of
the samples doubles the median runtime and leaves four datasets
unsolved within the budget. The slowdown has a mechanical origin.
Every pruning bound of the solver evaluates the relaxed problem
with $n_{\min} = 1$, since the constrained subtree costs are not
monotone under sample inclusion (Section~\ref{sec:bnb} of the main
text). In the implementation this holds unconditionally:
when $n_{\min} > 1$ the kernels compute, in the same sweep, each
side's optimum under the $n_{\min} = 1$ relaxation and the bounds
read those relaxed values in place of the constrained half costs,
while the free-leaf grouping of the ambiguous responses never
imposes a leaf size. Raising
$n_{\min}$ therefore tightens no bound while the
constrained optimum rises, and the widened gap between the incumbent and the bounds weakens the pruning everywhere.

Figures~\ref{fig:supp-sweep-d2} and~\ref{fig:supp-sweep-d3} put the two parameters together. At depth 2 every box sits on the
unregularized baseline. At depth 3 the $\lambda = 0$ boxes climb
and widen as $n_{\min}$ grows, with an upper quartile beyond twenty
times the baseline at $n_{\min} = 10\%$, and the penalty pulls the
distributions back, until at $\lambda = 0.1$ every box matches the
unregularized search at every $n_{\min}$.

\begin{table}[t]
  \centering
  \footnotesize
  \setlength{\tabcolsep}{2pt}
  \caption{The split penalty as a runtime lever: datasets solved
  (of 43) and median runtime relative to the unregularized run, per
  $\lambda$ and $n_{\min}$.}
  \label{tab:supp-sweep-lam}
  \begin{tabular}{l l rrr rrr}
\toprule
 & & \multicolumn{3}{c}{solved} & \multicolumn{3}{c}{median time} \\
\cmidrule(lr){3-5} \cmidrule(lr){6-8}
 & $\lambda$ & 1\% & 5\% & 10\% & 1\% & 5\% & 10\% \\
\midrule
Depth 2 & 0 & 43 & 43 & 43 & 0.97x & 0.96x & 0.96x \\
 & 0.01 & 43 & 43 & 43 & 0.96x & 0.95x & 0.93x \\
 & 0.05 & 43 & 43 & 43 & 0.93x & 0.93x & 0.94x \\
 & 0.1 & 43 & 43 & 43 & 0.97x & 0.93x & 0.94x \\
\midrule
Depth 3 & 0 & 37 & 38 & 39 & 1.38x & 1.39x & 2.26x \\
 & 0.01 & 38 & 40 & 40 & 1.11x & 1.35x & 1.55x \\
 & 0.05 & 41 & 42 & 42 & 1.17x & 1.12x & 1.01x \\
 & 0.1 & 43 & 43 & 43 & 1.02x & 1.06x & 1.00x \\
\bottomrule
\end{tabular}
\end{table}

\begin{table}[t]
  \centering
  \footnotesize
  \setlength{\tabcolsep}{2pt}
  \caption{The leaf-size constraint at $\lambda = 0$, per depth:
  datasets solved (of 43), median runtime relative to the
  unregularized run ($n_{\min} = 1$), and win/tie/loss counts of
  CEDAR against CART fitted with the same $n_{\min}$, with ties
  below 0.1\%.}
  \label{tab:supp-sweep-msl}
  \begin{tabular}{l l r r rr}
\toprule
 & & & & \multicolumn{2}{c}{vs CART (W/T/L)} \\
\cmidrule(lr){5-6}
 & $n_{\min}$ & solved & time & train & test \\
\midrule
Depth 2 & 1\% & 43 & 0.97x & \textbf{23}/20/0 & \textbf{21}/14/8 \\
 & 5\% & 43 & 0.96x & \textbf{22}/21/0 & \textbf{21}/17/5 \\
 & 10\% & 43 & 0.96x & \textbf{25}/18/0 & \textbf{23}/15/5 \\
\midrule
Depth 3 & 1\% & 37 & 1.38x & \textbf{38}/5/0 & \textbf{30}/4/9 \\
 & 5\% & 38 & 1.39x & \textbf{35}/8/0 & \textbf{28}/7/8 \\
 & 10\% & 39 & 2.26x & \textbf{39}/4/0 & \textbf{34}/6/3 \\
\bottomrule
\end{tabular}
\end{table}

\section{Excess Error of the Returned Trees}
\label{supp:excess}

\begin{table}[!t]
  \centering
  \footnotesize
  \setlength{\tabcolsep}{2pt}
  \caption{Excess train error of the returned trees over the tree of
  CEDAR, on the datasets CEDAR solves.}
  \label{tab:supp-excess}
  \begin{tabular}{l l@{\;}l r r rrr}
\toprule
 & \multicolumn{2}{l}{Method} & no tree & $\le$0.1\% & median & Q3 & max \\
\midrule
Depth 2 & CART &  & 0 & 15 & 0.40 & 5.50 & 41.07 \\
 & STreeD & guess. & 0 & 39 & 0.00 & 0.00 & 4.19 \\
 & STreeD & all-thr. & 21 & 22 & 0.00 & 0.00 & 0.00 \\
 & OSRT & guess. & 2 & 35 & 0.00 & 0.01 & 11.43 \\
 & OSRT & all-thr. & 30 & 13 & 0.00 & 0.00 & 0.00   \\
\midrule
Depth 3 & CART &  & 0 & 3 & 4.92 & 14.76 & 200 \\
 & STreeD & guess. & 0 & 25 & 0.04 & 0.39 & 65.44 \\
 & STreeD & all-thr. & 24 & 19 & 0.00 & 0.00 & 0.00 \\
 & OSRT & guess. & 1 & 17 & 0.20 & 1.85 & 191 \\
 & OSRT & all-thr. & 35 & 7 & 0.00 & 0.00 & 0.40 \\
\midrule
Depth 4 & CART &  & 0 & 1 & 8.88 & 25.00 & 496 \\
 & STreeD & guess. & 0 & 11 & 0.33 & 0.91 & 173 \\
 & STreeD & all-thr. & 16 & 14 & 0.00 & 1.64 & 241 \\
 & OSRT & guess. & 0 & 4 & 1.97 & 12.27 & 491 \\
 & OSRT & all-thr. & 32 & 4 & 0.00 & 0.00 & 0.02 \\
\bottomrule
\end{tabular}
\end{table}

\begin{table}[!t]
  \centering
  \footnotesize
  \setlength{\tabcolsep}{4pt}
  \caption{Threshold-guessing configuration selected per dataset,
  solver, and depth, written as ensemble: number of estimators/maximum depth. The
  configuration with the lowest train MSE among the nine of the
  main text, ties broken by runtime. TO marks a time limit reached and NS an execution error or no result written.}
  \label{tab:supp-guessconfig}
  \begin{tabular}{l rrr rrr}
\toprule
 & \multicolumn{3}{c}{STreeD guess.} & \multicolumn{3}{c}{OSRT guess.} \\
\cmidrule(lr){2-4} \cmidrule(lr){5-7}
Dataset & D2 & D3 & D4 & D2 & D3 & D4 \\
\midrule
Auto MPG & 20/3 & 10/3 & 50/3 & 20/3 & 10/3 & 50/3 \\
QSAR Aquatic & 20/2 & 50/3 & 50/3 & 20/2 & 50/3 & 50/3 \\
QSAR Fish & 20/2 & 10/2 & 50/3 & 20/2 & 20/2 & 50/3 \\
Concrete & 10/2 & 10/3 & 50/2 & 10/2 & 10/2 & 50/2 \\
Medical Cost & 10/2 & 10/3 & 50/3 & 10/2 & 10/3 & 50/3 \\
Airfoil & 10/2 & 50/3 & 50/3 & 10/2 & 50/3 & 50/3 \\
Pollen & 50/1 & 20/3 & 50/2 & 50/1 & 20/3 & 50/2 \\
Abalone & 20/1 & 20/3 & 50/3 & 20/1 & 20/3 & 50/2 \\
Computer Activity & 20/2 & 50/3 & 50/2 & 20/2 & 50/2 & 50/2 \\
Seoul Bike & 10/2 & 50/2 & 20/3 & 10/2 & 50/2 & 20/3 \\
CC Power Plant & 10/2 & 20/3 & 50/3 & 10/2 & 20/3 & 20/2 \\
Electrical Grid & 10/3 & 50/3 & 50/2 & 10/3 & 20/2 & 10/2 \\
Radius Queries & 10/3 & 20/3 & 50/3 & 10/3 & 10/3 & 10/3 \\
H460 Cytometry & 10/3 & 50/3 & 50/3 & 10/3 & 10/3 & 20/2 \\
Carbon Nanotubes & 10/2 & 10/3 & 50/3 & 10/3 & 10/3 & 20/3 \\
Elevators & 10/2 & 20/3 & 50/3 & 10/2 & 20/2 & 20/2 \\
Bike Sharing & 20/3 & 50/2 & 50/2 & 20/3 & 50/2 & 10/3 \\
Appliances & 10/2 & 50/3 & 50/3 & 10/2 & 10/3 & 20/2 \\
California & 10/2 & 50/3 & 50/3 & 10/2 & 20/2 & 50/1 \\
BNG lowbwt & 10/2 & 20/2 & 50/3 & 10/2 & 20/2 & 20/2 \\
Steel Industry & 10/1 & 20/3 & 50/3 & 10/1 & 10/3 & 20/3 \\
Gas Turbine & 50/2 & 50/3 & 50/3 & 50/2 & 10/2 & 10/2 \\
Online News & 20/3 & 20/3 & 50/3 & 20/3 & 10/3 & 20/2 \\
Friedman \#1 & 10/2 & 20/3 & 50/3 & 10/2 & 10/2 & 20/1 \\
Protein Tertiary & 20/1 & 50/3 & 50/3 & 20/1 & 10/2 & 50/1 \\
Tetouan Power & 10/2 & 50/3 & 50/3 & 10/2 & 10/3 & 10/2 \\
Diamonds & 20/3 & 50/3 & 50/3 & 20/3 & 10/3 & 10/2 \\
Movies & 10/2 & 20/3 & 10/3 & 10/2 & 20/2 & 10/2 \\
CPSSW8 & 10/2 & 10/3 & 20/2 & 10/2 & 10/3 & 10/3 \\
Ohlsson Moped & 20/3 & 10/2 & 10/3 & 10/1 & 20/1 & 20/2 \\
Micro Gas Turb. & 20/1 & 50/2 & 50/3 & 20/1 & 50/2 & 20/3 \\
InstEval & 10/2 & 20/3 & 50/3 & 10/2 & 20/3 & 50/1 \\
KDD Cup & 10/3 & 50/3 & 50/3 & 10/3 & 50/2 & 10/3 \\
Municipal Debt & 50/3 & 50/3 & 50/3 & 10/2 & 20/3 & 10/3 \\
Mortgages & 10/1 & 10/3 & 50/3 & 10/1 & 10/3 & 50/3 \\
Real Estate & 50/3 & 50/3 & 50/3 & 50/3 & 10/3 & 50/1 \\
Electric Vehicle & 10/3 & 20/3 & 20/3 & 10/3 & 50/2 & 50/1 \\
Warehouse Sales & 50/3 & 50/3 & 50/3 & 50/2 & 20/1 & 10/1 \\
NYC Flights & 20/1 & 20/2 & 50/2 & 20/1 & 20/2 & 50/1 \\
NAFLD2 & 10/2 & 10/3 & 50/3 & 10/2 & 10/3 & 10/3 \\
Santiago Taxi & 50/3 & 20/3 & 50/3 & 20/3 & 10/3 & 10/3 \\
Household Power & 20/3 & 20/3 & 50/3 & TO & 10/1 & 20/1 \\
Austrian Traffic & 10/2 & 50/3 & 50/3 & TO & NS & NS \\
\bottomrule
\end{tabular}
\end{table}

Table~\ref{tab:supp-excess} summarizes, for each depth, the excess
train error of every returned tree over the tree of CEDAR. It reports the relative increase of the train MSE over the tree of CEDAR. The count columns give the datasets where the method returns
no tree and the returned trees within the 0.1\% tie tolerance. The
distribution columns give the
median, the upper quartile, and the maximum excess in percent over
the returned trees; quartiles use linear
interpolation between order statistics. Every
entry is computed from the full-precision results underlying
Tables~\ref{tab:supp-mse-d2}, \ref{tab:supp-mse-d3}, and
\ref{tab:supp-mse-d4}, whose displayed values are rounded. The quartile and worst-case statistics quoted
in the main text read off the depth-4 rows. The threshold-guessing binarization rows follow the selection
rule of the main text and report, for each dataset, the
configuration with the lowest train error;
Table~\ref{tab:supp-guessconfig} lists, per dataset, solver, and
depth, the selected configuration, written as the number of estimators and the maximum depth of the ensemble.

\section{Test Error of the Returned Trees}
\label{supp:test}

Even without regularization, the tree of CEDAR ends below the
tree of CART on test error on most datasets at every depth.
Tables~\ref{tab:supp-mse-test-a}--\ref{tab:supp-r2-test-b}
report the test MSE and the test $R^2$ of every tree, with CEDAR, CART,
and the threshold-guessing methods in
Tables~\ref{tab:supp-mse-test-a} and~\ref{tab:supp-r2-test-a} and the
other methods in Tables~\ref{tab:supp-mse-test-b}
and~\ref{tab:supp-r2-test-b}, where a method without a tree shows OoM or NS and an asterisk marks a run that used more than 128\,GB, as in the tables of Section~\ref{supp:optimality}, and -- marks Quant-BnB at depth 4, which it does not support. Where the tree of CEDAR
ends above, the cause lies in the objective rather than in the
search. With $\lambda = 0$ and $n_{\min} = 1$, an exact method fits
the training split as closely as the depth allows, and on a few
datasets, most clearly Online News and Municipal Debt, that fit does
not carry over to the test split. The regularization parameters of
the objective target exactly this case, and Section~\ref{supp:sweep}
shows that a leaf-size constraint keeps the margins above CART small
at depths 2 and 3.

\begin{table*}[p]
  \centering
  \footnotesize
  \setlength{\tabcolsep}{3pt}
  \renewcommand{\arraystretch}{1.3}
  \caption{Per-dataset test MSE of the returned tree at depths 2, 3, and 4, with STreeD and OSRT using threshold guessing. Bold and underline mark the best and second-best tree of each dataset and depth over this table and Table~\ref{tab:supp-mse-test-b}.}
  \label{tab:supp-mse-test-a}
  \begin{tabular}{l rrrr rrrr rrrr}
\toprule
 & \multicolumn{4}{c}{Depth 2} & \multicolumn{4}{c}{Depth 3} & \multicolumn{4}{c}{Depth 4} \\
\cmidrule(lr){2-5}\cmidrule(lr){6-9}\cmidrule(lr){10-13}
Dataset & CEDAR & CART & STreeD & OSRT & CEDAR & CART & STreeD & OSRT & CEDAR & CART & STreeD & OSRT \\
\midrule
Auto MPG & \textbf{19.37} & 19.77 & \textbf{19.37} & \textbf{19.37} & \textbf{13.30} & \underline{14.12} & 14.98 & 14.98 & \underline{14.87} & \textbf{12.08} & 15.68 & 15.68 \\
QSAR Aquatic & 2.06 & 2.06 & 2.06 & 2.06 & 1.86 & \textbf{1.83} & \underline{1.84} & \underline{1.84} & \underline{1.79} & 1.91 & \textbf{1.65} & \textbf{1.65} \\
QSAR Fish & \textbf{1.21} & \underline{1.33} & \textbf{1.21} & \textbf{1.21} & \textbf{1.10} & \underline{1.21} & \textbf{1.10} & \textbf{1.10} & 1.36 & \underline{1.11} & \textbf{1.04} & 1.14 \\
Concrete & \underline{150.77} & \textbf{145.38} & \underline{150.77} & \underline{150.77} & \textbf{98.70} & \underline{110.46} & \textbf{98.70} & \textbf{98.70} & \underline{81.13} & 89.67 & 81.75 & 81.79 \\
Medical Cost & \textbf{2.40e7} & \underline{2.41e7} & \underline{2.41e7} & \underline{2.41e7} & 2.16e7 & \underline{2.14e7} & 2.16e7 & 2.16e7 & 2.20e7 & 2.13e7 & \textbf{2.05e7} & \underline{2.11e7} \\
Airfoil & 27.59 & \underline{26.52} & 27.59 & \textbf{26.15} & 24.89 & \underline{24.15} & \textbf{23.64} & \textbf{23.64} & \underline{18.96} & 22.22 & \textbf{17.45} & \textbf{17.45} \\
Pollen & 6.77 & \textbf{6.63} & \underline{6.76} & \underline{6.76} & 5.99 & \underline{5.97} & 6.01 & 6.01 & \underline{4.95} & 5.35 & \textbf{4.93} & \textbf{4.93} \\
Abalone & 7.25 & \textbf{7.19} & \underline{7.22} & \underline{7.22} & \underline{6.36} & 6.76 & \underline{6.36} & \underline{6.36} & \underline{5.88} & 6.15 & 5.93 & \textbf{5.75} \\
Computer Activity & \textbf{36.92} & \underline{36.97} & \textbf{36.92} & \textbf{36.92} & \underline{22.60} & 22.76 & \textbf{22.58} & 24.84 & 16.84 & 16.86 & \underline{15.66} & \textbf{15.53} \\
Seoul Bike & \textbf{2.45e5} & \underline{2.46e5} & \underline{2.46e5} & \underline{2.46e5} & \textbf{1.78e5} & 1.84e5 & \underline{1.81e5} & \underline{1.81e5} & \textbf{1.32e5} & 1.35e5 & \textbf{1.32e5} & \textbf{1.32e5} \\
CC Power Plant & \textbf{38.39} & \underline{38.72} & \textbf{38.39} & \textbf{38.39} & 24.57 & 25.47 & \underline{24.54} & \underline{24.54} & \underline{20.32} & 20.35 & 20.33 & \textbf{20.14} \\
Electrical Grid & \textbf{1.08e-3} & \underline{1.11e-3} & \textbf{1.08e-3} & \textbf{1.08e-3} & 9.14e-4 & 9.38e-4 & 9.14e-4 & \textbf{9.10e-4} & \textbf{7.72e-4} & 8.10e-4 & \underline{7.74e-4} & 7.81e-4 \\
Radius Queries & \textbf{2818.38} & 3932.35 & \underline{2823.60} & \underline{2823.60} & 1501.57 & 1964.53 & 1502.03 & \textbf{1476.36} & \textbf{915.00} & 1439.22 & \underline{943.77} & 1037.65 \\
H460 Cytometry & \underline{2.59e4} & \textbf{2.58e4} & \underline{2.59e4} & \underline{2.59e4} & \underline{2.60e4} & \underline{2.60e4} & \textbf{2.59e4} & 2.61e4 & 2.66e4 & \underline{2.63e4} & \underline{2.63e4} & \textbf{2.60e4} \\
Carbon Nanotubes & \underline{3.82e-3} & \textbf{3.81e-3} & \textbf{3.81e-3} & \textbf{3.81e-3} & \underline{9.77e-4} & \textbf{9.70e-4} & \textbf{9.70e-4} & \textbf{9.70e-4} & 2.65e-4 & \textbf{2.61e-4} & 2.64e-4 & \underline{2.62e-4} \\
Elevators & \textbf{2.76e-5} & \underline{2.83e-5} & \textbf{2.76e-5} & \textbf{2.76e-5} & \textbf{2.32e-5} & 2.43e-5 & \textbf{2.32e-5} & \underline{2.33e-5} & \textbf{2.00e-5} & 2.08e-5 & \textbf{2.00e-5} & \underline{2.07e-5} \\
Bike Sharing & \textbf{1.85e4} & \underline{1.93e4} & \textbf{1.85e4} & \textbf{1.85e4} & \textbf{1.43e4} & \underline{1.66e4} & \textbf{1.43e4} & \textbf{1.43e4} & \textbf{9643.29} & 1.42e4 & \underline{9649.20} & 1.16e4 \\
Appliances & 9403.32 & 9403.32 & 9403.32 & 9403.32 & \textbf{9009.65} & 9211.65 & \underline{9028.33} & 9110.72 & \underline{8773.79} & 8969.92 & \textbf{8748.07} & 8911.73 \\
California & \textbf{7.38e9} & \underline{7.39e9} & \underline{7.39e9} & \underline{7.39e9} & 6.42e9 & 6.73e9 & \textbf{6.36e9} & \underline{6.38e9} & \textbf{5.21e9} & 5.94e9 & \underline{5.23e9} & 5.64e9 \\
BNG lowbwt & 2.31e5 & 2.31e5 & 2.31e5 & 2.31e5 & \textbf{2.23e5} & \underline{2.24e5} & \textbf{2.23e5} & \textbf{2.23e5} & 2.15e5 & 2.15e5 & 2.15e5 & 2.15e5 \\
Steel Industry & \textbf{54.46} & \underline{66.13} & \textbf{54.46} & \textbf{54.46} & \textbf{17.54} & \underline{21.47} & \textbf{17.54} & \textbf{17.54} & 14.14 & 14.76 & \underline{14.09} & \textbf{13.81} \\
Gas Turbine & \underline{77.55} & 77.80 & \textbf{77.54} & \textbf{77.54} & \underline{62.18} & 66.67 & 62.42 & 65.19 & \textbf{53.10} & 58.19 & \underline{53.11} & 59.00 \\
Online News & \underline{6.03e7} & 6.59e7 & \textbf{6.01e7} & \textbf{6.01e7} & 2.07e8 & 7.65e7 & \textbf{5.99e7} & 1.37e8 & 1.36e8 & \textbf{5.96e7} & 9.94e7 & \underline{6.10e7} \\
Friedman \#1 & 14.49 & 14.49 & 14.49 & 14.49 & \textbf{10.35} & 10.42 & \underline{10.36} & \underline{10.36} & \underline{8.58} & 8.81 & \textbf{8.53} & 8.72 \\
Protein Tertiary & \textbf{31.36} & \underline{31.56} & \underline{31.56} & \underline{31.56} & \textbf{29.35} & 29.62 & \underline{29.36} & 29.49 & \textbf{26.62} & 28.36 & \underline{26.80} & 28.58 \\
Tetouan Power & \textbf{4.15e7} & \underline{4.17e7} & \textbf{4.15e7} & \textbf{4.15e7} & \textbf{3.95e7} & 3.99e7 & \underline{3.96e7} & \underline{3.96e7} & \underline{3.77e7} & 3.81e7 & \textbf{3.76e7} & 3.83e7 \\
Diamonds & \underline{2.85e6} & \textbf{2.81e6} & \underline{2.85e6} & \underline{2.85e6} & \textbf{1.76e6} & 1.89e6 & \underline{1.78e6} & 1.82e6 & \underline{1.16e6} & 1.43e6 & \textbf{1.15e6} & 2.07e6 \\
Movies & 1.36 & 1.36 & 1.36 & 1.36 & \textbf{1.10} & \underline{1.11} & \textbf{1.10} & \textbf{1.10} & \textbf{0.93} & \underline{0.95} & \textbf{0.93} & \underline{0.95} \\
CPSSW8 & 84.09 & 84.09 & 84.09 & 84.09 & \underline{80.28} & \textbf{80.22} & \underline{80.28} & \underline{80.28} & \textbf{77.03} & \underline{77.17} & \textbf{77.03} & \textbf{77.03} \\
Ohlsson Moped & 1.43 & 1.43 & 1.43 & 1.43 & \textbf{1.37} & \underline{1.39} & \textbf{1.37} & \textbf{1.37} & \textbf{1.32} & \underline{1.34} & \textbf{1.32} & \textbf{1.32} \\
Micro Gas Turb. & 1.21e5 & 1.21e5 & 1.21e5 & 1.21e5 & \textbf{1.02e5} & \underline{1.11e5} & \textbf{1.02e5} & \textbf{1.02e5} & \textbf{7.97e4} & 9.79e4 & \underline{8.09e4} & 8.87e4 \\
InstEval & \textbf{1.75} & \underline{1.76} & \textbf{1.75} & \textbf{1.75} & 1.75 & 1.75 & 1.75 & 1.75 & \textbf{1.74} & \textbf{1.74} & \textbf{1.74} & \underline{1.75} \\
KDD Cup & \underline{18.40} & \underline{18.40} & \textbf{18.39} & \textbf{18.39} & \textbf{18.40} & \underline{18.43} & 18.59 & 18.49 & 25.53 & 19.83 & 22.00 & \textbf{18.42} \\
Municipal Debt & \underline{1.50e9} & 1.56e9 & \underline{1.50e9} & \textbf{1.46e9} & 6.53e9 & \underline{1.45e9} & 2.43e9 & \textbf{1.20e9} & 2.24e9 & \underline{1.30e9} & 2.20e9 & \textbf{1.22e9} \\
Mortgages & 372.23 & 372.23 & 372.23 & 372.23 & 368.56 & 368.56 & 368.56 & 368.56 & \textbf{368.33} & \underline{368.34} & \textbf{368.33} & \textbf{368.33} \\
Real Estate & \textbf{1.59e12} & \underline{1.69e12} & \textbf{1.59e12} & \textbf{1.59e12} & \textbf{1.48e12} & \underline{1.66e12} & \textbf{1.48e12} & \underline{1.66e12} & \textbf{1.44e12} & 1.64e12 & \underline{1.57e12} & 1.64e12 \\
Electric Vehicle & \textbf{932.05} & \underline{1067.75} & \textbf{932.05} & \textbf{932.05} & \textbf{401.00} & \underline{568.14} & \textbf{401.00} & \textbf{401.00} & \textbf{124.61} & 289.22 & \underline{144.40} & 333.33 \\
Warehouse Sales & \textbf{3.88e4} & 4.18e4 & \textbf{3.88e4} & \underline{3.91e4} & \textbf{2.82e4} & 3.44e4 & \underline{3.02e4} & 3.45e4 & \textbf{2.17e4} & 3.14e4 & \underline{2.40e4} & 4.43e4 \\
NYC Flights & \textbf{676.06} & \underline{954.24} & \textbf{676.06} & \textbf{676.06} & \textbf{217.65} & \underline{341.36} & \textbf{217.65} & \textbf{217.65} & \textbf{155.52} & 178.80 & \textbf{155.52} & \underline{159.97} \\
NAFLD2 & \textbf{586.83} & \underline{830.65} & \textbf{586.83} & \textbf{586.83} & 301.47 & \underline{298.35} & \textbf{272.15} & \textbf{272.15} & \underline{266.80} & 271.12 & 971.75 & \textbf{258.01} \\
Santiago Taxi & \underline{8.41e7} & 8.43e7 & \textbf{8.36e7} & \textbf{8.36e7} & 8.89e7 & \underline{8.43e7} & 8.53e7 & \underline{8.43e7} & 8.68e7 & \underline{8.43e7} & 8.54e7 & \underline{8.43e7} \\
Household Power & \textbf{0.08} & \underline{0.09} & \textbf{0.08} & NS & \textbf{0.03} & \textbf{0.03} & \textbf{0.03} & \underline{0.07} & \textbf{8.70e-3} & \underline{9.54e-3} & \textbf{8.70e-3} & 0.02 \\
Austrian Traffic & \underline{4.51e4} & \textbf{4.50e4} & \textbf{4.50e4} & NS & 4.66e4 & \underline{4.49e4} & 4.54e4 & NS & 6.19e4 & \textbf{4.46e4} & \underline{4.48e4} & NS \\
\bottomrule
\end{tabular}
\end{table*}

\begin{table*}[p]
  \centering
  \footnotesize
  \setlength{\tabcolsep}{3pt}
  \renewcommand{\arraystretch}{1.3}
  \caption{Per-dataset test MSE of the returned tree at depths 2, 3, and 4, with STreeD and OSRT using all thresholds, marked as in Table~\ref{tab:supp-mse-test-a}. Quant-BnB is not run at depth 4.}
  \label{tab:supp-mse-test-b}
  \begin{tabular}{l rrrr rrrr rrrr}
\toprule
 & \multicolumn{4}{c}{Depth 2} & \multicolumn{4}{c}{Depth 3} & \multicolumn{4}{c}{Depth 4} \\
\cmidrule(lr){2-5}\cmidrule(lr){6-9}\cmidrule(lr){10-13}
Dataset & Q-BnB & ORT & STreeD & OSRT & Q-BnB & ORT & STreeD & OSRT & Q-BnB & ORT & STreeD & OSRT \\
\midrule
Auto MPG & \underline{19.67} & \underline{19.67} & \textbf{19.37} & \textbf{19.37} & \textbf{13.30} & \underline{14.12} & \textbf{13.30} & 14.98 & -- & \textbf{12.08} & 15.01 & \underline{14.87} \\
QSAR Aquatic & 2.06 & 2.06 & 2.06 & 2.06 & 1.93 & \textbf{1.83} & 1.92 & 1.92 & -- & 1.91 & \underline{1.79} & OoM \\
QSAR Fish & \textbf{1.21} & \textbf{1.21} & \textbf{1.21} & \textbf{1.21} & \textbf{1.10} & \underline{1.21} & \textbf{1.10} & \textbf{1.10} & -- & \underline{1.11} & 1.15 & OoM \\
Concrete & \underline{150.77} & \underline{150.77} & \underline{150.77} & \underline{150.77} & \textbf{98.70} & \underline{110.46} & \textbf{98.70} & OoM & -- & 89.67 & \textbf{81.09} & OoM \\
Medical Cost & \underline{2.41e7} & \underline{2.41e7} & \textbf{2.40e7} & \textbf{2.40e7} & \textbf{2.11e7} & \underline{2.14e7} & \textbf{2.11e7} & \textbf{2.11e7} & -- & \underline{2.11e7} & 2.20e7 & OoM \\
Airfoil & 27.59 & 27.59 & 27.59 & \textbf{26.15} & 24.89 & \underline{24.15} & 24.89 & 24.89 & -- & 22.22 & \underline{18.96} & \underline{18.96} \\
Pollen & 6.77 & \textbf{6.63} & 6.77 & NS & 6.02 & \underline{5.97} & \textbf{5.88} & OoM & -- & 5.35 & 5.88 & OoM \\
Abalone & \underline{7.22} & \textbf{7.19} & 7.25 & 7.25 & \textbf{6.34} & 6.76 & \underline{6.36} & OoM & -- & 6.15 & 6.21 & OoM \\
Computer Activity & \textbf{36.92} & 36.98 & OoM & OoM & \underline{22.60} & 22.76 & OoM & OoM & -- & 16.86 & OoM & OoM \\
Seoul Bike & \textbf{2.45e5} & \underline{2.46e5} & \textbf{2.45e5} & NS & \textbf{1.78e5} & 1.84e5 & \textbf{1.78e5} & OoM & -- & 1.35e5 & \underline{1.33e5} & OoM \\
CC Power Plant & \textbf{38.39} & \underline{38.72} & \textbf{38.39} & OoM & \textbf{24.51} & 25.47 & 24.63 & OoM & -- & 20.36 & 24.63 & OoM \\
Electrical Grid & \textbf{1.08e-3} & \underline{1.11e-3} & NS & NS & \underline{9.13e-4} & 9.38e-4 & OoM & OoM & -- & 8.10e-4 & OoM & OoM \\
Radius Queries & \textbf{2818.38} & 3932.35 & OoM & OoM & \underline{1489.83} & 1964.53 & OoM & OoM & -- & 1439.22 & OoM & OoM \\
H460 Cytometry & \underline{2.59e4} & \textbf{2.58e4} & OoM & OoM & NS & \underline{2.60e4} & OoM & OoM & -- & \underline{2.63e4} & OoM & OoM \\
Carbon Nanotubes & \underline{3.82e-3} & \textbf{3.81e-3} & \underline{3.82e-3}$^{*}$ & OoM & \underline{9.77e-4} & \textbf{9.70e-4} & \underline{9.77e-4}$^{*}$ & OoM & -- & \textbf{2.61e-4} & 2.65e-4$^{*}$ & OoM \\
Elevators & \textbf{2.76e-5} & \underline{2.83e-5} & \textbf{2.76e-5} & \textbf{2.76e-5} & \textbf{2.32e-5} & 2.43e-5 & \textbf{2.32e-5} & OoM & -- & \underline{2.07e-5} & \textbf{2.00e-5} & OoM  \\
Bike Sharing & \textbf{1.85e4} & \underline{1.93e4} & \textbf{1.85e4} & \textbf{1.85e4} & \textbf{1.43e4} & \underline{1.66e4} & \textbf{1.43e4} & OoM & -- & 1.42e4 & \textbf{9643.29} & OoM \\
Appliances & 9403.32 & 9403.32 & NS & NS & 9127.82 & 9211.65 & OoM & OoM & -- & 8969.30 & OoM & OoM \\
California & \textbf{7.38e9} & \underline{7.39e9} & OoM & OoM & 6.42e9 & 6.73e9 & OoM & OoM & -- & 5.94e9 & OoM & OoM \\
BNG lowbwt & 2.31e5 & 2.31e5 & NS & NS & \textbf{2.23e5} & \underline{2.24e5} & OoM & OoM & -- & 2.15e5 & OoM & OoM \\
Steel Industry & \textbf{54.46} & \underline{66.13} & \textbf{54.46}$^{*}$ & OoM & \textbf{17.54} & \underline{21.47} & OoM & OoM & -- & 14.76 & OoM & OoM \\
Gas Turbine & \underline{77.55} & 77.80 & NS & NS & \textbf{62.14} & 66.67 & NS & NS & -- & 58.19 & OoM & OoM \\
Online News & \underline{6.03e7} & 6.59e7 & OoM & NS & 9.87e7 & \underline{6.02e7} & OoM & OoM & -- & \textbf{5.96e7} & OoM & OoM  \\
Friedman \#1 & 14.49 & 14.49 & 14.49$^{*}$ & OoM & \textbf{10.35} & 10.42 & OoM & OoM & -- & 8.81 & OoM & OoM \\
Protein Tertiary & \textbf{31.36} & \underline{31.56} & NS & NS & \textbf{29.35} & 29.62 & NS & OoM & -- & 28.36 & NS & OoM \\
Tetouan Power & \textbf{4.15e7} & \underline{4.17e7} & OoM & NS & \underline{3.96e7} & 3.99e7 & OoM & OoM & -- & 3.81e7 & OoM & OoM  \\
Diamonds & \underline{2.85e6} & \textbf{2.81e6} & \underline{2.85e6} & OoM & \textbf{1.76e6} & 1.89e6 & \textbf{1.76e6} & OoM & -- & 1.43e6 & 1.35e6 & OoM \\
Movies & 1.36 & 1.36 & 1.36 & OoM & \textbf{1.10} & \underline{1.11} & \textbf{1.10} & OoM & -- & \underline{0.95} & \textbf{0.93} & OoM \\
CPSSW8 & 84.09 & 84.09 & 84.09 & 84.09 & \underline{80.28} & \textbf{80.22} & \underline{80.28} & \underline{80.28} & -- & \underline{77.17} & \textbf{77.03} & OoM \\
Ohlsson Moped & 1.43 & 1.43 & 1.43 & 1.43 & \textbf{1.37} & \underline{1.39} & \textbf{1.37} & OoM & -- & \underline{1.34} & \textbf{1.32} & OoM \\
Micro Gas Turb. & 1.21e5 & 1.21e5 & NS & NS & \textbf{1.02e5} & \underline{1.11e5} & OoM & NS & -- & 9.79e4 & OoM & OoM \\
InstEval & \textbf{1.75} & \underline{1.76} & \textbf{1.75} & \textbf{1.75} & 1.75 & 1.75 & 1.75 & 1.75 & -- & \textbf{1.74} & \textbf{1.74} & \textbf{1.74} \\
KDD Cup & \underline{18.40} & \underline{18.40} & NS & OoM & 22.90 & \underline{18.43} & NS & OoM & -- & \underline{18.43} & OoM & OoM \\
Municipal Debt & \underline{1.50e9} & 1.56e9 & OoM & NS & NS & \underline{1.45e9} & OoM & OoM & -- & \underline{1.30e9} & OoM & OoM  \\
Mortgages & 372.23 & 372.23 & 372.23 & 372.23 & 368.56 & 368.56 & 368.56 & 368.56 & -- & \underline{368.34} & \textbf{368.33} & \textbf{368.33} \\
Real Estate & \textbf{1.59e12} & \underline{1.69e12} & OoM & OoM & NS & \underline{1.66e12} & OoM & OoM & -- & 1.64e12 & OoM & OoM  \\
Electric Vehicle & \textbf{932.05} & \underline{1067.75} & \textbf{932.05}$^{*}$ & OoM & \textbf{401.00} & \underline{568.14} & OoM & OoM & -- & 289.22 & 401.00$^{*}$ & OoM \\
Warehouse Sales & \textbf{3.88e4} & 4.18e4 & OoM & NS & NS & 3.44e4 & OoM & OoM & -- & 3.14e4 & OoM & OoM   \\
NYC Flights & \textbf{676.06} & \underline{954.24} & OoM & NS & \textbf{217.65} & \underline{341.36} & OoM & OoM & -- & 178.80 & OoM & OoM \\
NAFLD2 & \textbf{586.83} & \underline{830.65} & OoM & NS & \textbf{272.15} & \underline{298.35} & OoM & OoM & -- & 271.12 & OoM & OoM   \\
Santiago Taxi & \underline{8.41e7} & 8.43e7 & OoM & OoM & 8.49e7 & \textbf{8.39e7} & OoM & OoM & -- & \textbf{8.39e7} & OoM & OoM \\
Household Power & \textbf{0.08} & NS & OoM & OoM & \textbf{0.03} & OoM & OoM & OoM & -- & OoM & OoM & OoM   \\
Austrian Traffic & \underline{4.51e4} & NS & OoM & OoM & \textbf{4.46e4} & OoM & OoM & OoM & -- & OoM & OoM & OoM   \\
\bottomrule
\end{tabular}
\end{table*}

\begin{table*}[p]
  \centering
  \footnotesize
  \setlength{\tabcolsep}{3pt}
  \renewcommand{\arraystretch}{1.3}
  \caption{Per-dataset test $R^2$ of the returned tree at depths 2, 3, and 4, with STreeD and OSRT using threshold guessing. Bold and underline mark the best and second-best tree of each dataset and depth over this table and Table~\ref{tab:supp-r2-test-b}.}
  \label{tab:supp-r2-test-a}
  \begin{tabular}{l rrrr rrrr rrrr}
\toprule
 & \multicolumn{4}{c}{Depth 2} & \multicolumn{4}{c}{Depth 3} & \multicolumn{4}{c}{Depth 4} \\
\cmidrule(lr){2-5}\cmidrule(lr){6-9}\cmidrule(lr){10-13}
Dataset & CEDAR & CART & STreeD & OSRT & CEDAR & CART & STreeD & OSRT & CEDAR & CART & STreeD & OSRT \\
\midrule
Auto MPG & \textbf{0.699} & 0.693 & \textbf{0.699} & \textbf{0.699} & \textbf{0.794} & \underline{0.781} & 0.768 & 0.768 & \underline{0.769} & \textbf{0.813} & 0.757 & 0.757 \\
QSAR Aquatic & \underline{0.287} & \textbf{0.289} & \underline{0.287} & \underline{0.287} & 0.357 & \textbf{0.368} & \underline{0.364} & \underline{0.364} & \underline{0.383} & 0.340 & \textbf{0.429} & \textbf{0.429} \\
QSAR Fish & \textbf{0.373} & \underline{0.313} & \textbf{0.373} & \textbf{0.373} & \textbf{0.429} & \underline{0.373} & \textbf{0.429} & \textbf{0.429} & 0.295 & \underline{0.426} & \textbf{0.459} & 0.412 \\
Concrete & \underline{0.404} & \textbf{0.425} & \underline{0.404} & \underline{0.404} & \textbf{0.610} & \underline{0.563} & \textbf{0.610} & \textbf{0.610} & \textbf{0.679} & 0.645 & \underline{0.677} & \underline{0.677} \\
Medical Cost & \textbf{0.808} & \underline{0.807} & \underline{0.807} & \underline{0.807} & 0.827 & \underline{0.829} & 0.827 & 0.827 & 0.824 & 0.830 & \textbf{0.836} & \underline{0.831} \\
Airfoil & 0.409 & \underline{0.432} & 0.409 & \textbf{0.440} & 0.467 & \underline{0.483} & \textbf{0.494} & \textbf{0.494} & \underline{0.594} & 0.524 & \textbf{0.627} & \textbf{0.627} \\
Pollen & 0.327 & \textbf{0.342} & \underline{0.329} & \underline{0.329} & 0.405 & \underline{0.407} & 0.403 & 0.403 & \underline{0.508} & 0.468 & \textbf{0.510} & \textbf{0.510} \\
Abalone & 0.332 & \textbf{0.337} & \underline{0.335} & \underline{0.335} & \underline{0.414} & 0.377 & \underline{0.414} & \underline{0.414} & \underline{0.458} & 0.433 & 0.454 & \textbf{0.470} \\
Computer Activity & 0.888 & 0.888 & 0.888 & 0.888 & \textbf{0.932} & \underline{0.931} & \textbf{0.932} & 0.925 & \underline{0.949} & \underline{0.949} & \textbf{0.953} & \textbf{0.953} \\
Seoul Bike & \textbf{0.417} & \underline{0.414} & \underline{0.414} & \underline{0.414} & \textbf{0.575} & 0.561 & \underline{0.568} & \underline{0.568} & \textbf{0.685} & 0.678 & \textbf{0.685} & \textbf{0.685} \\
CC Power Plant & \textbf{0.865} & \underline{0.864} & \textbf{0.865} & \textbf{0.865} & \textbf{0.914} & 0.911 & \textbf{0.914} & \textbf{0.914} & \textbf{0.929} & \textbf{0.929} & \textbf{0.929} & \textbf{0.929} \\
Electrical Grid & \underline{0.228} & 0.207 & \textbf{0.229} & \textbf{0.229} & 0.348 & 0.331 & 0.348 & \textbf{0.351} & \textbf{0.450} & 0.422 & \underline{0.448} & 0.443 \\
Radius Queries & \textbf{0.833} & \underline{0.767} & \textbf{0.833} & \textbf{0.833} & 0.911 & 0.884 & 0.911 & \textbf{0.913} & \textbf{0.946} & 0.915 & \underline{0.944} & 0.939 \\
H460 Cytometry & \underline{-0.006} & \textbf{-0.005} & \underline{-0.006} & \underline{-0.006} & \underline{-0.012} & \underline{-0.012} & \textbf{-0.009} & -0.014 & -0.035 & \underline{-0.024} & \underline{-0.024} & \textbf{-0.009} \\
Carbon Nanotubes & 0.955 & 0.955 & 0.955 & 0.955 & 0.989 & 0.989 & 0.989 & 0.989 & 0.997 & 0.997 & 0.997 & 0.997 \\
Elevators & \textbf{0.408} & \underline{0.392} & \textbf{0.408} & \textbf{0.408} & \textbf{0.502} & 0.479 & \textbf{0.502} & \underline{0.500} & \textbf{0.571} & 0.554 & \underline{0.570} & 0.555 \\
Bike Sharing & \textbf{0.431} & \underline{0.409} & \textbf{0.431} & \textbf{0.431} & \textbf{0.562} & \underline{0.489} & \textbf{0.562} & \textbf{0.562} & \textbf{0.704} & 0.565 & \textbf{0.704} & \underline{0.645} \\
Appliances & 0.068 & 0.068 & 0.068 & 0.068 & \textbf{0.107} & 0.087 & \underline{0.105} & 0.097 & \underline{0.130} & 0.111 & \textbf{0.133} & 0.117 \\
California & 0.441 & 0.441 & 0.441 & 0.441 & 0.514 & 0.491 & \textbf{0.519} & \underline{0.517} & \textbf{0.605} & 0.550 & \underline{0.604} & 0.573 \\
BNG lowbwt & 0.562 & 0.562 & 0.562 & 0.562 & \underline{0.576} & 0.575 & \underline{0.576} & \underline{0.576} & \underline{0.592} & \textbf{0.593} & \underline{0.592} & \underline{0.592} \\
Steel Industry & \textbf{0.952} & \underline{0.942} & \textbf{0.952} & \textbf{0.952} & \textbf{0.985} & \underline{0.981} & \textbf{0.985} & \textbf{0.985} & \textbf{0.988} & \underline{0.987} & \textbf{0.988} & \textbf{0.988} \\
Gas Turbine & \textbf{0.443} & \underline{0.442} & \textbf{0.443} & \textbf{0.443} & \textbf{0.554} & 0.522 & \underline{0.552} & 0.532 & \textbf{0.619} & \underline{0.582} & \textbf{0.619} & 0.577 \\
Online News & \underline{0.008} & -0.083 & \textbf{0.012} & \textbf{0.012} & -2.396 & -0.258 & \textbf{0.016} & -1.258 & -1.240 & \textbf{0.020} & -0.635 & \underline{-0.003} \\
Friedman \#1 & 0.415 & 0.415 & 0.415 & 0.415 & \textbf{0.582} & \underline{0.579} & \textbf{0.582} & \textbf{0.582} & \underline{0.654} & 0.644 & \textbf{0.656} & 0.648 \\
Protein Tertiary & \textbf{0.152} & \underline{0.147} & \underline{0.147} & \underline{0.147} & \textbf{0.207} & 0.199 & \underline{0.206} & 0.203 & \textbf{0.280} & 0.233 & \underline{0.275} & 0.227 \\
Tetouan Power & \textbf{0.191} & \underline{0.187} & \textbf{0.191} & \textbf{0.191} & \textbf{0.229} & 0.223 & \underline{0.228} & \underline{0.228} & \underline{0.266} & 0.256 & \textbf{0.267} & 0.253 \\
Diamonds & \underline{0.824} & \textbf{0.827} & \underline{0.824} & \underline{0.824} & \textbf{0.891} & 0.884 & \underline{0.890} & 0.888 & \textbf{0.929} & 0.912 & \textbf{0.929} & 0.873 \\
Movies & 0.435 & 0.435 & 0.435 & 0.435 & \textbf{0.543} & \underline{0.538} & \textbf{0.543} & \textbf{0.543} & \textbf{0.612} & 0.604 & \textbf{0.612} & \underline{0.607} \\
CPSSW8 & 0.185 & 0.185 & 0.185 & 0.185 & 0.222 & 0.222 & 0.222 & 0.222 & \textbf{0.253} & \underline{0.252} & \textbf{0.253} & \textbf{0.253} \\
Ohlsson Moped & 0.096 & 0.096 & 0.096 & 0.096 & \textbf{0.133} & \underline{0.123} & \textbf{0.133} & \textbf{0.133} & \textbf{0.166} & 0.153 & \textbf{0.166} & \underline{0.165} \\
Micro Gas Turb. & 0.783 & 0.783 & 0.783 & 0.783 & \textbf{0.817} & \underline{0.801} & \textbf{0.817} & \textbf{0.817} & \textbf{0.857} & 0.824 & \underline{0.855} & 0.841 \\
InstEval & \textbf{0.008} & \underline{0.003} & \textbf{0.008} & \textbf{0.008} & \textbf{0.009} & \underline{0.007} & \textbf{0.009} & \textbf{0.009} & \textbf{0.013} & \textbf{0.013} & \textbf{0.013} & \underline{0.012} \\
KDD Cup & 0.002 & 0.002 & 0.002 & 0.002 & \textbf{0.002} & \underline{0.000} & -0.009 & -0.003 & -0.385 & \underline{-0.076} & -0.194 & \textbf{0.000} \\
Municipal Debt & \underline{-0.001} & -0.043 & \underline{-0.001} & \textbf{0.022} & -3.365 & \underline{0.030} & -0.621 & \textbf{0.202} & -0.496 & 0.129 & -0.470 & \textbf{0.183} \\
Mortgages & 0.371 & 0.371 & 0.371 & 0.371 & 0.377 & 0.377 & 0.377 & 0.377 & 0.378 & 0.378 & 0.378 & 0.378 \\
Real Estate & \textbf{0.174} & \underline{0.123} & \textbf{0.174} & \textbf{0.174} & \textbf{0.231} & 0.135 & \textbf{0.231} & \underline{0.139} & \textbf{0.253} & 0.149 & \underline{0.184} & 0.147 \\
Electric Vehicle & \textbf{0.856} & \underline{0.835} & \textbf{0.856} & \textbf{0.856} & \textbf{0.938} & \underline{0.912} & \textbf{0.938} & \textbf{0.938} & \textbf{0.981} & 0.955 & \underline{0.978} & 0.949 \\
Warehouse Sales & \textbf{0.359} & 0.310 & \textbf{0.359} & \underline{0.353} & \textbf{0.534} & 0.431 & \underline{0.501} & 0.430 & \textbf{0.641} & 0.480 & \underline{0.603} & 0.268 \\
NYC Flights & \textbf{0.923} & \underline{0.891} & \textbf{0.923} & \textbf{0.923} & \textbf{0.975} & \underline{0.961} & \textbf{0.975} & \textbf{0.975} & \textbf{0.982} & \underline{0.980} & \textbf{0.982} & \textbf{0.982} \\
NAFLD2 & \textbf{0.588} & \underline{0.417} & \textbf{0.588} & \textbf{0.588} & 0.789 & \underline{0.791} & \textbf{0.809} & \textbf{0.809} & \underline{0.813} & 0.810 & 0.318 & \textbf{0.819} \\
Santiago Taxi & -0.006 & -0.008 & \textbf{0.000} & \underline{-0.001} & -0.063 & \underline{-0.008} & -0.020 & \underline{-0.008} & -0.039 & \underline{-0.008} & -0.022 & \underline{-0.008} \\
Household Power & \textbf{0.925} & \underline{0.921} & \textbf{0.925} & NS & \textbf{0.977} & \underline{0.974} & \textbf{0.977} & 0.940 & \textbf{0.992} & \underline{0.991} & \textbf{0.992} & 0.979 \\
Austrian Traffic & 0.000 & \underline{0.002} & \textbf{0.003} & NS & -0.033 & \underline{0.004} & -0.006 & NS & -0.373 & \textbf{0.011} & \underline{0.005} & NS \\
\bottomrule
\end{tabular}
\end{table*}

\begin{table*}[p]
  \centering
  \footnotesize
  \setlength{\tabcolsep}{3pt}
  \renewcommand{\arraystretch}{1.3}
  \caption{Per-dataset test $R^2$ of the returned tree at depths 2, 3, and 4, with STreeD and OSRT using all thresholds, marked as in Table~\ref{tab:supp-r2-test-a}. Quant-BnB is not run at depth 4.}
  \label{tab:supp-r2-test-b}
  \begin{tabular}{l rrrr rrrr rrrr}
\toprule
 & \multicolumn{4}{c}{Depth 2} & \multicolumn{4}{c}{Depth 3} & \multicolumn{4}{c}{Depth 4} \\
\cmidrule(lr){2-5}\cmidrule(lr){6-9}\cmidrule(lr){10-13}
Dataset & Q-BnB & ORT & STreeD & OSRT & Q-BnB & ORT & STreeD & OSRT & Q-BnB & ORT & STreeD & OSRT \\
\midrule
Auto MPG & \underline{0.695} & \underline{0.695} & \textbf{0.699} & \textbf{0.699} & \textbf{0.794} & \underline{0.781} & \textbf{0.794} & 0.768 & -- & \textbf{0.813} & 0.767 & \underline{0.769} \\
QSAR Aquatic & \underline{0.287} & \underline{0.287} & \underline{0.287} & \underline{0.287} & 0.333 & \textbf{0.368} & 0.337 & 0.337 & -- & 0.340 & \underline{0.383} & OoM \\
QSAR Fish & \textbf{0.373} & \textbf{0.373} & \textbf{0.373} & \textbf{0.373} & \textbf{0.429} & \underline{0.373} & \textbf{0.429} & \textbf{0.429} & -- & \underline{0.426} & 0.406 & OoM \\
Concrete & \underline{0.404} & \underline{0.404} & \underline{0.404} & \underline{0.404} & \textbf{0.610} & \underline{0.563} & \textbf{0.610} & OoM & -- & 0.645 & \textbf{0.679} & OoM \\
Medical Cost & \underline{0.807} & \underline{0.807} & \textbf{0.808} & \textbf{0.808} & \textbf{0.831} & \underline{0.829} & \textbf{0.831} & \textbf{0.831} & -- & \underline{0.831} & 0.824 & OoM \\
Airfoil & 0.409 & 0.409 & 0.409 & \textbf{0.440} & 0.467 & \underline{0.483} & 0.467 & 0.467 & -- & 0.524 & \underline{0.594} & \underline{0.594} \\
Pollen & 0.327 & \textbf{0.342} & 0.327 & NS & 0.402 & \underline{0.407} & \textbf{0.416} & OoM & -- & 0.468 & 0.416 & OoM \\
Abalone & \underline{0.335} & \textbf{0.337} & 0.332 & 0.332 & \textbf{0.416} & 0.377 & \underline{0.414} & OoM & -- & 0.433 & 0.428 & OoM \\
Computer Activity & 0.888 & 0.888 & OoM & OoM & \textbf{0.932} & \underline{0.931} & OoM & OoM & -- & \underline{0.949} & OoM & OoM \\
Seoul Bike & \textbf{0.417} & \underline{0.414} & \textbf{0.417} & NS & \textbf{0.575} & 0.561 & \textbf{0.575} & OoM & -- & 0.678 & \underline{0.682} & OoM \\
CC Power Plant & \textbf{0.865} & \underline{0.864} & \textbf{0.865} & OoM & \textbf{0.914} & 0.911 & \underline{0.913} & OoM & -- & \underline{0.928} & 0.913 & OoM \\
Electrical Grid & \underline{0.228} & 0.207 & NS & NS & \underline{0.349} & 0.331 & OoM & OoM & -- & 0.422 & OoM & OoM \\
Radius Queries & \textbf{0.833} & \underline{0.767} & OoM & OoM & \underline{0.912} & 0.884 & OoM & OoM & -- & 0.915 & OoM & OoM \\
H460 Cytometry & \underline{-0.006} & \textbf{-0.005} & OoM & OoM & NS & \underline{-0.012} & OoM & OoM & -- & \underline{-0.024} & OoM & OoM \\
Carbon Nanotubes & 0.955 & 0.955 & 0.955$^{*}$ & OoM & 0.989 & 0.989 & 0.989$^{*}$ & OoM & -- & 0.997 & 0.997$^{*}$ & OoM \\
Elevators & \textbf{0.408} & \underline{0.392} & \textbf{0.408} & \textbf{0.408} & \textbf{0.502} & 0.479 & \textbf{0.502} & OoM & -- & 0.555 & \textbf{0.571} & OoM \\
Bike Sharing & \textbf{0.431} & \underline{0.409} & \textbf{0.431} & \textbf{0.431} & \textbf{0.562} & \underline{0.489} & \textbf{0.562} & OoM & -- & 0.565 & \textbf{0.704} & OoM \\
Appliances & 0.068 & 0.068 & NS & NS & 0.095 & 0.087 & OoM & OoM & -- & 0.111 & OoM & OoM \\
California & 0.441 & 0.441 & OoM & OoM & 0.514 & 0.491 & OoM & OoM & -- & 0.551 & OoM & OoM \\
BNG lowbwt & 0.562 & 0.562 & NS & NS & \textbf{0.577} & 0.575 & OoM & OoM & -- & \textbf{0.593} & OoM & OoM \\
Steel Industry & \textbf{0.952} & \underline{0.942} & \textbf{0.952}$^{*}$ & OoM & \textbf{0.985} & \underline{0.981} & OoM & OoM & -- & \underline{0.987} & OoM & OoM \\
Gas Turbine & \textbf{0.443} & \underline{0.442} & NS & NS & \textbf{0.554} & 0.522 & NS & NS & -- & \underline{0.582} & OoM & OoM \\
Online News & \underline{0.008} & -0.083 & OoM & NS & -0.623 & \underline{0.009} & OoM & OoM & -- & \textbf{0.020} & OoM & OoM  \\
Friedman \#1 & 0.415 & 0.415 & 0.415$^{*}$ & OoM & \textbf{0.582} & \underline{0.579} & OoM & OoM & -- & 0.644 & OoM & OoM \\
Protein Tertiary & \textbf{0.152} & \underline{0.147} & NS & NS & \textbf{0.207} & 0.199 & NS & OoM & -- & 0.233 & NS & OoM \\
Tetouan Power & \textbf{0.191} & \underline{0.187} & OoM & NS & \underline{0.228} & 0.223 & OoM & OoM & -- & 0.256 & OoM & OoM  \\
Diamonds & \underline{0.824} & \textbf{0.827} & \underline{0.824} & OoM & \textbf{0.891} & 0.884 & \textbf{0.891} & OoM & -- & 0.912 & \underline{0.917} & OoM \\
Movies & 0.435 & 0.435 & 0.435 & OoM & \textbf{0.543} & \underline{0.538} & \textbf{0.543} & OoM & -- & 0.604 & \textbf{0.612} & OoM \\
CPSSW8 & 0.185 & 0.185 & 0.185 & 0.185 & 0.222 & 0.222 & 0.222 & 0.222 & -- & \underline{0.252} & \textbf{0.253} & OoM \\
Ohlsson Moped & 0.096 & 0.096 & 0.096 & 0.096 & \textbf{0.133} & \underline{0.123} & \textbf{0.133} & OoM & -- & 0.153 & \textbf{0.166} & OoM \\
Micro Gas Turb. & 0.783 & 0.783 & NS & NS & \textbf{0.817} & \underline{0.801} & OoM & NS & -- & 0.824 & OoM & OoM \\
InstEval & \textbf{0.008} & \underline{0.003} & \textbf{0.008} & \textbf{0.008} & \textbf{0.009} & \underline{0.007} & \textbf{0.009} & \textbf{0.009} & -- & \textbf{0.013} & \textbf{0.013} & \textbf{0.013} \\
KDD Cup & 0.002 & 0.002 & NS & OoM & -0.243 & \underline{0.000} & NS & OoM & -- & \textbf{0.000} & OoM & OoM \\
Municipal Debt & \underline{-0.001} & -0.043 & OoM & NS & NS & \underline{0.030} & OoM & OoM & -- & \underline{0.133} & OoM & OoM  \\
Mortgages & 0.371 & 0.371 & 0.371 & 0.371 & 0.377 & 0.377 & 0.377 & 0.377 & -- & 0.378 & 0.378 & 0.378 \\
Real Estate & \textbf{0.174} & \underline{0.123} & OoM & OoM & NS & 0.135 & OoM & OoM & -- & 0.149 & OoM & OoM  \\
Electric Vehicle & \textbf{0.856} & \underline{0.835} & \textbf{0.856}$^{*}$ & OoM & \textbf{0.938} & \underline{0.912} & OoM & OoM & -- & 0.955 & 0.938$^{*}$ & OoM \\
Warehouse Sales & \textbf{0.359} & 0.310 & OoM & NS & NS & 0.431 & OoM & OoM & -- & 0.480 & OoM & OoM   \\
NYC Flights & \textbf{0.923} & \underline{0.891} & OoM & NS & \textbf{0.975} & \underline{0.961} & OoM & OoM & -- & \underline{0.980} & OoM & OoM \\
NAFLD2 & \textbf{0.588} & \underline{0.417} & OoM & NS & \textbf{0.809} & \underline{0.791} & OoM & OoM & -- & 0.810 & OoM & OoM   \\
Santiago Taxi & -0.006 & -0.008 & OoM & OoM & -0.016 & \textbf{-0.004} & OoM & OoM & -- & \textbf{-0.004} & OoM & OoM \\
Household Power & \textbf{0.925} & NS & OoM & OoM & \textbf{0.977} & OoM & OoM & OoM & -- & OoM & OoM & OoM   \\
Austrian Traffic & 0.000 & NS & OoM & OoM & \textbf{0.010} & OoM & OoM & OoM & -- & OoM & OoM & OoM   \\
\bottomrule
\end{tabular}
\end{table*}

\section{Ablation: The Free-Leaf Bound}
\label{supp:ablation}

We isolate the free-leaf bound of Section~\ref{sec:lbs} of the
main text by running CEDAR with the bound disabled and enabled on
identical splits, all else fixed. Being a valid lower bound, it only
prunes the search: it never alters the returned optimum, and the train
error and the set of datasets solved below a $0.1\%$ gap are unchanged
at both depths we ablate. Its effect is therefore confined to
two quantities: the time to reach the optimum, and, on the instances
the budget cuts short, the proven optimality gap of the returned
incumbent. We report both over the full benchmark at depths 3 and 4.

Table~\ref{tab:supp-ablation-runtime} reports the per-dataset solve
time with the bound off and on. At depth~4 the bound adds a geometric-mean overhead of $2\%$ over the baseline, with a net speedup on some instances. At depth~3, where the subproblems are smaller, its cost is not fully amortized and adds a geometric-mean slowdown of about $1.2\times$, and no dataset is slowed by more than $2\times$ (the worst case, QSAR Fish, goes from 0.44 to 0.86\,s).

The bound's remaining value is anytime. At depth~3 CEDAR already
certifies every dataset, leaving no residual gap to improve; at
depth~4 seven instances reach the budget without a certificate.
Table~\ref{tab:supp-ablation-gap} reports their proven gap with the
bound off and on. Enabling it tightens the certified bound on every
one of them, by up to $1.5$ percentage points, with several gaps
falling below the trivial $100\%$ value. The reduction is modest but
uniform and costs no correctness, strengthening the guarantee CEDAR
reports on its hardest instances.

\begin{table}[tp]
\centering
\small
\setlength{\tabcolsep}{2.5pt}
\begin{tabular}{l r r rr rr}
\toprule
 & & & \multicolumn{2}{c}{Depth 3} & \multicolumn{2}{c}{Depth 4} \\
\cmidrule(lr){4-5}\cmidrule(lr){6-7}
Dataset & $n$ & $p$ & off & on & off & on \\
\midrule
Auto MPG & 0.4K & 7 & 0.6 & 0.7 & 1.4 & 1.6 \\
QSAR Aquatic & 0.5K & 8 & 0.4 & 0.8 & 3.0 & 3.6 \\
QSAR Fish & 0.9K & 6 & 0.4 & 0.9 & 3.8 & 4.0 \\
Concrete & 1.0K & 8 & 0.6 & 0.6 & 3.8 & 4.2 \\
Medical Cost & 1.3K & 6 & 0.5 & 0.4 & 0.8 & 0.8 \\
Airfoil & 1.5K & 5 & 0.6 & 0.9 & 0.8 & 0.8 \\
Pollen & 3.8K & 4 & 0.4 & 0.8 & 49.6 & 50.1 \\
Abalone & 4.2K & 8 & 0.6 & 0.7 & 131 & 133 \\
Computer Activity & 8.2K & 21 & 4.3 & 4.3 & 4,025 & 3,982 \\
Seoul Bike & 8.8K & 12 & 0.6 & 0.8 & 48.0 & 49.2 \\
CC Power Plant & 9.6K & 4 & 0.6 & 0.6 & 41.2 & 41.7 \\
H460 Cytometry & 10.0K & 11 & 193 & 193 & 90.2\% & 89.2\% \\
Electrical Grid & 10.0K & 12 & 11.9 & 12.3 & 5,318 & 5,275 \\
Radius Queries & 10.0K & 3 & 0.8 & 1.0 & 107 & 106 \\
Carbon Nanotubes & 10.7K & 5 & 1.6 & 1.9 & 26.6 & 27.1 \\
Elevators & 16.6K & 18 & 2.1 & 2.7 & 472 & 472 \\
Bike Sharing & 17.4K & 12 & 0.6 & 0.9 & 21.4 & 22.5 \\
Appliances & 19.7K & 27 & 242 & 244 & 83.7\% & 82.7\% \\
California & 20.6K & 8 & 3.7 & 4.4 & 1,099 & 1,102 \\
BNG lowbwt & 31.1K & 9 & 7.7 & 8.1 & 1,199 & 1,229 \\
Steel Industry & 35.0K & 8 & 0.9 & 1.3 & 43.8 & 32.3 \\
Gas Turbine & 36.7K & 10 & 24.9 & 25.9 & 13,783 & 13,667 \\
Online News & 39.6K & 59 & 283 & 286 & 100.0\% & 98.5\% \\
Friedman \#1 & 40.8K & 10 & 3.7 & 4.9 & 1,090 & 1,094 \\
Protein Tertiary & 45.7K & 9 & 99.9 & 101 & 100.0\% & 99.5\% \\
Tetouan Power & 52.4K & 5 & 6.1 & 7.9 & 2,532 & 2,531 \\
Diamonds & 53.9K & 9 & 1.9 & 2.9 & 198 & 203 \\
Movies & 58.8K & 13 & 1.9 & 2.9 & 320 & 324 \\
CPSSW8 & 61.4K & 4 & 0.5 & 0.5 & 4.0 & 4.5 \\
Ohlsson Moped & 64.5K & 5 & 0.7 & 0.7 & 17.2 & 18.9 \\
Micro Gas Turb. & 71.2K & 2 & 1.1 & 1.5 & 257 & 259 \\
InstEval & 73.4K & 4 & 0.5 & 0.5 & 2.0 & 2.3 \\
KDD Cup & 95.4K & 22 & 449 & 458 & 100.0\% & 99.8\% \\
Municipal Debt & 138.5K & 8 & 21.1 & 23.8 & 24,171 & 24,999 \\
Mortgages & 214.1K & 4 & 0.5 & 0.5 & 11.9 & 13.7 \\
Real Estate & 253.3K & 5 & 33.4 & 35.0 & 24,214 & 24,298 \\
Electric Vehicle & 264.6K & 9 & 4.1 & 6.9 & 300 & 311 \\
Warehouse Sales & 307.5K & 7 & 15.0 & 20.4 & 12,617 & 12,625 \\
NYC Flights & 327.3K & 12 & 7.9 & 14.6 & 9,919 & 6,752 \\
NAFLD2 & 400.1K & 10 & 65.0 & 72.5 & 17,116 & 17,105 \\
Santiago Taxi & 452.2K & 5 & 5,309 & 5,351 & 100.0\% & 99.99\% \\
Household Power & 2.05M & 5 & 22.6 & 41.7 & 1,754 & 1,816 \\
Austrian Traffic & 7.10M & 8 & 2,266 & 2,363 & 100.0\% & 99.0\% \\
\bottomrule
\end{tabular}
\caption{Free-leaf ablation: per-dataset outcome with the bound off
and on, at depths 3 and 4. Each cell is the solve time in seconds when
the run certifies optimality, otherwise the proven optimality gap
(percent). Table~\ref{tab:supp-ablation-gap} details the depth-4
gaps and their reduction.}
\label{tab:supp-ablation-runtime}
\end{table}

\begin{table}[tp]
\centering
\small
\setlength{\tabcolsep}{5pt}
\begin{tabular}{l r r rr r}
\toprule
Dataset & $n$ & $p$ & Gap$_{\text{off}}$ & Gap$_{\text{on}}$ & $\Delta$ \\
\midrule
H460 Cytometry & 10.0K & 11 & 90.25\% & 89.19\% & 1.06 \\
Appliances & 19.7K & 27 & 83.67\% & 82.68\% & 0.99 \\
Online News & 39.6K & 59 & 100.00\% & 98.54\% & 1.46 \\
Protein Tertiary & 45.7K & 9 & 100.00\% & 99.53\% & 0.47 \\
KDD Cup & 95.4K & 22 & 100.00\% & 99.83\% & 0.17 \\
Santiago Taxi & 452.2K & 5 & 100.00\% & 99.99\% & $<$0.01 \\
Austrian Traffic & 7.10M & 8 & 100.00\% & 98.99\% & 1.01 \\
\bottomrule
\end{tabular}
\caption{Free-leaf ablation on the depth-4 timeout instances: proven
optimality gap with the bound off and on, and the reduction $\Delta$
in percentage points.}
\label{tab:supp-ablation-gap}
\end{table}

\section{Ablation: Parallelism and Search Components}
\label{supp:ablation-search}

In this section, we identify the components responsible for the
efficiency of CEDAR. We
change one component at a time through a runtime switch of the solver, keep
everything else fixed, and measure how the runtime and the number of certified
datasets change. All runs use the same build of CEDAR on one A100 80GB, with
$\lambda = 0$, $n_{\min} = 1$, the free-leaf bound off, and the remaining
settings and time budgets of the main experiments. Every change keeps the
search exact, so it can only affect how long CEDAR takes and how many datasets
it certifies within the budget. We compare each configuration with the default
by the number of certified datasets and by the geometric mean of the runtime
ratio over the datasets that both certify.

The changes target the components of Sections~\ref{sec:lbs} and~\ref{sec:bnb} of the main text.
The first group fixes the wave cap $B_{\max}$, the number of root thresholds
evaluated together on the GPU, at 1, 4, or 32 instead of its automatic value. A
cap of 1 turns the search into a sequential branch and bound that still
evaluates each threshold on the GPU. The second group switches off the
Sub-Interval bound at the root, on the inner threshold axes of depth 3, or at
both. The third group changes the search itself, with bisection instead of
trisection of large gaps, a scout phase with only the two extremes, or the
extremes and the middle, of each feature instead of five thresholds, and a
small-gap cutoff $g_0$ of 4, 8, 32, or 64 instead of 16. To measure the cost of
batching, the default run also replays each wave one root threshold at a time
and counts the roots that an incumbent found earlier in the same wave would
have pruned. At depth 2 every configuration certifies all 43 datasets, mostly within a
second, so Tables~\ref{tab:supp-abl-summary}--\ref{tab:supp-abl-si} report
depth 3.

Batched waves let CEDAR evaluate many root thresholds together on the
GPU, and the benefit grows with the size of the wave. Limiting each wave to one
root threshold turns the search into a sequential branch and bound, which is
11.1$\times$ slower in geometric mean on the 17 datasets whose default run takes
5\,s or more, a lower bound since two of these runs reach the 4\,h limit. Larger caps recover most of this time (Table~\ref{tab:supp-abl-wave}), and a cap of 32 is already close
to the automatic default. The downside of batching is that a root cannot be
pruned by an incumbent found by another root of the same wave. To measure this
loss, we replay each wave one root at a time and find that only 6.0\% of the
dispatched roots at depth 2 and 2.5\% at depth 3 would have been pruned. This
small loss is far outweighed by the throughput that batching provides.

The Sub-Interval bound eliminates an entire gap of thresholds
without evaluating them, and its contribution depends on the level of the tree
at which it is applied. At the root, each surviving threshold initiates a search
over the subtrees beneath it, so every gap the bound eliminates avoids a
substantial amount of computation. Disabling the bound at the root reduces the
number of certified datasets from 43 to 38 and increases the runtime by a
factor of 8.9 on the datasets that remain certified. Disabling it on the inner
threshold axes has a smaller effect, whereas disabling it at both levels
produces the largest slowdown in the ablation
(Table~\ref{tab:supp-abl-si}).

The remaining search settings have a minor effect on runtime. By
default, the scout phase evaluates five thresholds per feature, namely the two
extremes, the middle, and two thresholds selected by a depth-1 heuristic.
Reducing this set or changing the small-gap cutoff $g_0$ preserves the
certification of every dataset and keeps the runtime close to the default,
which indicates that the results of the main text do not depend on tuning these
parameters. Replacing trisection with bisection also has little effect on
runtime, although it requires 24\% more waves at depth 2 and 18\% more at
depth 3.

\begin{table}[tp]
  \centering
  \small
  \setlength{\tabcolsep}{4pt}
  \caption{Depth-3 ablation with the free-leaf bound off, each row changing one setting of the default. Certified is out of 43 datasets, and Time is the geometric-mean runtime relative to the default on the datasets both certify.}
  \label{tab:supp-abl-summary}
  \begin{tabular}{l rr}
\toprule
{Change} & Certified & Time \\
\midrule
{Default} & 43 & 1.00x \\
\addlinespace
\multicolumn{3}{l}{Wave cap $B_{\max}$ (default automatic)} \\
\quad {$B_{\max} = 1$} & 41 & 6.25x \\
\quad {$B_{\max} = 4$} & 42 & 2.56x \\
\quad {$B_{\max} = 32$} & 43 & 1.07x \\
\addlinespace
\multicolumn{3}{l}{Sub-Interval bound switched off} \\
\quad {at the root} & 38 & 8.92x \\
\quad {on the inner axes} & 42 & 1.94x \\
\quad {at both} & 34 & 14x \\
\addlinespace
{Bisection instead of trisection} & 43 & 1.05x \\
\addlinespace
\multicolumn{3}{l}{Scout set (default 5 per feature)} \\
\quad {extremes only} & 43 & 0.98x \\
\quad {extremes and middle} & 43 & 0.96x \\
\addlinespace
\multicolumn{3}{l}{Small-gap cutoff $g_0$ (default 16)} \\
\quad {$g_0 = 4$} & 43 & 0.88x \\
\quad {$g_0 = 8$} & 43 & 0.94x \\
\quad {$g_0 = 32$} & 43 & 1.05x \\
\quad {$g_0 = 64$} & 43 & 1.23x \\
\bottomrule
\end{tabular}
\end{table}

\begin{table}[tp]
  \centering
  \small
  \setlength{\tabcolsep}{4pt}
  \caption{Depth-3 runtime in seconds with the default wave cap and with a cap of 1 or 4 root thresholds, on the 17 datasets whose default run takes 5\,s or more. A wave of one threshold still runs on the GPU. A percentage is the proven gap at the 4\,h limit.}
  \label{tab:supp-abl-wave}
  \begin{tabular}{l r rr}
\toprule
 & & \multicolumn{2}{c}{Wave cap $B_{\max}$} \\
\cmidrule(lr){3-4}
Dataset & Default & 1 & 4 \\
\midrule
{Electrical Grid} & 11.9 & 203 & 73.5 \\
H460 Cytometry & 192 & 3,415 & 961 \\
Appliances & 249 & 4,011 & 1,462 \\
BNG lowbwt & 7.7 & 122 & 47.7 \\
Gas Turbine & 25.1 & 426 & 149 \\
Online News & 280 & 1,409 & 595 \\
Protein Tertiary & 99.6 & 2,069 & 700 \\
Tetouan Power & 6.1 & 191 & 54.2 \\
KDD Cup & 440 & 5,385 & 1,775 \\
Municipal Debt & 21.3 & 172 & 62.0 \\
Real Estate & 33.4 & 344 & 110 \\
Warehouse Sales & 15.2 & 109 & 38.3 \\
NYC Flights & 8.2 & 82.5 & 22.9 \\
NAFLD2 & 65.8 & 759 & 230 \\
Santiago Taxi & 5,271 & 8.6\% & 2.1\% \\
Household Power & 23.9 & 203 & 65.1 \\
Austrian Traffic & 2,262 & 8.4\% & 7,689 \\
\bottomrule
\end{tabular}
\end{table}

\begin{table}[tp]
  \centering
  \small
  \setlength{\tabcolsep}{4pt}
  \caption{Depth-3 runtime in seconds with only the Sub-Interval bound switched off, on the datasets of Table~\ref{tab:supp-abl-wave}, whose Default column is the reference. A percentage is the proven gap at the 4\,h limit.}
  \label{tab:supp-abl-si}
  \begin{tabular}{l rrr}
\toprule
 & \multicolumn{3}{c}{Sub-Interval bound off} \\
\cmidrule(lr){2-4}
Dataset & root & inner axes & both \\
\midrule
{Electrical Grid} & 1,463 & 47.7 & 7,584 \\
H460 Cytometry & 1,037 & 255 & 1,373 \\
Appliances & 6,359 & 575 & 97.2\% \\
BNG lowbwt & 637 & 11.8 & 1,667 \\
Gas Turbine & 2,818 & 102 & 92.3\% \\
Online News & 94.6\% & 3,202 & 94.9\% \\
Protein Tertiary & 98.4\% & 527 & 98.4\% \\
Tetouan Power & 111 & 23.3 & 510 \\
KDD Cup & 7,911 & 1,068 & 98.2\% \\
Municipal Debt & 1,836 & 119 & 89.9\% \\
Real Estate & 74.9\% & 894 & 74.9\% \\
Warehouse Sales & 946 & 199 & 11,182 \\
NYC Flights & 309 & 12.8 & 499 \\
NAFLD2 & 5,060 & 140 & 12,698 \\
Santiago Taxi & 99.8\% & 10.4\% & 99.8\% \\
Household Power & 247 & 38.6 & 526 \\
Austrian Traffic & 96.1\% & 9,225 & 96.1\% \\
\bottomrule
\end{tabular}
\end{table}

\section{CEDAR on Smaller GPUs}
\label{supp:gpus}

This section examines whether the results of the main
experiments depend on the device memory of the A100 80GB. We
repeat the benchmark at depths 2 to 4 on an A40 48GB and a Titan RTX
24GB, and rerun it on the A100 80GB to obtain memory measurements
under identical conditions. Every run uses the same build of CEDAR,
$\lambda = 0$, $n_{\min} = 1$, and the time budgets of the main
experiments. These are separate runs from the main experiments, and hardware variability can change their runtimes and depth-4 gaps. Table~\ref{tab:supp-gpu-summary} summarizes the results,
and Tables~\ref{tab:supp-gpu-d23} and~\ref{tab:supp-gpu-d4} report the
runtime on each dataset.

\begin{table}[tp]
  \centering
  \small
  \setlength{\tabcolsep}{3pt}
  \caption{CEDAR on three GPUs. Certified is out of 43 datasets, Time is the median runtime relative to the A100 80GB on the datasets both certify, and memory is the largest persistent and peak device memory in GiB, excluding the CUDA context.}
  \label{tab:supp-gpu-summary}
  \begin{tabular}{cl rr rr}
\toprule
{$D$} & GPU & Certified & Time & Persistent & Peak \\
\midrule
{2} & A100 80GB & 43 & 1.00x & 3.97 & 3.98 \\
{} & A40 48GB & 43 & 1.20x & 3.97 & 3.97 \\
{} & Titan RTX 24GB & 43 & 0.91x & 3.97 & 3.97 \\
\addlinespace
{3} & A100 80GB & 43 & 1.00x & 2.19 & 39.4 \\
{} & A40 48GB & 42 & 1.79x & 2.19 & 22.9 \\
{} & Titan RTX 24GB & 42 & 1.91x & 2.19 & 12.6 \\
\addlinespace
{4} & A100 80GB & 36 & 1.00x & 2.19 & 46.0 \\
{} & A40 48GB & 33 & 2.59x & 2.19 & 27.7 \\
{} & Titan RTX 24GB & 34 & 2.92x & 2.19 & 16.1 \\
\bottomrule
\end{tabular}
\end{table}

\begin{table}[tp]
  \centering
  \small
  \setlength{\tabcolsep}{1.8pt}
  \caption{Runtime in seconds of CEDAR at depths 2 and 3 on each GPU. A percentage is the proven gap at the time limit.}
  \label{tab:supp-gpu-d23}
  \begin{tabular}{@{}l rrr rrr@{}}
\toprule
 & \multicolumn{3}{c}{Depth 2} & \multicolumn{3}{c}{Depth 3} \\
\cmidrule(lr){2-4} \cmidrule(lr){5-7}
Dataset & A100 & A40 & Titan & A100 & A40 & Titan \\
\midrule
{Auto MPG} & 0.19 & 0.22 & 0.15 & 0.36 & 0.42 & 0.36 \\
QSAR Aquatic & 0.22 & 0.22 & 0.16 & 0.36 & 0.43 & 0.35 \\
QSAR Fish & 0.24 & 0.21 & 0.15 & 0.39 & 0.43 & 0.35 \\
Concrete & 0.17 & 0.22 & 0.16 & 0.38 & 0.42 & 0.36 \\
Medical Cost & 0.16 & 0.21 & 0.15 & 0.36 & 0.41 & 0.35 \\
Airfoil & 0.22 & 0.23 & 0.15 & 0.23 & 0.41 & 0.35 \\
Pollen & 0.16 & 0.23 & 0.15 & 0.39 & 1.03 & 0.95 \\
Abalone & 0.20 & 0.24 & 0.17 & 0.60 & 1.03 & 0.96 \\
Computer Activity & 0.28 & 0.25 & 0.17 & 4.20 & 20.66 & 23.79 \\
Seoul Bike & 0.25 & 0.24 & 0.19 & 0.62 & 1.04 & 1.17 \\
CC Power Plant & 0.23 & 0.25 & 0.16 & 0.57 & 1.03 & 0.96 \\
Electrical Grid & 0.26 & 0.25 & 0.19 & 11.85 & 85.09 & 98.01 \\
Radius Queries & 0.17 & 0.23 & 0.16 & 0.76 & 2.25 & 2.36 \\
H460 Cytometry & 0.24 & 0.40 & 0.37 & 191.04 & 1526.57 & 1574.21 \\
Carbon Nanotubes & 0.17 & 0.23 & 0.16 & 1.58 & 4.44 & 4.95 \\
Elevators & 0.19 & 0.28 & 0.20 & 2.00 & 3.09 & 4.01 \\
Bike Sharing & 0.21 & 0.24 & 0.16 & 0.59 & 0.75 & 0.79 \\
Appliances & 0.34 & 0.39 & 0.39 & 249.84 & 1179.32 & 1596.70 \\
California & 0.26 & 0.25 & 0.18 & 3.60 & 14.47 & 18.99 \\
BNG lowbwt & 0.19 & 0.25 & 0.18 & 7.61 & 24.08 & 19.60 \\
Steel Industry & 0.29 & 0.48 & 0.17 & 0.80 & 0.88 & 0.84 \\
Gas Turbine & 0.21 & 0.28 & 0.22 & 25.09 & 105.14 & 132.87 \\
Online News & 0.57 & 0.82 & 0.77 & 280.05 & 1223.95 & 1322.98 \\
Friedman \#1 & 0.32 & 0.48 & 0.21 & 3.66 & 10.73 & 15.65 \\
Protein Tertiary & 0.30 & 0.34 & 0.28 & 100.35 & 687.05 & 733.86 \\
Tetouan Power & 0.32 & 0.26 & 0.24 & 6.08 & 20.78 & 22.42 \\
Diamonds & 0.21 & 0.40 & 0.26 & 1.88 & 3.51 & 3.84 \\
Movies & 0.29 & 0.51 & 0.41 & 1.90 & 2.96 & 3.31 \\
CPSSW8 & 0.21 & 0.24 & 0.17 & 0.41 & 0.47 & 0.40 \\
Ohlsson Moped & 0.26 & 0.25 & 0.19 & 0.65 & 0.70 & 0.62 \\
Micro Gas Turb. & 0.27 & 0.24 & 0.17 & 1.01 & 1.96 & 1.59 \\
InstEval & 0.26 & 0.26 & 0.21 & 0.47 & 0.47 & 0.41 \\
KDD Cup & 0.55 & 0.67 & 0.61 & 440.66 & 1088.03 & 1599.20 \\
Municipal Debt & 0.34 & 0.41 & 0.27 & 21.13 & 34.82 & 32.57 \\
Mortgages & 0.23 & 0.28 & 0.45 & 0.51 & 0.79 & 0.74 \\
Real Estate & 0.46 & 0.50 & 0.40 & 33.09 & 96.95 & 105.49 \\
Electric Vehicle & 0.51 & 0.95 & 0.91 & 4.16 & 8.12 & 6.85 \\
Warehouse Sales & 0.40 & 0.47 & 0.38 & 15.13 & 23.24 & 22.95 \\
NYC Flights & 0.80 & 1.76 & 1.78 & 8.12 & 14.41 & 17.80 \\
NAFLD2 & 0.44 & 0.62 & 0.57 & 65.67 & 144.64 & 126.82 \\
Santiago Taxi & 0.69 & 1.40 & 1.42 & 5317.20 & 10.38\% & 4.58\% \\
Household Power & 2.40 & 3.14 & 3.51 & 22.77 & 34.76 & 39.36 \\
Austrian Traffic & 6.91 & 11.36 & 12.42 & 2269.34 & 3860.29 & 6826.13 \\
\bottomrule
\end{tabular}
\end{table}

\begin{table}[tp]
  \centering
  \small
  \setlength{\tabcolsep}{2.5pt}
  \caption{Runtime in seconds of CEDAR at depth 4 on each GPU, with the largest persistent and peak device memory in GiB over all GPUs and depths, excluding the CUDA context. A percentage is the proven gap at the time limit.}
  \label{tab:supp-gpu-d4}
  \begin{tabular}{l rrr rr}
\toprule
 & \multicolumn{3}{c}{Depth 4} & \multicolumn{2}{c}{Memory} \\
\cmidrule(lr){2-4} \cmidrule(lr){5-6}
Dataset & A100 & A40 & Titan & Pers. & Peak \\
\midrule
{Auto MPG} & 1.41 & 4.23 & 3.94 & 0.00 & 0.76 \\
QSAR Aquatic & 3.22 & 17.23 & 19.94 & 0.00 & 0.79 \\
QSAR Fish & 4.03 & 22.02 & 24.54 & 0.00 & 0.80 \\
Concrete & 4.44 & 22.22 & 22.95 & 0.00 & 0.84 \\
Medical Cost & 1.06 & 2.03 & 1.95 & 0.00 & 0.82 \\
Airfoil & 1.05 & 1.21 & 1.35 & 0.00 & 0.85 \\
Pollen & 50.43 & 374.15 & 413.66 & 0.00 & 1.01 \\
Abalone & 135.58 & 712.26 & 716.56 & 0.01 & 1.32 \\
Computer Activity & 4039.86 & 20862.51 & 21614.32 & 0.03 & 3.70 \\
Seoul Bike & 53.60 & 177.92 & 184.45 & 0.01 & 1.71 \\
CC Power Plant & 43.67 & 301.14 & 266.23 & 0.01 & 1.49 \\
Electrical Grid & 5309.20 & 36711.01 & 36861.70 & 0.02 & 2.87 \\
Radius Queries & 108.86 & 835.11 & 937.60 & 0.00 & 1.45 \\
H460 Cytometry & 90.25\% & 99.60\% & 99.60\% & 0.02 & 2.13 \\
Carbon Nanotubes & 28.45 & 184.50 & 227.42 & 0.01 & 1.50 \\
Elevators & 493.68 & 1148.72 & 1786.61 & 0.04 & 4.91 \\
Bike Sharing & 26.49 & 42.90 & 43.22 & 0.03 & 2.58 \\
Appliances & 83.67\% & 99.24\% & 99.24\% & 0.10 & 6.03 \\
California & 1122.79 & 5415.29 & 5564.35 & 0.02 & 2.91 \\
BNG lowbwt & 1206.06 & 3808.39 & 4031.35 & 0.03 & 3.65 \\
Steel Industry & 50.75 & 123.35 & 154.10 & 0.02 & 3.59 \\
Gas Turbine & 14000.99 & 11.61\% & 11.61\% & 0.03 & 6.05 \\
Online News & 98.54\% & 98.56\% & 98.56\% & 0.80 & 19.5 \\
Friedman \#1 & 1142.48 & 3655.01 & 3905.23 & 0.04 & 8.05 \\
Protein Tertiary & 99.53\% & 99.53\% & 99.53\% & 0.04 & 4.43 \\
Tetouan Power & 2592.68 & 11099.57 & 11152.73 & 0.02 & 6.68 \\
Diamonds & 228.08 & 378.52 & 373.05 & 0.04 & 6.95 \\
Movies & 348.23 & 615.73 & 603.64 & 0.09 & 6.53 \\
CPSSW8 & 7.57 & 8.51 & 8.44 & 0.02 & 4.94 \\
Ohlsson Moped & 30.77 & 43.86 & 53.70 & 0.03 & 6.20 \\
Micro Gas Turb. & 261.35 & 677.33 & 592.39 & 0.01 & 5.41 \\
InstEval & 3.41 & 3.93 & 4.27 & 0.02 & 5.54 \\
KDD Cup & 99.83\% & 99.83\% & 99.83\% & 0.31 & 22.3 \\
Municipal Debt & 24329.34 & 2.65\% & 42132.48 & 0.08 & 10.8 \\
Mortgages & 22.35 & 24.95 & 26.70 & 0.06 & 15.3 \\
Real Estate & 24361.21 & 36.87\% & 37.92\% & 0.09 & 23.6 \\
Electric Vehicle & 333.65 & 423.04 & 412.72 & 0.19 & 20.6 \\
Warehouse Sales & 12741.67 & 13891.15 & 11145.22 & 0.15 & 24.4 \\
NYC Flights & 10107.71 & 15095.20 & 23490.82 & 0.36 & 34.8 \\
NAFLD2 & 17221.56 & 23465.91 & 28526.71 & 0.34 & 32.1 \\
Santiago Taxi & 99.99\% & 99.99\% & 99.99\% & 0.17 & 31.4 \\
Household Power & 1842.89 & 2451.11 & 3197.51 & 0.58 & 46.0 \\
Austrian Traffic & 98.99\% & 98.99\% & 99.07\% & 3.97 & 44.5 \\
\bottomrule
\end{tabular}
\end{table}

\begin{table}[tp]
  \centering
  \small
  \caption{Total energy, estimated as rated power times runtime, of CEDAR and of each exact method on the datasets that both certify. The lower energy of each row is in bold.}
  \label{tab:supp-energy}
  \setlength{\tabcolsep}{4pt}
  \begin{tabular}{l r r r r r}
\toprule
 & & & & \multicolumn{2}{c}{Energy (kJ)} \\
\cmidrule(lr){5-6}
Method & Cores & Depth & Datasets & CEDAR & Method \\
\midrule
Quant-BnB & 1 & 2 & 43 & 5.8 & \textbf{4.5} \\
 &  & 3 & 32 & \textbf{63.2} & 96.8 \\
\midrule
STreeD all-thr. & 1 & 2 & 22 & \textbf{1.8} & 9.5 \\
 &  & 3 & 17 & \textbf{4.4} & 87.1 \\
 &  & 4 & 9 & \textbf{19.0} & 103.5 \\
\midrule
OSRT all-thr. & 32 & 2 & 13 & \textbf{1.0} & 345.7  \\
 &  & 3 & 8 & \textbf{1.2} & 742.1 \\
 &  & 4 & 1 & \textbf{0.6} & 2.7 \\
\midrule
ORT & 32 & 2 & 5 & \textbf{0.4} & 611.9 \\
\bottomrule
\end{tabular}
\end{table}

No run exhausts the device memory on any of the three GPUs.
The A40 and the Titan RTX certify every dataset at depth 2 and all
datasets except Santiago Taxi at depth 3. At depth 2, where most runs
finish within one second, the runtimes on the three GPUs are
comparable. At depths 3 and 4 the smaller GPUs are slower mainly
because each wave takes longer, as the number of waves is unchanged
on most datasets. At
depth 4, the seven datasets that reach the time limit on the A100 80GB
also reach it on the smaller GPUs, together with Gas Turbine and Real
Estate on both GPUs and Municipal Debt on the A40. Each of these runs
returns its best tree together with a proven optimality gap.

The device memory of CEDAR consists of a persistent part,
allocated once before the search, and the buffers of each wave. For
$n$ training samples, $p$ features, and $n_\tau$ candidate thresholds, the
persistent part allocates $24n + 40pn + 8p^2n + 12n_\tau + 20p + 12$ bytes
at depth 2 and $24n + 24pn + 4p^2n + 12n_\tau + 4p + 12$ bytes at depths 3
and 4. In every run the measured persistent memory exceeds this value
by 0.3 to 26\,MiB, since the device allocator reserves memory in
blocks of 2\,MiB. The persistent part remains below 4\,GiB even on the
largest dataset, and the size of each wave is set from the free memory
that remains, so a GPU with less memory runs smaller waves instead of
failing.

\section{CEDAR on the CPU}
\label{supp:cpu}

To isolate the effect of the GPU, Table~\ref{tab:supp-cpu} runs the same search on the CPU
(\texttt{-{}-device cpu}, OpenMP), with 32 threads (CPU-32) and with one thread (CPU-1), under the
time budgets and data splits of the experimental setup of the main text. On every dataset that both
certify, the CPU returns the same optimal objective as the A100. With 32 threads it certifies 43, 41,
and 34 datasets at depths 2, 3, and 4, with median runtimes 0.18, 8.9, and 1.92 times those
of the A100. The CPU is faster at depth 2 because every GPU runtime includes creating the CUDA
context, about 0.2\,s, which dominates runs of a fraction of a second.

\begin{table*}[p]
  \centering
  \footnotesize
  \setlength{\tabcolsep}{3pt}
  \renewcommand{\arraystretch}{1.15}
  \caption{CEDAR on the CPU with 32 threads (CPU-32) and one thread (CPU-1) against the A100,
  $\lambda = 0$. Runtime in seconds, or the proven gap at the time limit. The median CPU/GPU ratio
  is over the datasets that both certify.}
  \label{tab:supp-cpu}
  \begin{tabular}{l rrr rrr rr}
\toprule
 & \multicolumn{3}{c}{Depth 2} & \multicolumn{3}{c}{Depth 3} & \multicolumn{2}{c}{Depth 4} \\
\cmidrule(lr){2-4} \cmidrule(lr){5-7} \cmidrule(lr){8-9}
Dataset & A100 & CPU-32 & CPU-1 & A100 & CPU-32 & CPU-1 & A100 & CPU-32 \\
\midrule
Auto MPG & 0.21 & $<$0.01 & $<$0.01 & 0.56 & 0.03 & 0.69 & 1.38 & 1.35 \\
QSAR Aquatic & 0.22 & 0.01 & 0.01 & 0.44 & 0.17 & 3.89 & 2.97 & 7.94 \\
QSAR Fish & 0.23 & $<$0.01 & 0.01 & 0.44 & 0.28 & 7.88 & 3.78 & 14.44 \\
Concrete & 0.23 & $<$0.01 & 0.01 & 0.58 & 0.27 & 8.44 & 3.78 & 12.61 \\
Medical Cost & 0.24 & 0.02 & $<$0.01 & 0.46 & 0.06 & 0.78 & 0.77 & 0.50 \\
Airfoil & 0.26 & $<$0.01 & $<$0.01 & 0.59 & 0.04 & 0.35 & 0.78 & 0.38 \\
Pollen & 0.28 & 0.01 & 0.03 & 0.43 & 2.68 & 76.73 & 49.59 & 168.18 \\
Abalone & 0.23 & 0.01 & 0.08 & 0.63 & 4.10 & 108.09 & 131.07 & 1090.95 \\
Computer Activity & 0.79 & 0.04 & 0.28 & 4.25 & 119.99 & 4022.69 & 4024.98 & 15138.94 \\
Seoul Bike & 0.28 & 0.02 & 0.07 & 0.63 & 4.55 & 131.87 & 48.00 & 171.28 \\
CC Power Plant & 0.26 & 0.01 & 0.04 & 0.63 & 3.37 & 104.96 & 41.20 & 177.34 \\
Electrical Grid & 0.29 & 0.05 & 0.56 & 11.86 & 379.48 & 11155.75 & 5317.82 & 25653.89 \\
Radius Queries & 0.25 & 0.01 & 0.03 & 0.84 & 5.41 & 97.21 & 106.70 & 147.06 \\
H460 Cytometry & 0.32 & 0.38 & 9.21 & 193.12 & 8418.83 & 5.83\% & 89.19\% & 99.60\% \\
Carbon Nanotubes & 0.26 & 0.02 & 0.06 & 1.63 & 18.96 & 429.15 & 26.60 & 73.05 \\
Elevators & 0.28 & 0.05 & 0.34 & 2.06 & 19.16 & 526.74 & 472.18 & 3912.01 \\
Bike Sharing & 0.26 & 0.02 & 0.09 & 0.65 & 0.88 & 19.15 & 21.43 & 27.59 \\
Appliances & 0.35 & 0.32 & 6.83 & 242.39 & 6640.53 & 48.91\% & 82.68\% & 99.24\% \\
California & 0.28 & 0.04 & 0.31 & 3.65 & 93.82 & 2787.92 & 1099.04 & 5011.55 \\
BNG lowbwt & 0.30 & 0.04 & 0.14 & 7.67 & 74.87 & 1564.90 & 1199.40 & 1306.47 \\
Steel Industry & 0.29 & 0.04 & 0.06 & 0.85 & 2.59 & 57.19 & 43.84 & 70.07 \\
Gas Turbine & 0.32 & 0.11 & 0.86 & 24.89 & 507.78 & 0.24\% & 13782.53 & 0.28\% \\
Online News & 0.54 & 0.63 & 10.80 & 282.58 & 6475.80 & 94.98\% & 98.54\% & 98.54\% \\
Friedman \#1 & 0.30 & 0.08 & 0.51 & 3.68 & 85.80 & 2525.10 & 1090.37 & 6042.55 \\
Protein Tertiary & 0.33 & 0.23 & 2.83 & 99.94 & 4119.49 & 43.94\% & 99.53\% & 99.53\% \\
Tetouan Power & 0.30 & 0.07 & 0.66 & 6.06 & 160.29 & 4162.55 & 2532.12 & 18701.11 \\
Diamonds & 0.30 & 0.07 & 0.42 & 1.87 & 22.02 & 598.93 & 198.12 & 544.44 \\
Movies & 0.32 & 0.10 & 0.32 & 1.90 & 14.47 & 309.76 & 320.13 & 813.13 \\
CPSSW8 & 0.27 & 0.03 & 0.05 & 0.46 & 0.15 & 1.79 & 4.03 & 2.82 \\
Ohlsson Moped & 0.29 & 0.04 & 0.11 & 0.66 & 0.73 & 12.49 & 17.25 & 17.76 \\
Micro Gas Turb. & 0.28 & 0.04 & 0.06 & 1.06 & 5.26 & 78.97 & 256.90 & 139.83 \\
InstEval & 0.27 & 0.03 & 0.05 & 0.46 & 0.08 & 0.39 & 2.04 & 0.37 \\
KDD Cup & 0.47 & 0.51 & 7.93 & 449.39 & 10410.78 & 95.74\% & 99.83\% & 99.83\% \\
Municipal Debt & 0.33 & 0.16 & 0.71 & 21.14 & 152.20 & 3438.27 & 24170.76 & 7536.20 \\
Mortgages & 0.30 & 0.09 & 0.21 & 0.52 & 0.41 & 4.55 & 11.94 & 5.84 \\
Real Estate & 0.50 & 0.39 & 2.14 & 33.41 & 385.85 & 8966.48 & 24213.74 & 38655.71 \\
Electric Vehicle & 0.46 & 0.28 & 0.50 & 4.06 & 86.57 & 1057.06 & 299.63 & 272.88 \\
Warehouse Sales & 0.34 & 0.28 & 1.18 & 15.00 & 133.61 & 2604.96 & 12617.49 & 3318.34 \\
NYC Flights & 0.40 & 0.86 & 1.67 & 7.90 & 211.75 & 3555.09 & 9919.22 & 12.79\% \\
NAFLD2 & 0.43 & 0.65 & 2.40 & 65.02 & 1399.84 & 40.59\% & 17116.19 & 33872.41 \\
Santiago Taxi & 0.72 & 2.30 & 38.97 & 5309.19 & 36.00\% & 99.84\% & 99.99\% & 99.99\% \\
Household Power & 1.05 & 1.92 & 4.30 & 22.58 & 316.53 & 3719.28 & 1754.25 & 3264.19 \\
Austrian Traffic & 4.47 & 35.55 & 231.81 & 2266.17 & 96.30\% & 96.30\% & 98.99\% & 99.07\% \\
\midrule
Certified & 43 & 43 & 43 & 43 & 41 & 34 & 36 & 34 \\
Median CPU/GPU & -- & 0.18x & 1.01x & -- & 8.91x & 165x & -- & 1.92x \\
\bottomrule
\end{tabular}
\end{table*}

\section{Energy of the Runs}
\label{supp:energy}

To complement the runtime comparison, we estimate the energy of
each run as rated power times runtime, with 300\,W for the A100 80GB
PCIe and 2.8\,W per core of the EPYC 9754 (360\,W over 128 cores).
CEDAR is charged the GPU plus one core, and each baseline the cores it
requested. Table~\ref{tab:supp-energy} compares the total energy of CEDAR
and of each exact method on the datasets that both certify. CEDAR uses
less energy than every method at every depth, except Quant-BnB at
depth 2.

\end{document}